\documentclass[final,5p,times,twocolumn,authoryear]{elsarticle}

\usepackage[T1]{fontenc}
\usepackage[utf8]{inputenc}
\usepackage{amsmath,amssymb}
\usepackage{booktabs}
\renewcommand{\arraystretch}{1.13}
\usepackage{tabularx}
\usepackage{threeparttable}
\usepackage{multirow}
\usepackage{makecell}
\usepackage{microtype}
\usepackage{xcolor}
\usepackage{xurl}
\usepackage{placeins}
\usepackage{stfloats}
\usepackage{multicol}

\usepackage[switch]{lineno}

\usepackage[colorlinks=true,allcolors=blue]{hyperref}
\biboptions{authoryear,round}
\makeatletter
\def\ps@pprintTitle{%
\let\@oddhead\@empty\let\@evenhead\@empty
\def\@oddfoot{\footnotesize\itshape Preprint\hfill\thepage}%
\let\@evenfoot\@oddfoot}
\makeatother
\modulolinenumbers[5]

\newcommand{\V}{\mathrm{V}}
\newcommand{\D}{\mathrm{D}}
\newcommand{\E}{\mathrm{E}}

\date{}

\begin{document}

\begin{frontmatter}

\title{IntervalSup-PB: Reliability-Aware Learning from Coarse Temporal Annotations for Online Colonoscopy Inspection Assessment}

\author[1]{Chi Kit Ng\fnref{equal}}
\author[3]{Xinxin Liu\fnref{equal}}
\author[1]{Zhengcheng Wu\fnref{equal}}
\author[2]{Hongwei Pan}
\author[1]{Hongliang Ren\corref{cor1}}
\ead{hlren@ee.cuhk.edu.hk}
\fntext[equal]{Chi Kit Ng, Xinxin Liu and Zhengcheng Wu contributed equally to this work and share first authorship.}
\cortext[cor1]{Corresponding author.}
\affiliation[1]{organization={Department of Electronic Engineering, The Chinese University of Hong Kong},city={Hong Kong Special Administrative Region},country={China}}
\affiliation[2]{organization={Enze Hospital, Taizhou Enze Medical Center (Group)},city={Taizhou},state={Zhejiang},country={China}}
\affiliation[3]{organization={Department of Surgery, The Chinese University of Hong Kong},city={Hong Kong Special Administrative Region},country={China}}

\begin{abstract}
Colonoscopy withdrawal time is an important quality indicator, yet elapsed time alone does not distinguish effective mucosal inspection from visual degradation and procedural interruptions. Estimating inspection opportunity from clinical videos presents three interconnected challenges: uncertain temporal supervision, heterogeneous visual and temporal evidence, and the accumulation of local prediction errors into procedure-level measurements. We propose IntervalSup-PB, a causal framework that addresses these challenges through reliability-aware interval learning, context-adaptive multi-expert prediction, and prototype-guided bounded decoding. Evaluation on 96 clinical colonoscopy procedures, with auxiliary supervision from 100 InfoColon procedures, showed consistent mean improvements in temporal segmentation, edit, and reason-ranking scores across four temporal architectures. On 24 patient-disjoint test procedures, IntervalSup-PB achieved a segmental F1@50 of 61.13\% and a reason mean average precision of 62.3\%. The full framework achieved a lower point estimate of inspection-valid-time mean absolute error than IntervalSup-GRU (10.34 versus 13.01~s). Under matched calibration protocols, fused predictions retained lower near-endpoint negative log likelihood in descriptive comparisons. With identical fused inputs, bounded decoding recovered 78 of 134 short events compared with 74 for the reference decoder, while limiting cumulative deviation from the reference trajectory to 1.8~s at every prefix. The incremental decoder benefits remained statistically uncertain. Software replay supported causal assessment at 5~Hz. These findings highlight the importance of annotation-aware learning and explicit cumulative-time constraints for temporal clinical measurement.
\end{abstract}


\end{frontmatter}
\raggedbottom

\section{Introduction}
\label{sec:introduction}

Colonoscopy is an important procedure for the detection and prevention of colorectal cancer, and its diagnostic effectiveness depends on adequate mucosal inspection during withdrawal \citep{barclay2006colonoscopic,corley2014adenoma,kaminski2010quality}. Withdrawal time has therefore been widely adopted as a quality indicator \citep{kaminski2017performance}. However, elapsed withdrawal time does not necessarily represent the time available for effective mucosal inspection. Visual degradation caused by motion blur, red-out, occlusion, lens soiling, and reflection can temporarily impair observation \citep{ali2020objective,ali2021artefact}. Procedural activities such as instrument manipulation, suction, and irrigation can also interrupt routine inspection. Although these activities may be clinically necessary, they contribute differently to the opportunity for mucosal inspection. Withdrawal quality assessment therefore requires more than measuring elapsed time. It requires characterizing when inspection is possible, when it is visually compromised, and when procedural activity interrupts routine observation. This distinction motivates a temporally resolved measure of inspection opportunity.

\begin{figure}[!tbp]
  \centering
  \includegraphics[width=\columnwidth]{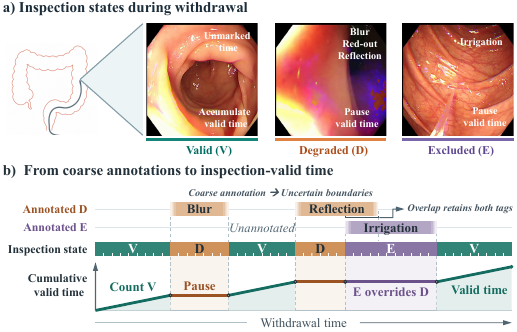}
  \caption{\textbf{Inspection states and inspection-valid time.} (a) Frames from one withdrawal show Inspection-valid (V), Visually degraded (D) and Inspection-excluded (E) views. Annotated irrigation counts as E even when mucosa remains visible. (b) On the schematic 5-Hz timeline, unannotated time is assigned implicit V. Where intervals overlap, E takes priority over D and both reason tags are retained. Only V contributes to inspection-valid time. The schematic illustration of the colon and endoscope in panel (a) was generated using ChatGPT Images 2.0 (OpenAI) and reviewed by the authors.}
\label{fig:concept}
\end{figure}

Artificial intelligence has enabled automated assessment of endoscopic image quality, mucosal coverage, fold examination, and effective withdrawal time \citep{ali2021deep,freedman2020detecting,liu2022artificial,lui2024artificial}. These developments demonstrate the potential of computational methods to support colonoscopy quality assessment \citep{gong2020detection,yao2022effect,xu2023artificial}. Nevertheless, continuous inspection monitoring requires more than identifying individual visual artefacts or estimating a procedure-level quality score. It requires a temporally coherent description of inspection opportunity, interpretable attribution of inspection interruptions, and continuous estimation of accumulated inspection-valid time. Figure~\ref{fig:concept} shows the three inspection states used throughout this study. We assign each step to Inspection-valid (V), Visually degraded (D), or Inspection-excluded (E).

A major challenge in developing such systems is the reliability of clinical supervision. Exhaustive frame-level annotation of lengthy colonoscopy videos is labour-intensive \citep{li2021temporal,ding2023less}. Physicians can instead annotate inspection interruptions using coarse temporal intervals and \mbox{associated} reasons. However, this annotation process raises three concerns about label reliability. First, event onset and offset are often approximate. Second, unannotated time is implicitly treated as inspection-valid, although brief interruptions may have been overlooked. Third, the absence of a reason annotation outside explicitly annotated intervals may provide weaker evidence than observations within annotated events. Treating all compiled labels as equally reliable may therefore encourage a model to learn annotation imperfections.

Inspection interruptions also arise from heterogeneous visual and temporal causes. Some events can be identified from endoscopic appearance, whereas others require motion information or temporal context to distinguish transient degradation from sustained procedural activity \citep{puyal2022polyp,jin2021temporal}. A single prediction architecture may not capture these complementary characteristics equally well. Combining diverse visual and temporal evidence offers an opportunity to improve inspection-state estimation, particularly around uncertain event boundaries.

A further challenge concerns the relationship between local event recognition and cumulative time estimation. Inspection interruptions can be brief and recurrent, making them susceptible to suppression by conventional temporal smoothing \citep{farha2019ms}. Conversely, overly sensitive state transitions may introduce fragmented predictions and inaccurate time accumulation. Misclassifying inspection-valid periods as non-valid, or vice versa, introduces errors that accumulate in inspection-valid-time estimates. An online assessment system therefore balances the recovery of transient events with the stability of cumulative measurements while operating without access to future observations.

These challenges raise a central methodological question: how can inspection opportunity be reliably estimated over time when clinical supervision is coarse, interruption cues are heterogeneous, and local prediction errors accumulate into procedure-level measurements? Addressing this question requires jointly considering the reliability of supervision, the integration of temporal evidence, and the cumulative consequences of state revisions.

To address these challenges, we propose IntervalSup-PB, a causal framework for online colonoscopy inspection assessment. IntervalSup explicitly models the reliability of coarse clinical interval annotations. A context-adaptive multi-expert architecture integrates complementary appearance, motion, temporal, and short-event evidence. A duration-aware reference decoder establishes a baseline inspection-state trajectory, which is subsequently refined through prototype-guided bounded decoding (PB). By constraining the cumulative impact of state revisions, the framework allows transient event refinement without unrestricted deviation from the reference estimate.

Our main contributions are threefold.

\begin{enumerate}
\item \textbf{Learning from structured clinical supervision uncertainty.} We formulate coarse interval supervision in terms of uncertain temporal boundaries, implicitly assigned valid states, and incomplete reason observability. IntervalSup incorporates these distinctions into temporal learning, while controlled experiments across four architectures characterize their effects on state segmentation and reason attribution.
\item \textbf{Integrating heterogeneous evidence for inspection assessment.} We investigate the complementary roles of appearance, motion, temporal context, and short-event evidence through a context-adaptive multi-expert architecture. Matched fusion experiments characterize their contributions to probabilistic prediction, interruption recognition, and cumulative time estimation.
\item \textbf{Reconciling transient event recovery with cumulative measurement stability.} We introduce prototype-guided decoding under an explicit prefix-wise constraint on inspection-valid-time deviation. Matched decoder experiments characterize the trade-off between local event refinement and cumulative time stability, separating deterministic reference-relative guarantees from empirical prediction accuracy.
\end{enumerate}

\section{Related Work}

\label{sec:related}

\subsection{Endoscopic Inspection Quality and Effective Withdrawal Time}

Deep learning has advanced endoscopic visual artefact detection, segmentation, restoration, and quality assessment \citep{ali2020objective,ali2021deep,ali2021artefact}. Colonoscopy-specific systems have also quantified deficient coverage \citep{freedman2020detecting}, monitored fold examination \citep{liu2022artificial}, estimated effective withdrawal time (EWT) \citep{lui2024artificial}, and coupled quality support with computer-aided detection \citep{gong2020detection,yao2022effect}. Temporal and spatial features also support video polyp detection \citep{puyal2022polyp}.

Effective withdrawal-time estimation is particularly relevant to our study because it distinguishes inspection-related observation from periods that do not contribute directly to mucosal examination. Our formulation further considers the reliability of the temporal annotations used to supervise this distinction. In particular, approximate event boundaries and implicitly assigned valid periods affect both local state recognition and the resulting cumulative time estimates.

We therefore learn a continuous inspection-state timeline from coarse and potentially incomplete clinical annotations while retaining explicit reasons for inspection interruptions.

\subsection{Online Temporal Modeling of Procedural Videos}

Recurrent and temporal-convolutional models established strong baselines for video recognition and action segmentation, including the long-term recurrent convolutional network (LRCN) \citep{donahue2015long}, the multi-stage temporal convolutional network (MS-TCN) and its successor MS-TCN++ \citep{farha2019ms,li2020ms}, and TeCNO, a causal temporal convolutional model for online surgical phase recognition \citep{czempiel2020tecno}. Procedural-video research has since developed recurrent context, temporal memory, convolution--transformer hybrids, and efficient long-video attention \citep{jin2017sv,jin2021temporal,gao2021trans,czempiel2021opera,liu2023skit,liu2025lovit}.

Unlike relatively persistent surgical phases, colonoscopy inspection interruptions can be short, recurrent, and associated with multiple simultaneous reasons. Their temporal boundaries directly affect cumulative inspection-time measurements. These characteristics motivate causal temporal models that consider both local event recognition and the stability of the resulting inspection timeline.

\subsection{Learning from Imperfect Temporal Annotations}

Medical-image label noise has been studied through robust losses, sample reweighting, label correction, and consistency regularization \citep{karimi2020deep}. In video, timestamp supervision recovers action segments from sparse anchors \citep{li2021temporal}, including surgical phase recognition \citep{ding2023less}. Label smoothing improves calibration in many classifiers \citep{muller2019does}, and temporally structured smoothing represents event proximity \citep{yeche2023temporal}.

Unlike uniformly corrupted labels, the coarse clinical annotations considered in this study contain structured sources of potential uncertainty. Approximate endpoints affect the temporal extent of annotated events, implicit valid states may conceal unreported interruptions, and missing reason tags do not necessarily indicate the absence of their associated visual cues. We formulate these distinctions as supervision assumptions and incorporate them into a reliability-aware temporal learning objective. Controlled experiments then examine how these mechanisms influence different aspects of inspection assessment.

\subsection{Exemplar-Guided Temporal Refinement and Constrained Decoding}

Temporal refinement can reduce fragmentation by penalizing rapid changes in framewise predictions \citep{farha2019ms}. Sequence decoders can also use transition rules and action-duration models to score candidate segmentations \citep{richard2018neuralnetwork}. Strong smoothing can suppress a brief but clinically relevant event. An alternative source of evidence is similarity to representative observations. For example, \citet{lu2025multi} construct action prototypes from support videos to segment new procedural tasks.

We use exemplar retrieval as an additional source of evidence for refining transient inspection events. Unlike unconstrained temporal refinement, our decoder explicitly limits the cumulative impact of state revisions on inspection-valid time relative to a duration-aware reference decoder. This formulation addresses the relationship between local temporal corrections and cumulative clinical measurements.

\section{Materials and Methods}

\label{sec:methods}

\subsection{Study Design}

The monitor operates at a decision rate of 5~Hz, corresponding to a temporal resolution of 0.2~s. This operating point was chosen to balance temporal resolution for brief inspection events with computational efficiency. At the cohort median duration of 1.935~s, a typical degradation episode spans approximately ten decision samples. For a full procedure, an offline localizer first identifies the withdrawal interval. Within that interval, each decision uses only current and preceding observations.

This retrospective single-centre study used colonoscopy recordings collected at Enze Hospital, Taizhou Enze Medical Center (Group), Taizhou, China, from 20 March to 25 July 2026. The Ethics Committee of Zhejiang Taizhou Hospital approved the study (K20260312 (EZ), reviewed on 16 March 2026 and issued on 19 March 2026), with a waiver of informed consent. A total of 96 completed procedures were annotated and included in the development cohort.

Each patient contributed one procedure, performed by one of five endoscopists. Analyzed withdrawal crops totalled 7.8613 h. Native approximately 25-frame/s, 400$\times$400-pixel video was sampled at 5 Hz and resized to 224$\times$224 pixels. The label grid contained 141,548 steps. Two physicians annotated disjoint videos: 17 procedures formed a less-experienced batch, and 79 were labelled or checked by a senior annotator. Each development video belonged to one annotation batch; reader variability is addressed separately through the selected-clip reader exercise. Patient-disjoint training, validation, and test sets contained 60, 12, and 24 procedures, respectively. Ten previously selected landmark-pilot procedures were allocated to the fixed test set before quality evaluation. The remaining assignments balanced annotation batch, endoscopist and withdrawal duration. We assessed sensitivity to the allocation on the remaining 14 test procedures using frozen predictions. In addition, a separate five-fold experiment assessed split sensitivity for Frame, TeCNO, and the multi-branch temporal head (MB-Head) using EfficientNet-B0 features (Supplementary Information).

All 96 annotated procedures were acquired using Olympus endoscopy systems. An additional 222 unlabelled withdrawals were used in exploratory temporal pretraining and pseudo-label-based self-training experiments (Supplementary Sections~S3.9 and S5.5).

InfoColon supplied auxiliary frame-quality supervision for the dense short-event branch \citep{choi2026infocolon}. Its Seoul National University Hospital (SNUH) subset contributed 100 training procedures with native seven-category temporal labels, 20 for source-domain diagnostics, and 31 in a held-out partition. Two frozen classifiers released by the InfoColon authors separately supplied frame-quality scores to the fusion module. The Supplementary Information details data partitions, labels and checkpoint provenance.

Clinical records linked to all 96 development identifiers were verified by the clinical team. Table~\ref{tab:clinical} summarizes age, sex, body mass index (BMI), indication, Boston Bowel Preparation Scale (BBPS), reported withdrawal duration, and findings. Clinical withdrawal duration and analyzed crop duration are distinct measurements. Diagnostic procedures predominated (65/96). Only five procedures were for screening, limiting the representation of screening populations.

An independent same-centre cohort contributed selected, physician-reviewed 4-s clips from 16 unseen patients. Removing repeat reads left 488 unique clips. A fixed patient-disjoint partition assigned 144 clips from three patients to fitting two additive state biases and 344 clips from 13 patients to independent evaluation. Physicians explicitly rated each selected clip. Selection enriched diagnostically informative views, including visually challenging or ambiguous examples. In the continuous development videos, unannotated time was assigned implicit V outside explicitly annotated D/E intervals. Fifteen additional unseen withdrawals (1.2014 h) formed an unlabelled cohort for qualitative inference. Supplementary Table~S1 details these cohorts and the auxiliary withdrawal-localization study.

\begin{table*}[t]
\centering
\caption{Clinical characteristics of the development cohort.}
\label{tab:clinical}
\begin{threeparttable}\small
\begin{tabular}{@{}lrrrr@{}}
\toprule
Characteristic & All ($n=96$) & Training ($n=60$) & Validation ($n=12$) & Test ($n=24$) \\
\midrule
Age, years, mean (SD) & 49.8 (11.5) & 49.7 (12.0) & 44.1 (10.5) & 53.0 (9.5) \\
Male sex, n (\%) & 51 (53.1) & 35 (58.3) & 5 (41.7) & 11 (45.8) \\
BMI, kg/m$^2$, mean (SD) & 23.5 (2.5) & 23.0 (2.3) & 23.5 (2.4) & 24.8 (2.5) \\
\addlinespace[3pt]
Screening indication, n (\%) & 5 (5.2) & 2 (3.3) & 1 (8.3) & 2 (8.3) \\
Diagnostic indication, n (\%) & 65 (67.7) & 40 (66.7) & 9 (75.0) & 16 (66.7) \\
Surveillance indication, n (\%) & 26 (27.1) & 18 (30.0) & 2 (16.7) & 6 (25.0) \\
\addlinespace[3pt]
BBPS, median (IQR) & 8.0 (7.0--8.0) & 8.0 (7.0--8.0) & 7.0 (7.0--8.0) & 8.0 (7.0--8.2) \\
Clinical withdrawal, min, median (IQR) & 4.7 (3.7--6.1) & 4.7 (3.6--6.5) & 4.7 (4.1--5.5) & 4.5 (3.5--5.7) \\
\addlinespace[3pt]
Any polyp, n (\%) & 63 (65.6) & 39 (65.0) & 7 (58.3) & 17 (70.8) \\
Adenoma detected, n (\%) & 25 (26.0) & 13 (21.7) & 2 (16.7) & 10 (41.7) \\
Advanced adenoma, n (\%) & 4 (4.2) & 2 (3.3) & 0 (0.0) & 2 (8.3) \\
\bottomrule
\end{tabular}
\begin{tablenotes}[flushleft]\footnotesize
\item Values are mean (standard deviation, SD), median (interquartile range, IQR), or count (percentage). BBPS is the Boston Bowel Preparation Scale. BMI is body mass index. Percentages use the column total. Indications are mutually exclusive; findings are overlapping categories. Quartiles use linear interpolation. All 96 matched records had complete values for the listed variables.
\end{tablenotes}
\end{threeparttable}
\end{table*}

\subsection{Inspection States and Reason Ontology}

Physicians drew temporal intervals and selected a state plus one or more reasons. We distinguish three inspection states. \textbf{Inspection-valid (V)} denotes a view suitable for mucosal inspection. \textbf{Visually degraded (D)} denotes inspection compromised by blur (BLUR), lens soiling (LENDIRTY), occlusion (OCCLUSION), red-out (REDOUT), or reflection (REFLECTION). \textbf{Inspection-excluded (E)} denotes procedural time marked INSTRUMENT, SUCTION, or IRRIGATION and removed from effective mucosal inspection. Unannotated time was assigned implicit V. If intervals overlapped, E had priority over D, while the reason target was the union of all covering tags.

The development set contained 892 D intervals (median duration 1.935 s; interquartile range [IQR], 1.23--3.445 s) and 481 E intervals (median 4.03 s; IQR, 2.20--10.24 s). Compiled time fractions were 71.31\% V, 9.15\% D, and 19.55\% E. The eight reasons form a multi-label target. The annotation interface additionally recorded 1,698 spatial clicks, which were used exclusively for exploratory spatial attribution analysis of IntervalSup-GRU (Supplementary Section~S7.7 and Fig.~S12).

Exclusion from inspection-valid time does not imply that a procedure was unnecessary or inappropriate. The resulting measure quantifies inspection opportunity.

\subsection{Causal Inspection Assessment Formulation}

At decision step $t$, the causal model receives frames $x_{1:t}$. It outputs a state probability vector $p_t$ over $z_t\in\{\V,\D,\E\}$ and eight independent reason probabilities $\widehat r_{tj}$. For an aligned crop let $u_t=(t-1)/5$ s, let $u_{T+1}$ be the physical end of the crop, and define $\Delta_t=u_{t+1}-u_t$. The time assigned to state $c$ is
\begin{equation}
 T_c=\sum_{t=1}^{T}\Delta_t\,\mathbf{1}\{\widehat z_t=c\},\qquad c\in\{\V,\D,\E\}.
 \label{eq:state-time}
\end{equation}
Thus, $T_{\mathrm{crop}}=T_{\V}+T_{\D}+T_{\E}$, and the crop-normalized inspection-valid fraction is defined as $F_{\V}^{\mathrm{crop}}=T_{\V}/T_{\mathrm{crop}}$. The denominator represents the duration of the analyzed withdrawal window. Inspection-valid time is a protocol-derived estimate of inspection opportunity. The protocol excludes annotated procedural activity even when mucosa remains partially visible. The clinical time audit closes the final interval at the crop end. Existing state-fraction comparisons use the regular prediction grid.

The formulation distinguishes local state recognition from cumulative clinical measurement. Confusion between D and E changes the interpretation of an interruption without directly altering inspection-valid time. In contrast, misclassification between V and either non-valid state changes the accumulated inspection-valid duration. Consequently, similar frame-level or segment-level recognition scores need not imply similar procedure-level time-estimation accuracy. This distinction motivates evaluating both temporal discrimination and the cumulative consequences of state revisions.

\subsection{IntervalSup: Reliability-Aware Interval Supervision}

\label{sec:intervalsup}

IntervalSup is designed to account for differences in the reliability of clinical temporal annotations. It assigns different supervision strengths to uncertain boundaries, implicitly valid observations, and reason labels. An additional interior-consistency term discourages unnecessary prediction fluctuations within stable intervals. Supplementary Figs.~S16--S18 illustrate the clinical annotation ambiguities and the corresponding supervision weights underlying the IntervalSup objective.

\subsubsection{Boundary-aware supervision}

Let $\mathcal A=\{(s_k,e_k,c_k,R_k)\}_{k=1}^{K}$ be the physician interval set with endpoints $s_k,e_k$, state $c_k\in\{\D,\E\}$ and reason set $R_k$. Compilation produces state $\widetilde z_t$ and the binary reason vector $\widetilde r_t$. Let $d_t$ denote the distance in seconds to the closest annotated endpoint, including endpoints within overlaps. The boundary weight is
\begin{equation}
 b_t=\max\left\{w_{\min},\min\left(1,\frac{d_t}{\tau}\right)\right\},
 \qquad \tau=1.0~\mathrm{s},\quad w_{\min}=0.2 .
 \label{eq:boundary-confidence}
\end{equation}

A 1-s band limits attenuation to five decision intervals on each side of an annotated endpoint. The 0.2 floor retains supervision near short events.

\subsubsection{Implicit-state and reason supervision}

For implicit V, set $a_t=0.5$, $y_t=(0.90,0.05,0.05)$ in V/D/E order and $m_t=0.1$. For explicitly annotated D/E, use $a_t=m_t=1$ and a one-hot target $y_t$ for $\widetilde z_t$. The smaller $m_t$ reflects weaker negative evidence outside annotated intervals. State class weights are $c_{\V}=1.0$, $c_{\D}=2.0$ and $c_{\E}=1.5$. The 0.5 observation weight and soft target retain V as the dominant class with reduced influence. The 0.1 reason weight preserves weak negative evidence.

\subsubsection{Interior consistency and training objective}

Let $\mathcal U$ index all unpadded minibatch steps and $\mathcal I^\circ$ index adjacent pairs within the same window whose two steps lie more than $\tau$ from every annotated endpoint. For each $t\in\mathcal U$, set $w_t=b_t a_t c_{\widetilde z_t}$ and $v_t=b_t m_t$. Cross-entropy (CE), binary cross-entropy (BCE) and total variation (TV) define
\begin{align}
\mathcal L_g&=\frac{\sum_{t\in\mathcal U} w_t\,\mathrm{CE}(y_t,p_t)}
                  {\max(1,\sum_{t\in\mathcal U} w_t)},\\
\mathcal L_r&=\frac{\sum_{t\in\mathcal U}v_t\,\frac{1}{8}\sum_{j=1}^{8}
                        \mathrm{BCE}(\widetilde r_{tj},\widehat r_{tj})}
                  {\max(1,\sum_{t\in\mathcal U} v_t)},\\
\mathcal L_{\mathrm{TV}}&=\frac{\sum_{(t-1,t)\in\mathcal I^\circ}\|p_t-p_{t-1}\|_1}
                  {\max(1,|\mathcal I^\circ|)},\\
\mathcal L_{\mathrm{IS}}&=\mathcal L_g+\mathcal L_r+0.1\,\mathcal L_{\mathrm{TV}}.
\label{eq:intervalsup}
\end{align}
The denominator floors reproduce the implementation. An empty eligible set contributes zero. State class weights act on the compiled class even for the soft V target.

The 0.1 TV coefficient places a secondary smoothing penalty on predictions away from annotated transitions. These constants express fixed annotation assumptions. The component study changes individual rules with the architecture and fitting recipe held fixed to assess their effects (Section~\ref{sec:components}).

Transition-conditioned sampling is an optimization choice. A procedure is sampled in proportion to duration; with probability 0.5, a 128-step (25.6-s) window is constrained to contain a state transition, and otherwise its start is sampled uniformly. Constant-state procedures supply uniformly sampled windows. Transition sampling increases exposure to short D/E episodes during optimization; evaluation retains the original full-sequence prevalence.

\subsection{Context-Adaptive Multi-Expert Prediction}

\begin{figure*}[t]
  \centering
  \includegraphics[width=\textwidth]{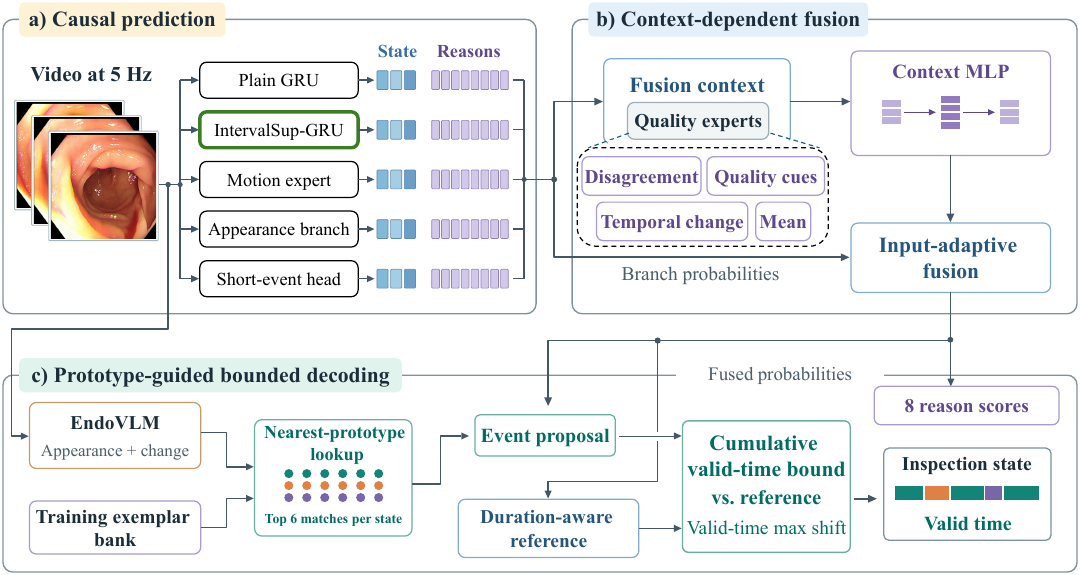}
  \caption{\textbf{IntervalSup-PB architecture.} (a) Five causal branches predict three inspection states and eight reasons. (b) A multilayer perceptron (MLP) uses 24 context features to control fusion. (c) EndoVLM appearance and recent change retrieve the six nearest prototypes per state. Cumulative V time stays within 1.8~s of the reference trajectory at each prefix. Reason scores bypass the state decoder.}
\label{fig:method}
\end{figure*}

IntervalSup-GRU applies the IntervalSup objective to a gated recurrent unit (GRU). It serves as the supervision-only comparator, whereas IntervalSup-PB represents the complete multi-expert prediction and decoding framework. Five branches supply state and reason probabilities for adaptive fusion (Fig.~\ref{fig:method}). The decoder then converts the fused predictions into a time-constrained state sequence (Table~\ref{tab:architecture}).

\begin{table*}[b]
\centering\small
\renewcommand{\arraystretch}{1.15}
\setlength{\tabcolsep}{4pt}
\caption{Architectural components and functional roles of IntervalSup-PB.}\label{tab:architecture}
\begin{tabularx}{\textwidth}{@{}>{\raggedright\arraybackslash}p{99pt}>{\raggedright\arraybackslash}p{120pt}>{\raggedright\arraybackslash}X@{}}
\toprule
\textbf{Category} & \textbf{Architecture or component} & \textbf{Functional role} \\
\midrule
Visual representation & Hybrid visual encoder & Combines EfficientNet-B0 and DINOv2-S/14 features from each frame. \\
Temporal expert & Plain GRU & Models temporal dependencies using the current and past frames. \\
Reliability-aware supervision & IntervalSup & Weights coarse labels by reliability. The temporal backbone is interchangeable. We test GRU, LRCN, TeCNO and MB-Head, and use GRU in the five-branch system. \\
Motion expert & Motion-enhanced GRU & Uses patch-level motion to identify changes in visibility. \\
Appearance expert & EndoVLM branch & Encodes endoscopy-specific appearance cues. \\
Short-event expert & Dense short-event branch & Learns brief interruptions with auxiliary supervision from InfoColon. \\
Adaptive fusion & ContextPool MLP & Assigns context-dependent weights to each expert for each state. \\
Reference decoding & Duration-aware decoder & Generates a causal reference trajectory using state duration. \\
Exemplar retrieval & EndoVLM prototype retrieval & Matches appearance and recent changes to training examples to propose brief revisions when predictions disagree. \\
Constrained refinement & Prototype-guided bounded decoder & Refines short events while limiting cumulative valid-time deviation from the reference at every step. \\
\bottomrule
\end{tabularx}
\end{table*}

\subsubsection{Visual representation and causal temporal modeling}

Frames were encoded independently by frozen ImageNet EfficientNet-B0 \citep{tan2019efficientnet} and the small DINOv2 vision transformer with 14-pixel patches (ViT-S/14) \citep{oquab2023dinov2}. Their 1,664-dimensional concatenated representation underwent input dropout 0.2, layer normalization, a linear projection to 256 dimensions, and Gaussian error linear unit (GELU) activation. A two-layer unidirectional GRU \citep{cho2014learning} with 256 hidden units per layer and 0.1 inter-layer dropout supplied a shared representation to separate linear state and reason heads. The trainable temporal head contained 1,221,899 parameters.

For the GRU comparators, three models with seeds 0, 1, and 2 were trained independently, and state and reason probabilities were averaged at inference. A causal persistence decoder changed state after a candidate remained the argmax for two successive 5-Hz samples. This adds one 0.2-s confirmation interval after the first candidate sample. All decisions used current and past frames only.

\subsubsection{Complementary prediction branches}

The plain GRU provides conventional temporal predictions, and IntervalSup-GRU uses reliability-aware training. A motion expert adds 56-dimensional patch-motion features to a GRU. An appearance branch based on the endoscopy vision-language model (EndoVLM) supplies endoscopy-specific appearance evidence \citep{yi2026endovlm}. A dense branch provides auxiliary short-event evidence. Each branch yields three state probabilities and eight reason probabilities.

The dense short-event branch learns the Enze clinical task from 60 local procedures and a separate seven-category task from the 100 labelled SNUH training procedures. Each task retains its native targets. Model selection for this branch uses the 12 Enze validation procedures.

\subsubsection{Context-dependent fusion}

Because the reliability of each expert may vary across inspection conditions, we employ context-dependent fusion. The fusion module uses branch predictions, inter-expert disagreement, recent temporal changes, and auxiliary image-quality cues to determine state-specific mixture weights. Fusion receives 15 log state probabilities and 40 reason probabilities. The 24-dimensional causal context comprises the three state-wise means, three standard deviations across experts, nine differences in the mean state posterior at lags of 1, 5 and 15 steps, and nine auxiliary frame-quality logits (two binary and seven category logits) from the frozen InfoColon classifiers \citep{choi2026infocolon}.

The ContextPool multilayer perceptron (MLP) applies layer normalization, a 24-to-32 linear projection, a Gaussian error linear unit and a 32-to-20 projection. Its outputs control 15 class-specific mixture weights, one reason adjustment, three class biases and one temperature.

\begingroup
\addtolength{\abovedisplayskip}{2.5pt}
\addtolength{\belowdisplayskip}{2.5pt}
For one fusion model, let $p_{t,i,k}$ denote the probability that branch $i$ assigns to state $k$ at step $t$. The context MLP generates nonnegative expert weights $\alpha_{t,i,k}$, state-logit adjustments $\beta_{t,k}$, a positive temperature $\mathcal T_t$ and a shared reason coefficient $\gamma_t$. For each state, the weights satisfy
\begin{equation}
 \sum_{i=1}^{5}\alpha_{t,i,k}=1,\qquad k\in\{\V,\D,\E\}.
 \label{eq:pool-weights}
\end{equation}
ContextPool floors input probabilities at $10^{-8}$ before taking \mbox{logarithms}. Normalization across states gives
\begin{equation}
 q_{t,k}=\operatorname{softmax}_{k}\!\left(
 \frac{\sum_{i=1}^{5}\alpha_{t,i,k}\log p_{t,i,k}+\beta_{t,k}}
      {\mathcal T_t}\right).
 \label{eq:pool-states}
\end{equation}
\begingroup\predisplaypenalty=0
For reason $j\in\{1,\ldots,8\}$, let $r_{t,i,j}$ be the prediction from branch $i$. We use the dense short-event branch ($i=5$) to correct the mean probability across all five branches.
\begin{align}
 \bar r_{t,j}&=\frac{1}{5}\sum_{i=1}^{5}r_{t,i,j},\label{eq:pool-reason-mean}\\
 \hat r_{t,j}&=\operatorname{clip}_{\epsilon}\!\left[
 \bar r_{t,j}+\gamma_t(r_{t,5,j}-\bar r_{t,j})\right].
 \label{eq:pool-reason}
\end{align}
\endgroup\endgroup
A positive $\gamma_t$ moves the mean toward the dense branch, while a negative value moves it away. Clipping restricts each result to $[\epsilon,1-\epsilon]$ with $\epsilon=10^{-5}$. We average the state and reason probabilities of three independently trained fusion models. Below, $q$ denotes the resulting ensemble posterior.

The fusion module is optimized using out-of-fold expert predictions to reduce in-sample stacking bias. Its training objective jointly considers state-probability estimation, near-boundary prediction, reason attribution, cumulative time accuracy, short-event recovery, and false-transition suppression, as detailed in Supplementary Section~S3.

For probability-based evaluation, we additionally apply a context-dependent temperature calibration to the fused state probabilities. Its four coefficients are fitted and selected exclusively using five-fold out-of-fold predictions from the 60 training procedures, with a nested 48/12 fitting and selection split. The coefficients are frozen before test application, without using the 24 test annotations. This calibration does not alter reason probabilities or decoded state sequences. Supplementary Section~S3.3 details the calibration procedure.

\subsection{Prototype-Guided Bounded Decoding}

\label{sec:prototype}

\subsubsection{Duration-aware reference decoding}

The reference combines a two-sample hold with a directional path. For each alternative state $k$, let $m_{t,k}$ be the log probability ratio to the current state corrected for cumulative valid time, and let $h_t$ estimate proximity to an annotated boundary. Starting with zero evidence, we update
\begin{align*}
A_{t,k}&=\max\{0,\,0.55A_{t-1,k}\\[-2pt]
&\hspace{32pt}+\operatorname{clip}(m_{t,k},-1.3,1.3)\},\\
g_t&=\operatorname{clip}(1-0.45(h_t-0.20),0.60,1.30),\\
\tau_V&=1.00,\qquad \tau_D=\tau_E=0.65.
\end{align*}
Among alternatives with $m_{t,k}>0$, the largest positive excess $A_{t,k}-g_t\tau_k$ triggers a switch and resets the evidence. Otherwise the state persists. Arbitration at disagreement onset, a reason-conditioned update and an eleven-bin duration filter produce the reference (Supplementary Section~S4.2).

This decoder defines the cumulative inspection-valid-time trajectory against which we constrain revisions. It also serves as a matched comparator that shares all fused probabilities with IntervalSup-PB and omits prototype-guided refinement. The reference trajectory is generated entirely from model predictions and does not use annotated states or future frames during inference.

\subsubsection{Short-event prototype retrieval}

Short inspection interruptions may be difficult to distinguish from transient prediction fluctuations using posterior probabilities alone. We therefore introduce additional evidence from representative training observations. The prototype library contains stable inspection-valid exemplars and short annotated D or E events. Retrieval combines endoscopic appearance with recent temporal changes to identify similar observations and support candidate state revisions.

We extract the 1,536-dimensional embedding $\mathbf f_t$ using the frozen visual branch of EndoVLM \citep{yi2026endovlm}. It concatenates the 768-dimensional class token and the mean of normalized patch tokens from a 160-pixel input. We use only visual features in the stream. Let $\nu$ denote $\ell_2$ normalization. At 5~Hz, the difference over three steps spans 0.6~s. With zero-based frame indices for retrieval, we construct
\begin{equation}
\mathbf u_t=\nu\bigl([\nu(\mathbf f_t),\,0.65\,\nu(\mathbf f_t-\mathbf f_{\max(0,t-3)})]\bigr).
\end{equation}

The training library samples stable, high-confidence implicit V examples and the first four samples of each annotated D/E episode of at most 2~s. The mean cosine similarity of $\mathbf u_t$ to the six nearest examples of each class, standardized on fitting procedures, gives $s_{t,k}$. A causal proposal path uses $\log q_{t,k}+0.15s_{t,k}$. For D/E proposals the base entry threshold is $\tau_{\mathrm{proposal}}=0.73\times0.65=0.4745$ before boundary modulation. We screen proposals against the reason-conditioned path at a margin of 0.40, with a 0.60 penalty for entering V. Revisions then compete against a duration-aware reference decoder state $b^{\mathrm{ref}}_t$.

\subsubsection{Prefix-bounded state refinement}

Although prototype retrieval can provide evidence for recovering transient events, unrestricted state revisions may introduce cumulative errors in inspection-time accounting. We therefore constrain each proposed revision relative to the trajectory of the duration-aware reference decoder.

If a candidate state $c_t$ replaces $b^{\mathrm{ref}}_t$, the inspection-valid-time count changes by $\delta_t=\mathbf{1}\{c_t=\V\}-\mathbf{1}\{b^{\mathrm{ref}}_t=\V\}$. Starting at $B_0=0$, the decoder accepts a revised prefix only while $|B_{t-1}+\delta_t|\leq9$ and advances the count by $\delta_t$ when the revision is used. At episode onset, the decoder accepts a proposal only when the prototype score difference plus 0.52 times the state probability difference (candidate minus reference) exceeds $0.05+0.22\,\mathbf{1}\{c_t=\V\}$ plus a signed feedback term $0.30\delta_t\tanh((B_{t-1}+0.35\delta_t)/3)$ that discourages further drift. When a revision would exceed the bound, the remaining span reverts to the reference. Transitions between D and E conserve V time.

For the accumulated inspection-valid time on the decision grid, the constraint is
\begin{equation}
\left|T_{\V}^{\mathrm{PB}}(t)-T_{\V}^{\mathrm{ref}}(t)\right|\leq 1.8\,\mathrm{s}
\quad\text{for every } t .
\label{eq:pb-bound}
\end{equation}
This constraint limits the cumulative effect of prototype-guided revisions at every temporal prefix. Clinical estimation accuracy is evaluated separately against the annotation-derived reference. Supplementary Section~S4 gives the proposal thresholds and selection procedure.

\subsection{Training and Comparator Models}

\begin{table*}[t]
\centering\small
\renewcommand{\arraystretch}{1.15}
\setlength{\tabcolsep}{4pt}
\caption{Taxonomy of comparator models and their evaluation objectives.}\label{tab:taxonomy}
\begin{tabularx}{\textwidth}{@{}>{\raggedright\arraybackslash}p{106pt}>{\raggedright\arraybackslash}p{176pt}>{\raggedright\arraybackslash}X@{}}
\toprule
\textbf{Category} & \textbf{Comparator models} & \textbf{Comparison objective} \\
\midrule
Frame-based & Frame & Measure the contribution of temporal context. \\
Recurrent & GRU, LRCN & Evaluate recurrent temporal modeling. \\
Temporal convolution & TeCNO, MS-TCN++ & Evaluate causal temporal convolution. \\
Attention-based & Causal Transformer & Assess attention over past and current observations. \\
Hybrid temporal & MB-Head & Test complementary temporal aggregation mechanisms. \\
End-to-end image & ResNet-50, EfficientNet-B0, ConvNeXt-T & Assess jointly trained image representations. \\
End-to-end video & TSM, R(2+1)D, Video Swin, MViTv2, TimeSformer, VideoMAE & Compare spatiotemporal architectures that process video clips. \\
Foundation models & V-JEPA~2, LemonFM & Assess pretrained visual representations. \\
Supervision controls & Plain and IntervalSup supervision for GRU, LRCN, TeCNO and MB-Head & Isolate the effect of supervision within each backbone. \\
Supervision-only model & IntervalSup-GRU & Quantify the additional effect of the full system beyond IntervalSup supervision alone. \\
Decoder control & Duration-aware reference decoder & Isolate bounded refinement with identical fused probabilities. \\
\bottomrule
\end{tabularx}
\end{table*}

Table~\ref{tab:taxonomy} groups the comparators by the question each comparison addresses. The shared-feature temporal-head study compared Frame, LRCN \citep{donahue2015long}, GRU \citep{cho2014learning}, TeCNO \citep{czempiel2020tecno}, MS-TCN++ \citep{li2020ms}, a causal Transformer \citep{vaswani2017attention,czempiel2021opera}, and MB-Head. The Frame, GRU, LRCN, TeCNO, causal Transformer, and MB-Head architecture controls use plain supervision. MB-Head fused identity, causal dilated-convolution, GRU, and exponential-memory branches. IntervalSup was paired with multiple trunks to separate supervision effects from architecture effects. The Supplementary Information includes the complete baseline map and citations for frozen encoders, end-to-end image controls, the Temporal Shift Module (TSM) \citep{lin2019tsm}, a residual network with factorized spatial and temporal convolutions (R(2+1)D) \citep{tran2018closer}, Video Swin \citep{liu2022video}, Multiscale Vision Transformers version 2 (MViTv2) \citep{li2022mvitv2}, TimeSformer, a space--time attention model \citep{bertasius2021space}, and video masked autoencoders (VideoMAE) \citep{tong2022videomae}.

End-to-end image and clip controls were exploratory single-seed runs, reported separately from the feature-matched three-seed study. The primary hybrid-feature models used batch size 32, 2,000 configured windows per epoch (62 complete minibatches), at most 40 epochs, and adaptive moment estimation with decoupled weight decay (AdamW) at a maximum learning rate $5\times10^{-4}$, weight decay 0.01, a one-cycle schedule with 10\% warm-up, mixed precision when available, and gradient-norm clipping at 5. Early-stopping patience was eight epochs. The retained checkpoint maximized the equally weighted mean of validation State macro-F1 and validation mean average precision (mAP) across reasons. Checkpoint selection used validation data. The hybrid causal Transformer follows the same fitting recipe and three seeds. A separate EfficientNet-B0 feature condition is evaluated in the Supplementary Information. Supplementary Sections~S3 and S5 report training trajectories, per-seed results, and architecture-specific budgets for the fixed-split computational evaluation.

A controlled component study was conducted using the hybrid-feature GRU of IntervalSup-GRU to isolate the effects of individual supervision mechanisms. Eight conditions comprise the full objective, plain supervision, and six interventions: unit endpoint weights, unit implicit V weight, a hard implicit V target, their combined implicit V change, uniform inside/outside reason weights, and a zero interior-consistency coefficient. Each condition uses seeds 0, 1, and 2 under the shared 40-epoch recipe. Unit endpoint weights retain the 1-s interior mask. Uniform reason-observability weights retain endpoint weighting. Features, architecture, patient split, class weights, sampler, and optimization remain fixed. Supplementary Section~S6 provides the intervention definitions, learning trajectories, and per-seed results.

Two additional frozen visual controls use Video Joint Embedding Predictive Architecture 2 (V-JEPA~2) \citep{assran2025v} and the surgical perception foundation model LemonFM \citep{che2026lemon}. V-JEPA~2 consumes six trailing input samples, while LemonFM encodes the current image and a causal feature difference. Both update visual features every 0.4~s, emit decisions every 0.2~s and use the same three-seed causal prediction head and two-sample confirmation. Each uses the same 48 fitting and 12 checkpoint-selection procedures, disjoint from the 24 test cases. These two controls match each other in training protocol. IntervalSup-PB uses a larger fusion representation.

\subsection{Evaluation Metrics and Statistical Analysis}

\begin{table*}[b]
\centering\small
\renewcommand{\arraystretch}{1.15}
\setlength{\tabcolsep}{4pt}
\caption{Evaluation dimensions, metrics and their interpretations. Arrows indicate the preferred direction. Measures without arrows describe distributions, agreement, associations or the operating rate.}\label{tab:dimensions}
\begin{tabularx}{\textwidth}{@{}>{\raggedright\arraybackslash}p{102pt}>{\raggedright\arraybackslash}p{176pt}>{\raggedright\arraybackslash}X@{}}
\toprule
\textbf{Evaluation dimension} & \textbf{Evaluation metrics} & \textbf{Evaluation objective} \\
\midrule
State discrimination & State macro-F1~$\uparrow$, AUROC~$\uparrow$, AUPRC~$\uparrow$ & Distinguish the three inspection states. \\
Probability calibration & ECE~$\downarrow$, NLL~$\downarrow$, Brier score~$\downarrow$ & Assess calibration and probabilistic accuracy. \\
Reason attribution & Reason AP~$\uparrow$, reason mAP~$\uparrow$ & Identify reasons for inspection interruptions. \\
Temporal segmentation & SegF1@10/25/50~$\uparrow$, edit score~$\uparrow$ & Measure segment overlap and sequence similarity. \\
Event detection & Event precision~$\uparrow$, event recall~$\uparrow$ & Assess detection of D/E interruptions. \\
Short-event recovery & Short-event recall~$\uparrow$ & Quantify recovery of events lasting at most 2~s. \\
Boundary localization & Onset and offset MAE~$\downarrow$,\newline joint boundary recovery~$\uparrow$ & Measure timing errors and recovery of both endpoints. \\
Temporal stability & D/E segments per minute, interior stability & Characterize fragmentation and consistency away from annotated boundaries. \\
Boundary probabilities & Near-endpoint NLL~$\downarrow$, Brier score~$\downarrow$, accuracy~$\uparrow$ & Assess predictions within 1~s of annotated endpoints. \\
Clinical time agreement & Valid-time MAE~$\downarrow$, bias, Pearson correlation~$\uparrow$, Bland--Altman limits & Compare valid time and state fractions with annotation-derived values. \\
Clinical association & Spearman rank correlation & Relate time fractions to bowel preparation scores. \\
Runtime performance & Forward latency~$\downarrow$, decision rate,\newline 95th-percentile replay latency~$\downarrow$ & Assess whether software meets the 5-Hz update schedule. \\
\bottomrule
\end{tabularx}
\end{table*}

Table~\ref{tab:dimensions} separates probability quality, sequence consistency, event recovery and cumulative time agreement from runtime performance. State macro-F1 uses raw probability argmax and averages the harmonic mean of precision and recall across V/D/E, assigning zero to an absent class. For a procedure with $n$ steps, expected calibration error (ECE) is $\sum_{b=1}^{15}|B_b|\,|\mathrm{acc}(B_b)-\mathrm{conf}(B_b)|/n$, where $B_b$ is an equal-width bin of maximum state probability. Empty bins contribute zero \citep{guo2017calibration}. ECE is averaged across patients. The multiclass Brier score sums squared errors across states at each step. Negative log likelihood (NLL) is $-\log p_t(\widetilde z_t)$. Probability-based endpoints include class-specific area under the receiver operating characteristic curve (AUROC) and area under the precision--recall curve (AUPRC). Reason average precision (AP) is defined within a patient when both positive and negative steps are present. Patient-macro reason mean AP (mAP) averages eligible reasons within each patient, then averages patients. We also report pooled AP and eligible-patient counts.

For the primary system comparison, NLL, Brier score, and ECE for the fused predictor are computed after the additional evaluation calibration. The original GRU comparators retain their uncalibrated probabilities. Table~S23C and Fig.~S25 report sensitivity analyses under matched calibration protocols. All decoder comparisons use identical pre-calibration fused inputs.

Temporal metrics use the decoded sequence \citep{farha2019ms,li2020ms}. Segmental F1 greedily matches same-state segments one-to-one at intersection-over-union (IoU) thresholds of 0.10, 0.25, and 0.50. SegF1@50 denotes segmental F1 at the 0.50 threshold. Edit score is normalized Levenshtein similarity between collapsed state sequences. The 327 original physician-annotated intervals in the 24 test procedures yielded 324 contiguous D/E reference events after interval compilation and overlap resolution. Event-level evaluation uses these compiled events. Among them, 134 lasted at most 2~s. D/E event precision and recall use maximum-cardinality one-to-one matching between D/E events of the same class at IoU $\geq0.30$, with total IoU breaking ties. Onset delay is predicted minus reference onset among matched events. Predicted D/E segments per minute quantify fragmentation. State-fraction agreement is assessed by Pearson correlation, mean absolute error (MAE), mean prediction-minus-reference bias, and descriptive Bland--Altman limits of agreement (bias $\pm1.96$ standard deviations).

Development endpoints are calculated within each procedure and then macro-averaged, unless explicitly labelled pooled. Primary 95\% confidence intervals (CIs) use 2,000 patient-bootstrap resamples. Paired ensemble contrasts use per-patient metrics computed after probability averaging, with 10,000 paired patient resamples. The archived eight-comparator ensemble screen used bootstrap-tail probabilities with Holm adjustment by endpoint \citep{holm1979simple}. Mean seed scores are reported separately as descriptive replication summaries. The matched GRU contrast addresses the incremental supervision effect; the TeCNO contrast compares fitted pipelines.

Independent-cohort metrics pool 4-s clips. State recalibration uses $\operatorname{softmax}\!\left(\log(\bar p+10^{-6})+(0,b_{\D},b_{\E})\right)$, where $\bar p$ is the mean posterior over a clip. The historical grid used $[-1,3]^2$ with step 0.1. We retained the first maximizer. Both models reached the lower E bound. We repeated the calibration-only search with symmetric bounds of $\pm5$, $\pm8$ and $\pm16$ and step 0.1. On expanded grids, ties favoured smaller bias norms, then increasing coordinate order. All fits used the original 144 clips from three calibration patients. We scored each fixed fit on 344 clips from 13 disjoint patients and used 10,000 paired patient-cluster draws, conditional on the calibration sample. Unadapted predictions are used for the primary clip-transfer comparison.

Post-hoc analyses stratified fixed test predictions by endpoint distance ($\leq1$, $(1,3]$, $>3$~s) and reference duration ($\leq2$, $(2,5]$, $>5$~s). Interior pairs shared a compiled state and both steps lay more than 1~s from any endpoint. We compared argmax and two-, three- and five-sample persistence across six ensembles. The GRU comparators used two samples. Diagnostics used 2,000 patient-bootstrap draws, preserving all events per patient for pooled recall (Tables~S31--S33). We used gradient-weighted class activation mapping (Grad-CAM) \citep{selvaraju2017grad} for qualitative inspection of IntervalSup-GRU predictions.

For matched ensembles, we measured patient-mean event precision and pooled recall for all D/E events and for the subset lasting at most 2~s. Joint recovery is the fraction of all D/E events matched with both endpoints within a given tolerance (0.4, 1 or 2~s). Onset and offset mean absolute error used the reference events matched by both models in each pair. Near-endpoint negative log likelihood (NLL), Brier score and accuracy were patient means within 1 s of annotated endpoints. Pointwise percentile intervals used 10,000 paired resamples of 24 patients with all their events. The four backbone comparisons share patients and are dependent. The endpoint intervention uses the archived three-seed hybrid-GRU fits.

The clinical association audit joins the 24 test IDs to the verified clinical workbook. It measures the difference between recorded nominal withdrawal time and $T_{\V}$ and compares predicted $T_{\V}$ with the compiled reference on the same crop. Occlusion and lens-soiling burden use above-threshold reason outputs within decoded D at the frozen thresholds 0.5244 and 0.0195 (Table~S23D). Their union counts a window once. Spearman rank correlations with the Boston Bowel Preparation Scale (BBPS) use fractions of total crop duration. Patient-level bootstrap intervals quantify sampling uncertainty. For each correlation, we compared the absolute Spearman coefficient with 10,000 permutations of patient pairings.

We froze the IntervalSup-PB models, prototype library and decoder before replaying the 24 fixed test procedures (Supplementary Section~S3.2). Post-hoc endpoints are patient-mean event precision, pooled short-event recall (reference duration at most 2~s), joint endpoint recovery within 1~s, and patient-mean NLL within 1~s of annotated boundaries. Joint recovery uses all 324 compiled D/E events. We computed pointwise intervals from 10,000 paired patient-bootstrap draws. Two-sided probabilities for paired model contrasts use 10,000 random assignments that swap model labels within procedures; pooled ratios are recomputed after each swap. We report raw and Holm-adjusted probabilities. We first applied Holm correction separately to five families. The original family comprised six locked candidates, two GRU comparators and ten endpoints ($6\times2\times10=120$ tests). All 120 tests entered the adjustment, including 100 contrasts involving the other five candidates. The remaining families comprised two foundation controls across ten endpoints (20), ten decoder ablations across seven endpoints (70), three paired window comparisons (3) and three clinical fractions from each of three sources correlated with BBPS (9). These five families comprise 222 tests. We adjusted two additional exploratory families separately for expert and fusion ablations (46 tests) and synthetic perturbations (36 tests), using 100,000 paired random swaps per contrast (Supplementary Section~S7.3). The backbone and model comparisons reuse patients. The landmark-pilot sensitivity analysis reports a descriptive comparison of the full test cohort and its 14-case subset using the same frozen predictions and endpoint definitions.

\subsection{Full-Procedure Assessment and Software Replay}
\begin{table*}[!b]\renewcommand{\arraystretch}{1.29}\centering\small
\caption{Effect of supervision within four backbones and performance of the frozen decoder on the same 24 procedures. Bold scores mark the better value within each pair, including ties.}
\label{tab:matched}
\begin{tabular}{@{}llrrrrr@{}}\toprule
Backbone & Supervision or decoder & State macro-F1 $\uparrow$ & SegF1@50 $\uparrow$ & Edit $\uparrow$ & Reason mAP $\uparrow$ & ECE $\downarrow$ \\
\midrule\multicolumn{7}{l}{\emph{A. Same hybrid features and backbone, mean of three separately scored training seeds}} \\
LRCN & Plain & 0.708 & 52.8 & 72.5 & 0.561 & \textbf{0.074} \\
 & \textbf{IntervalSup} & \textbf{0.718} & \textbf{53.6} & \textbf{73.3} & \textbf{0.574} & 0.078 \\
TeCNO & Plain & \textbf{0.705} & 49.5 & 68.1 & 0.534 & 0.095 \\
 & \textbf{IntervalSup} & 0.702 & \textbf{50.2} & \textbf{69.3} & \textbf{0.545} & \textbf{0.081} \\
MB-Head & Plain & 0.706 & 53.0 & 72.9 & 0.558 & 0.105 \\
 & \textbf{IntervalSup} & \textbf{0.712} & \textbf{54.1} & \textbf{74.7} & \textbf{0.568} & \textbf{0.074} \\
GRU & Plain & 0.712 & 53.0 & 74.6 & 0.562 & 0.077 \\
 & \textbf{IntervalSup} & \textbf{0.722} & \textbf{56.8} & \textbf{76.2} & \textbf{0.583} & \textbf{0.068} \\
\midrule\multicolumn{7}{l}{\emph{B. Same frozen fused probabilities, one prediction sequence per procedure}} \\
Fusion & Duration-aware reference decoder & \textbf{0.746} & \textbf{61.29} & 77.70 & \textbf{0.623} & \textbf{0.052} \\
Fusion & IntervalSup-PB (Ours) & \textbf{0.746} & 61.13 & \textbf{77.76} & \textbf{0.623} & \textbf{0.052} \\
\bottomrule\end{tabular}
\end{table*}

The models were developed on physician-defined withdrawal crops. The full-procedure evaluation uses the archived offline withdrawal localizer (Supplementary Section~S9) to set the start and end from the same original video as the manual window. The archived-crop evaluation and full-recording replay constitute distinct input-processing protocols. The former uses the archived withdrawal crops, whereas the latter reconstructs the withdrawal input from the original full recording and initializes the causal model at the corresponding window start. The manual and automatic replays use the same spatial crop and annotation-derived $T_{\V}$ reference. The pipeline comprises withdrawal localization, 5-Hz causal state and reason estimation, and accumulation of inspection-valid time for display. In the runtime benchmark we evaluate inspection and overlay within the withdrawal video. We evaluate full-procedure localization separately with paired errors (Fig.~\ref{fig:workflow}).

We measured median and 90th-percentile forward latency for the original IntervalSup-GRU after warm-up. Benchmarks used a central processing unit (CPU) with 32-bit floating-point precision (FP32) and the RTX 3060 graphics processing unit (GPU) in 16-bit floating-point precision (FP16) or FP32. The primary ensemble shared both encoders across its three GRU heads. Forward timings exclude decoding, resizing, host--device transfer and display. We also timed both streaming models directly on the same GPU, synchronizing each forward pass on a device-resident input. Each model contributed 200 timed decisions after 20 warm-up decisions on each of three excerpts (Supplementary Section~S9).

In a separate software overlay benchmark on the same GPU, three prerecorded 400$\times$400-pixel colonoscopy excerpts were replayed at 25 frames/s. Each run contained 5~s of warm-up followed by 60~s of measurement. The ensemble ran at 5~Hz with one frame per decision and the two-sample persistence rule. We timed scheduled release of each decision frame through video decoding, resizing, transfers, inference, state decoding, overlay composition, and receipt of the presentation-completion event from the X Window System (X11). The application redrew the overlay at the replay rate and retained the latest state between decisions on the 60-Hz desktop. For confirmed state changes, timing started at the first supporting decision frame. Supplementary Section~S9 gives the display protocol.

We also ran a matched replay of IntervalSup-PB and the original IntervalSup-GRU baseline. Three raw H.264 video excerpts contributed 15 warm-up decisions and 60 measured decisions per model and excerpt. The full representation, decoder and overlay ran at 5~Hz. Timing spans scheduled frame release through X11 presentation feedback. Per-step replay outputs agreed with the frozen prefix computation. Live video acquisition and optical display scan-out are outside this timing interval.
\section{Results}
\label{sec:results}

\begin{table*}[t]\renewcommand{\arraystretch}{1.37}
\centering
\caption{Causal backbone controls and the complete prediction pipeline on 24 withdrawals. Bold values indicate the best score within each evaluation protocol.}
\label{tab:selected}
\begin{threeparttable}
\small
\begin{tabular}{@{}lrrrrr@{}}
\toprule
Model & State macro-F1 $\uparrow$ & SegF1@50 $\uparrow$ & Edit $\uparrow$ & Reason mAP $\uparrow$ & ECE $\downarrow$ \\
\midrule\multicolumn{6}{l}{\emph{A. Shared hybrid input, mean of three separately scored training seeds}} \\
Frame \citep{tan2019efficientnet,oquab2023dinov2} & 0.600 & 32.2 & 37.3 & 0.412 & 0.069 \\
GRU \citep{cho2014learning} & 0.712 & 53.0 & 74.6 & 0.562 & 0.077 \\
LRCN \citep{donahue2015long} & 0.708 & 52.8 & 72.5 & 0.561 & 0.074 \\
TeCNO \citep{czempiel2020tecno} & 0.705 & 49.5 & 68.1 & 0.534 & 0.095 \\
MB-Head (plain) \citep{cho2014learning,farha2019ms} & 0.706 & 53.0 & 72.9 & 0.558 & 0.105 \\
Causal Transformer \citep{vaswani2017attention} & 0.610 & 31.0 & 55.1 & 0.425 & 0.087 \\
\addlinespace[2pt]
\textbf{IntervalSup-GRU} & \textbf{0.722} & \textbf{56.8} & \textbf{76.2} & \textbf{0.583} & \textbf{0.068} \\
\midrule\multicolumn{6}{l}{\emph{B. Frozen ensemble predictions, one sequence per procedure}} \\
IntervalSup-GRU & 0.728 & 58.11 & 76.71 & 0.594 & 0.065 \\
IntervalSup-PB (Ours) & \textbf{0.746} & \textbf{61.13} & \textbf{77.76} & \textbf{0.623} & \textbf{0.052} \\
\bottomrule
\end{tabular}
\begin{tablenotes}[flushleft]\footnotesize
\item Panel A isolates the temporal backbone under a shared 40-epoch recipe. Panel B compares IntervalSup-GRU with IntervalSup-PB, which adds visual inputs, fusion and bounded decoding. Contrast scores within panels. See Supplementary Section~S5 for per-seed results.
\end{tablenotes}
\end{threeparttable}
\end{table*}

\begin{table*}[b]\renewcommand{\arraystretch}{1.37}
\centering\small
\caption{Component analysis in the primary hybrid-feature GRU. Every condition uses the same frozen EfficientNet-B0 plus DINOv2 features, GRU architecture, patient split, fitting recipe, and seeds 0--2. Values are mean $\pm$ SD of three seed-specific patient-macro scores. Best mean performance in each column is bold.}
\label{tab:primary-ablation}
\begin{tabular}{@{}lrrrr@{}}\toprule
Condition & State macro-F1 $\uparrow$ & SegF1@50 $\uparrow$ & Edit $\uparrow$ & Reason mAP $\uparrow$ \\ \midrule
Unit endpoint weights & $0.711 \pm 0.002$ & $54.22 \pm 1.54$ & $71.03 \pm 5.87$ & $\mathbf{0.584 \pm 0.005}$ \\
Implicit V weight 1 & $0.712 \pm 0.011$ & $54.18 \pm 2.56$ & $73.82 \pm 3.39$ & $0.583 \pm 0.010$ \\
Hard implicit V target & $0.721 \pm 0.006$ & $54.70 \pm 0.64$ & $75.89 \pm 0.73$ & $0.574 \pm 0.011$ \\
Hard implicit V, weight 1 & $0.706 \pm 0.016$ & $51.97 \pm 3.00$ & $73.60 \pm 2.78$ & $0.577 \pm 0.012$ \\
Uniform reason observability & $0.707 \pm 0.011$ & $53.98 \pm 2.42$ & $75.73 \pm 1.11$ & $0.539 \pm 0.020$ \\
Interior-consistency coefficient 0 & $0.720 \pm 0.008$ & $56.57 \pm 0.46$ & $75.83 \pm 1.97$ & $0.582 \pm 0.003$ \\
Plain supervision & $0.712 \pm 0.005$ & $53.00 \pm 1.53$ & $74.61 \pm 3.49$ & $0.562 \pm 0.010$ \\
\addlinespace[2pt]
\textbf{IntervalSup-GRU} & $\mathbf{0.722 \pm 0.008}$ & $\mathbf{56.79 \pm 0.03}$ & $\mathbf{76.25 \pm 1.76}$ & $0.583 \pm 0.001$ \\
\bottomrule\end{tabular}
\par\smallskip\begin{minipage}{\textwidth}\footnotesize The implicit V weight and soft target are changed separately and jointly. Unit endpoint weights retain the original 1-s interior-consistency mask. Uniform reason observability retains endpoint weighting. Class weights and transition sampling remain fixed. Full protocol, per-seed records, and descriptive paired CIs appear in Tables~S20--S22.\end{minipage}
\end{table*}

\subsection{Temporal Characteristics of Inspection Interruptions and Clinical Supervision}

Physicians marked nearly twice as many degradation intervals as exclusions, yet the median D interval lasted less than half as long as the median E interval (1.94 versus 4.03~s, Fig.~S1). At 5~Hz, a typical D interval spans about ten samples. A one-sample shift in one endpoint corresponds to about 10\% of the median D duration and 5\% of the median E duration. The same timing uncertainty therefore has a larger proportional effect on the shorter events.

Implicit V accounted for 71.31\% of the compiled timeline (Table~S2). This dominant state was inferred from gaps between marked events, so an omitted interruption also became a V training target. Reason coverage varied from 21 intervals for lens soiling to 692 for occlusion (Table~S3).

The annotation profiles reveal two complementary challenges for continuous inspection assessment. Frequent, short degradation events require sensitivity to rapid visual transitions, whereas longer procedural exclusions require temporal consistency despite changing visual appearances. These characteristics motivate a framework that jointly addresses local evidence, temporal context, and the reliability of clinical supervision.

\begin{table*}[t]\renewcommand{\arraystretch}{1.25}\centering\footnotesize
\caption{Paired effects of IntervalSup on 24 fixed test withdrawals. Differences are IntervalSup minus plain supervision. Brackets show pointwise 95\% intervals from 10,000 paired patient resamples.}
\label{tab:event-paired}
\begin{tabular}{@{}lrrrrr@{}}\toprule
Backbone & Event precision $\uparrow$ & Short recall $\uparrow$ & Joint boundary, 1 s $\uparrow$ & Near-endpoint NLL $\downarrow$ & ECE $\downarrow$ \\ \midrule
GRU & \textbf{+4.90} [+0.26, +9.78] & \textbf{+5.97} [+0.61, +12.80] & \textbf{+3.70} [$-$0.92, +8.75] & $-$0.088 [$-$0.120, $-$0.056] & +0.004 [$-$0.009, +0.017] \\
LRCN & +2.06 [$-$1.39, +5.25] & +0.75 [$-$5.36, +5.81] & 0.00 [$-$2.79, +2.97] & $-$0.043 [$-$0.092, +0.006] & +0.007 [$-$0.008, +0.021] \\
TeCNO & +1.60 [$-$1.07, +4.30] & +4.48 [$-$1.64, +10.37] & +3.09 [+0.33, +5.65] & $-$0.165 [$-$0.222, $-$0.111] & $-$0.004 [$-$0.020, +0.010] \\
MB-Head & +2.54 [$-$0.53, +5.76] & +4.48 [0.00, +10.08] & +1.23 [$-$2.54, +5.43] & \textbf{\boldmath $-$0.231} [$-$0.318, $-$0.149] & \textbf{\boldmath $-$0.014} [$-$0.030, +0.002] \\
\bottomrule\end{tabular}
\par\smallskip\footnotesize The first three columns report percentage-point changes. Event precision is a patient mean. Short recall pools 134 events of at most 2 s. Joint boundary recovery uses all 324 D/E events and requires both endpoints within tolerance. Bold highlights the best point estimate in each column. $\uparrow$ indicates higher is better and $\downarrow$ indicates lower is better. All outputs average probabilities across seeds.
\end{table*}

\begin{figure*}[!b]
\centering\includegraphics[width=\textwidth]{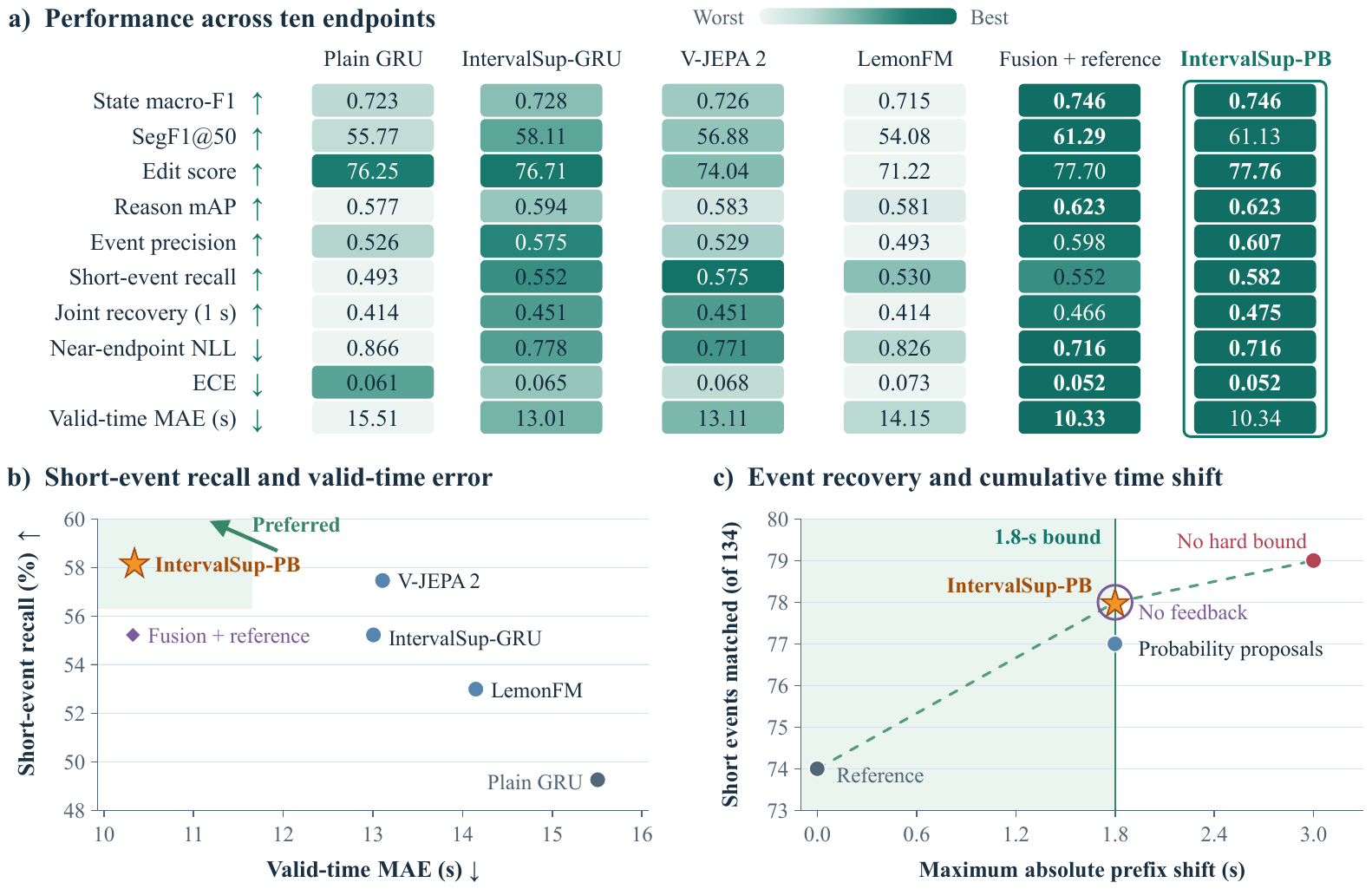}
\caption{\textbf{Joint benchmarking of transient event recovery and inspection-time accuracy.} (a) Point estimates on 24 withdrawals. SegF1@50 and edit use a 0--100 scale. Joint recovery requires both endpoints within 1~s. Near-endpoint NLL uses steps within 1~s of an endpoint. Arrows show the preferred direction, shading ranks the values within each row and bold indicates the best value, including ties. (b) Higher short-event recall and lower valid-time mean absolute error (MAE) place models nearer the upper left. (c) Decoders with identical fused probabilities (Table~\ref{tab:prototype-ablation}, with complete ablations in Table~S23). The horizontal axis shows the largest absolute cumulative valid-time shift from the duration-aware reference over all prefixes. The shaded region extends to 1.8~s. The dashed line connects the reference decoder, IntervalSup-PB and the decoder without a hard bound. The ring and star coincide at 78 matches.}
\label{fig:evidence}
\end{figure*}

\subsection{Effects of Reliability-Aware Supervision on Temporal Learning}
\label{sec:interval-effects}

IntervalSup increased mean segmental F1 at 50\% overlap (SegF1@50), edit score and reason mAP in all four architectures (Table~\ref{tab:matched}A). Each pair used the same visual features, backbone and training schedule, isolating the effect of supervision. SegF1@50 gains ranged from 0.7 points for TeCNO to 3.8 for GRU. The four comparisons used the same 24 patients. They establish consistency in direction across backbones within this cohort but do not constitute independent replications. Several paired confidence intervals included zero. Supplementary Sections~S5--S6, Table~S16 and Figs.~S3--S11 give the matched comparisons and training records.

Temporal memory accounted for the largest improvement over frame-independent prediction. With the hybrid features fixed, a plain GRU raised mean SegF1@50 from 32.2 to 53.0, and IntervalSup raised it further to 56.8 (Table~\ref{tab:selected}A). The causal Transformer scored 31.0 under the same fitting budget. In this setting, replacing framewise prediction with recurrence contributed more to temporal coherence than changing the supervision applied to the GRU.

\label{sec:components}

\begin{table*}[t]\renewcommand{\arraystretch}{1.14}\centering\small
\caption{Reason-specific average precision on 24 procedures. The header gives the number of eligible patients per reason. Higher values are better throughout. Bold marks the better model for each reason and aggregation.}\label{tab:reasons}
\setlength{\tabcolsep}{4.5pt}\begin{tabular}{@{}lrrrrrrrr@{}}\toprule
Model & \makecell{Blur\\$n=13$} & \makecell{Lens soiling\\$n=2$} & \makecell{Occlusion\\$n=23$} & \makecell{Red-out\\$n=24$} & \makecell{Reflection\\$n=8$} & \makecell{Instrument\\$n=16$} & \makecell{Suction\\$n=19$} & \makecell{Irrigation\\$n=15$} \\
\midrule\multicolumn{9}{l}{\emph{A. Mean AP across patients with both positive and negative steps}} \\
IntervalSup-GRU & 0.245 & 0.074 & 0.728 & 0.633 & 0.053 & 0.901 & 0.612 & 0.491 \\
IntervalSup-PB (Ours) & \textbf{0.325} & \textbf{0.133} & \textbf{0.738} & \textbf{0.645} & \textbf{0.106} & \textbf{0.921} & \textbf{0.662} & \textbf{0.541} \\
\midrule\multicolumn{9}{l}{\emph{B. AP over pooled time steps from all 24 procedures}} \\
IntervalSup-GRU & 0.123 & 0.004 & 0.762 & 0.614 & 0.015 & 0.829 & 0.604 & \textbf{0.368} \\
IntervalSup-PB (Ours) & \textbf{0.185} & \textbf{0.007} & \textbf{0.779} & \textbf{0.642} & \textbf{0.018} & \textbf{0.867} & \textbf{0.659} & 0.349 \\
\bottomrule\end{tabular}\end{table*}

\begin{figure*}[b]
\centering\includegraphics[width=.96\textwidth]{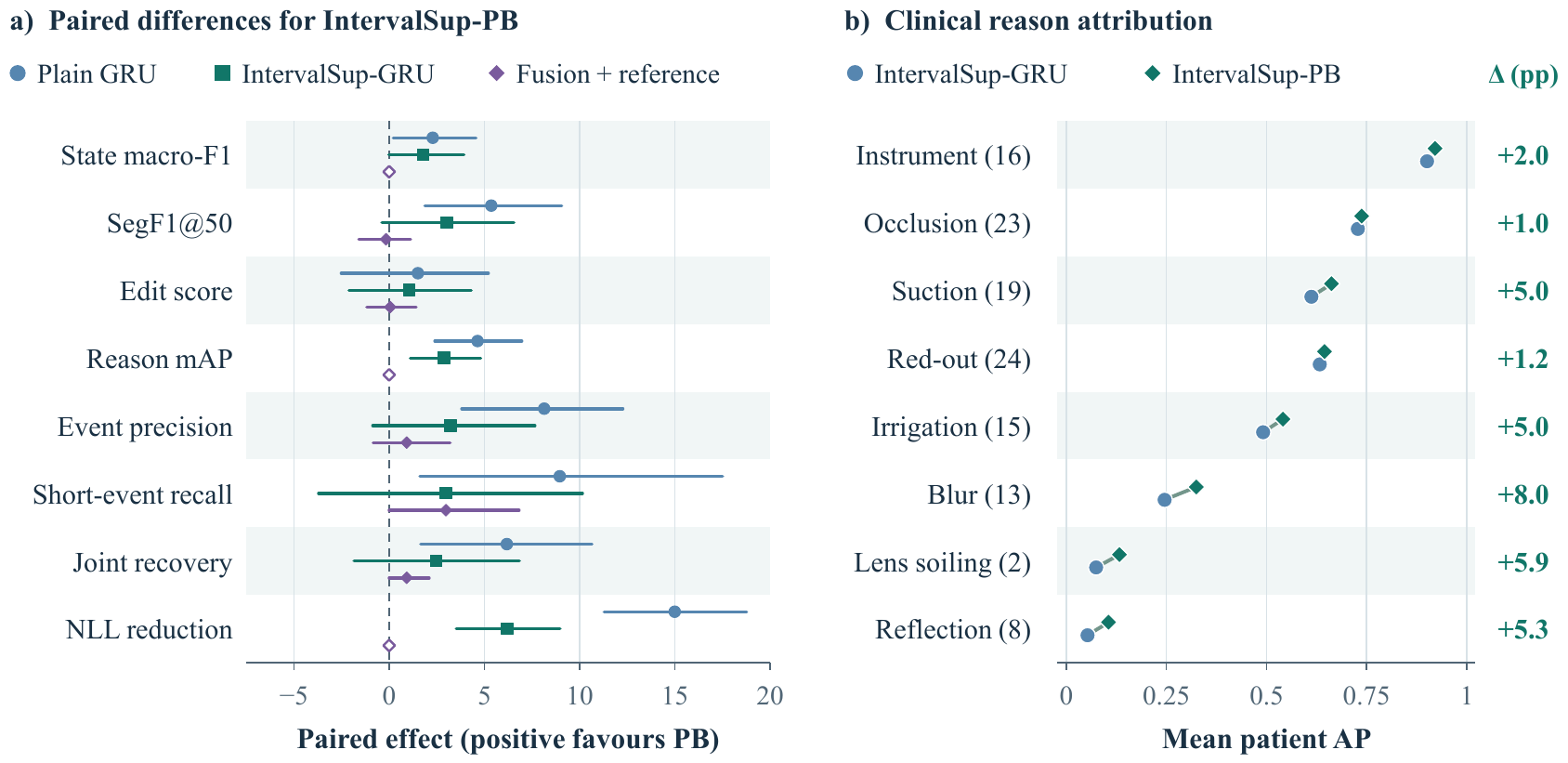}
\caption{\textbf{Paired model comparisons and clinical reason attribution.} (a) Differences between IntervalSup-PB and each comparator with pointwise 95\% intervals from 10,000 paired patient-bootstrap draws. Effects use percentage points for fractions, score points for SegF1 and edit, and 100 times the reduction for near-endpoint negative log likelihood (NLL). Open diamonds indicate identical fused probabilities. (b) Each pair shows mean average precision (AP) across eligible patients for one reason. Parentheses give patient counts. Differences ($\Delta$) are in percentage points (pp). Table~\ref{tab:reasons} also gives pooled AP.}
\label{fig:paired}
\end{figure*}

The component interventions linked different sources of uncertainty to different errors (Table~\ref{tab:primary-ablation}). Treating implicit V as a hard target with full weight produced the largest loss in SegF1@50, from 56.79 to 51.97. Giving reason labels equal weight inside and outside annotated intervals produced the largest loss in reason mAP, from 0.583 to 0.539. Removing boundary weighting reduced SegF1@50 to 54.22 and edit score from 76.25 to 71.03. Removing the interior-consistency penalty reduced SegF1@50 by only 0.22 points to 56.57, consistent with a small contribution from this auxiliary regularizer in the recurrent model (Tables~S17--S22).

These component-level observations suggest that coarse clinical supervision should not be treated as a single undifferentiated source of label noise. Implicit-state assumptions, endpoint weighting, and reason observability influence different aspects of temporal learning. The findings support supervision mechanisms adapted to the annotation protocol, although they do not constitute a direct measurement of the underlying clinical annotation-error distribution.

The paired ensembles showed the most consistent changes around transitions (Table~\ref{tab:event-paired}). Event precision increased and near-endpoint negative log likelihood (NLL) decreased in all four pairs. Global calibration and joint boundary recovery varied by backbone. For example, the GRU ensemble improved event precision by 4.90 percentage points and short-event recall by 5.97 points, yet its expected calibration error rose from 0.061 to 0.065. A lower NLL near endpoints can thus coexist with a higher calibration error across the entire withdrawal. In the isolated GRU intervention, boundary weighting increased event precision by 7.35 percentage points and reduced mean absolute offset error by 0.36~s among 207 jointly matched events. The short-event recall difference was uncertain ($-2.99$ points, 95\% CI $-9.09$ to $+3.12$). The isolated intervention therefore provided stronger evidence for improved precision and offset timing than for short-event recovery.

\subsection{Joint Estimation of Inspection States, Reasons, and Valid Time}
\label{sec:complete-results}

\begin{figure*}[t]\centering\includegraphics[width=.97\textwidth]{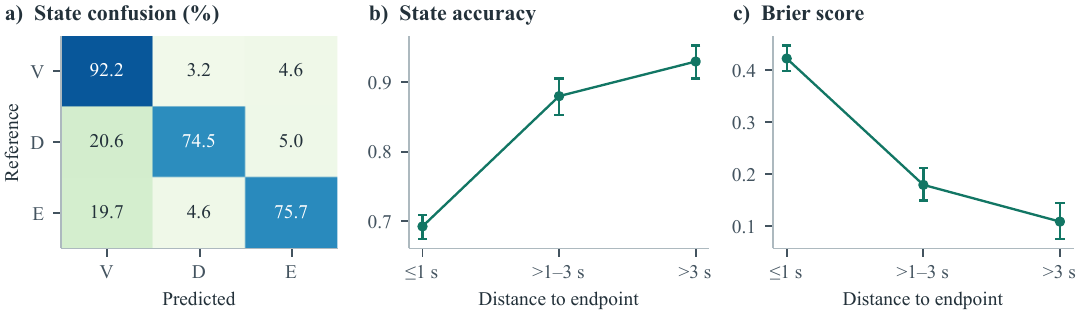}
\caption{\textbf{State confusion and proximity to annotated endpoints.} (a) IntervalSup-PB raw-argmax confusion, normalized within each annotation-derived reference state. (b--c) Patient-mean raw-argmax accuracy and multiclass Brier score by distance to an annotated endpoint. Bars indicate pointwise 95\% bootstrap intervals. The matched reference decoder and IntervalSup-PB share the probability outputs.}
\label{fig:endpoint-errors}
\end{figure*}

\begin{figure*}[b]\centering
\includegraphics[width=\textwidth]{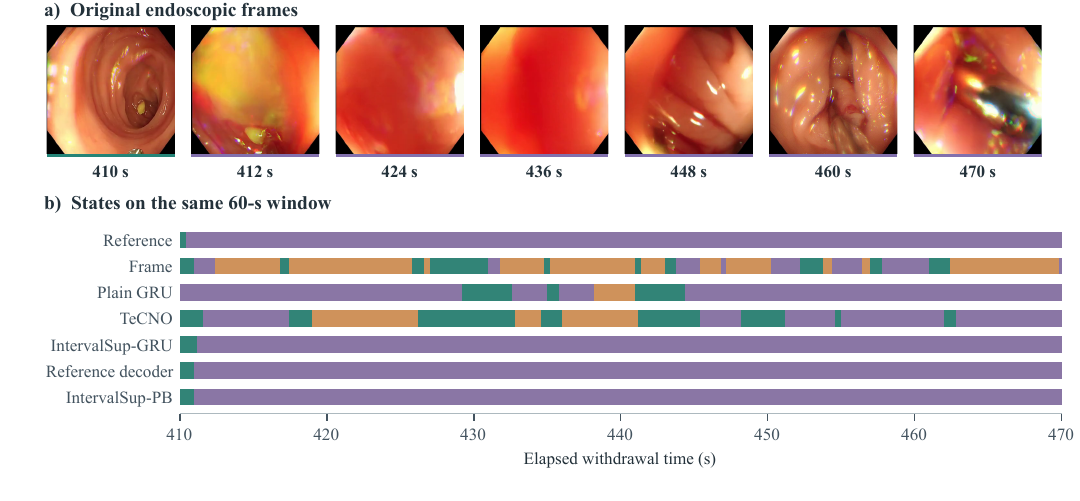}
\caption{\textbf{A 60-s withdrawal excerpt from a test withdrawal.} (a) Seven frames include the inspection-valid view at 410~s and the inspection-excluded view at 470~s. The lower edge of each frame marks its reference state. (b) The reference and six causal predictions cover 300 samples from 410.0 to 469.8~s at 5~Hz, as in Supplementary Video~2. The 470-s frame marks the right boundary only. Green denotes V, orange D and purple E.}
\label{fig:streaming}
\end{figure*}

Short-event recall and inspection-valid-time error capture different consequences of a state revision (Fig.~\ref{fig:evidence}a--b). For example, V-JEPA~2 recovered 77 of 134 short events, one fewer than IntervalSup-PB, yet its valid-time mean absolute error (MAE) was 2.77~s higher. Compared with IntervalSup-GRU, IntervalSup-PB recovered 78 versus 74 events and reduced MAE by 20.5\%, from 13.01 to 10.34~s. The paired 95\% intervals included zero for both recall ($-3.70$ to $+10.15$ percentage points) and MAE ($-5.87$ to $+0.10$~s). All ten point estimates favoured IntervalSup-PB over plain GRU, IntervalSup-GRU, V-JEPA~2 and LemonFM. The intervals preclude a claim of uniform statistical superiority.

Near-endpoint NLL was the only endpoint that improved against both GRU comparators after Holm correction across 120 tests (Fig.~\ref{fig:paired}a, Tables~S24--S25). It fell by 0.062 relative to IntervalSup-GRU (adjusted $p=0.0456$) and by 0.150 relative to plain GRU (adjusted $p=0.0120$). These contrasts compare the calibrated fusion model with the original GRU predictions. With the same nested calibration protocol for all three models, near-endpoint NLL was 0.742 for both GRUs and 0.716 for ContextPool (Table~S23C and Fig.~S25). These post-hoc differences are descriptive. In a separate comparison before evaluation calibration, complete ContextPool achieved the lowest near-endpoint NLL (0.719) among the five fusion rules on the test set. Omitting individual experts produced mixed effects on segmentation and short-event recovery (Tables~S23A--S23B). The duration-aware reference and IntervalSup-PB received identical fused state and reason probabilities. Changing the decoder could alter the state sequence, event matches and accumulated time, but left all four probability-based scores unchanged. Compared with the reference, IntervalSup-PB increased edit score from 77.70 to 77.76 while SegF1@50 decreased from 61.29 to 61.13.

\begin{table*}[t]\centering\small
\caption{Contributions of multi-expert prediction and successive decoding stages on the same 24 test withdrawals.}
\label{tab:prototype-ablation}
\renewcommand{\arraystretch}{1.16}
\begin{tabular*}{\textwidth}{@{\extracolsep{\fill}}lrrr@{}}\toprule
Model & SegF1@50 $\uparrow$ & Short events $\uparrow$ & Valid-time MAE $\downarrow$ \\ \midrule
IntervalSup-GRU & 58.11 & 74/134 & 13.01~s \\
Five-expert fusion + two-sample hold & 59.11 & 75/134 & 10.75~s \\
Fusion + duration-aware reference & \textbf{61.29} & 74/134 & \textbf{10.33~s} \\
\textbf{IntervalSup-PB (Ours)} & 61.13 & \textbf{78/134} & 10.34~s \\
\bottomrule\end{tabular*}
\par\smallskip\begin{minipage}{\textwidth}\footnotesize
The first two rows share the two-sample hold. The last three share identical fused inputs. Short events are matched D/E events lasting at most 2~s in the annotations. MAE is measured against annotation-derived inspection-valid time. Table~S23 gives all matched decoder controls.
\end{minipage}
\end{table*}

\begin{figure}[!t]\centering\includegraphics[width=\columnwidth]{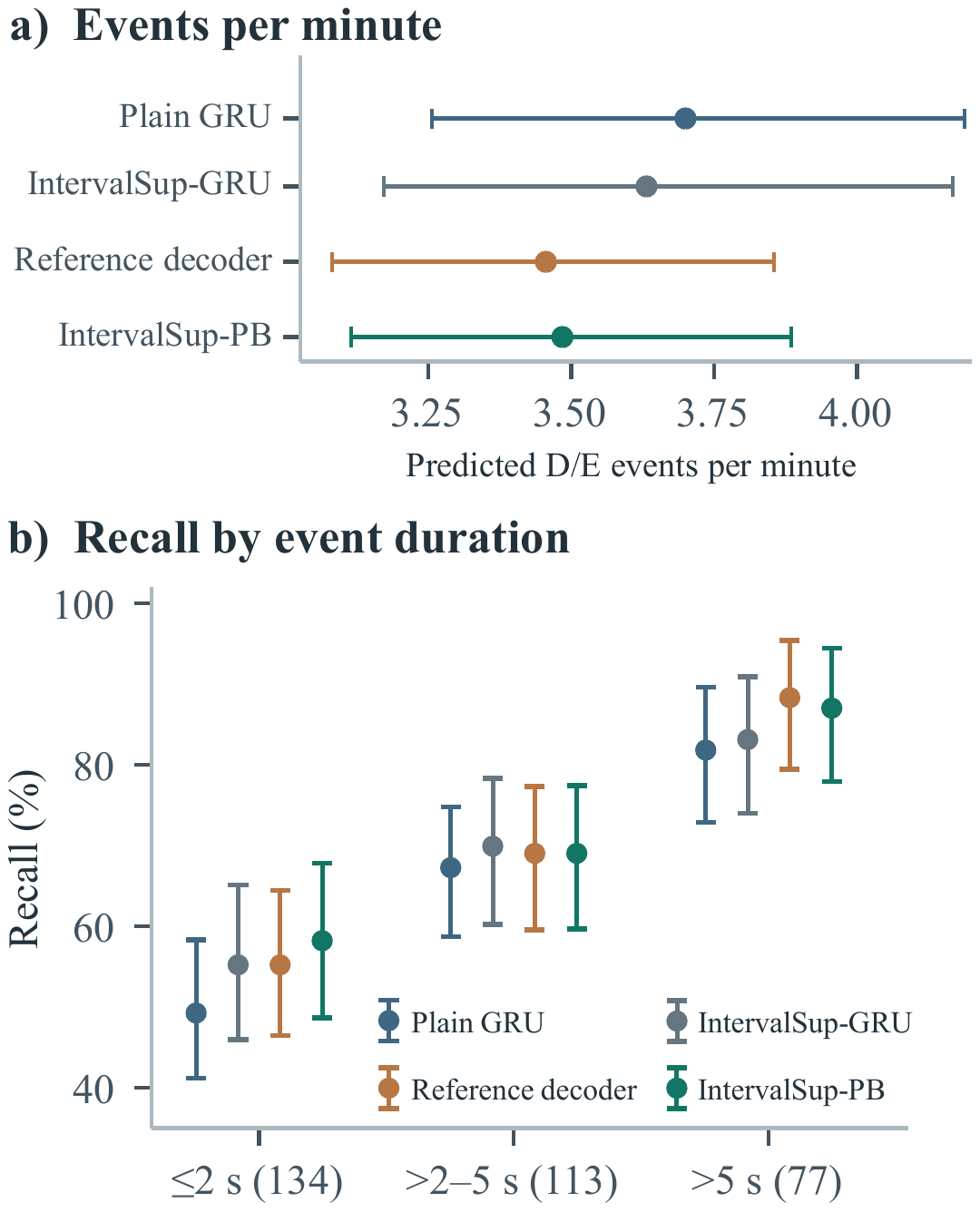}
\caption{\textbf{Event fragmentation and recovery.} (a) Mean predicted D/E segments per minute. (b) Pooled recall by reference duration, with event counts in parentheses. Matches require the same state and an intersection over union of at least 0.30. Bars show pointwise 95\% patient-bootstrap confidence intervals across 24 test withdrawals.}
\label{fig:diagnostics}
\end{figure}

\begin{figure*}[!t]
\centering\includegraphics[width=.88\textwidth]{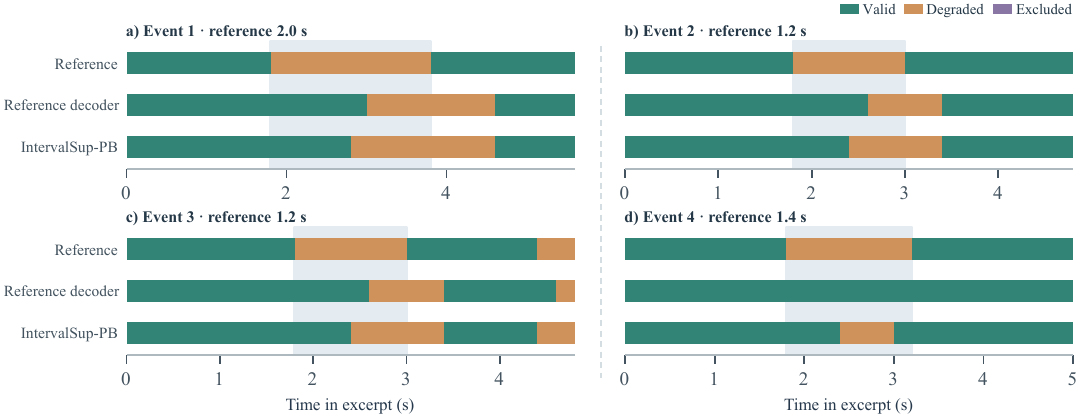}
\caption{\textbf{Short reference events recovered by IntervalSup-PB.} All four additional reference matches relative to the matched reference decoder are shown, with their two causal predictions. Shading marks the annotated short event of interest and the lines retain the surrounding context. Rows from left to right and top to bottom correspond to the four additional matches.}
\label{fig:recovered-events}
\end{figure*}

Recognition varied with the clinical reason and the number of patients who contributed to its evaluation (Fig.~\ref{fig:paired}b, Table~\ref{tab:reasons}). Instrument use, occlusion, red-out and suction had higher average precision (AP) than lens soiling and reflection. The development annotations contained only 21 lens-soiling and 57 reflection intervals (Table~S3). Only two test patients were eligible for lens-soiling AP and eight for reflection AP, making both estimates exploratory. Figure~S15b gives the corresponding uncertainty for IntervalSup-GRU. Compared with IntervalSup-GRU, mean patient AP rose for all eight reasons. Irrigation AP rose from 0.491 to 0.541 across eligible patients but fell from 0.368 to 0.349 when steps were pooled. Pooling gives longer procedures more influence, whereas patient averaging gives each eligible procedure equal weight.

A single frame can show fluid obscuring the mucosa, whereas changes across frames can help interpret a procedural cue such as suction. In a withdrawal labelled only for suction during the interval of interest, the occlusion score peaked at 203.4~s and the suction score at 205.6~s (Fig.~S16). Both scores rose together in parts of the interval. In a second example, they peaked at the same step (Fig.~S17). These examples illustrate the distinction between visible obstruction and procedural activity. They cannot establish the operator's intent or the true onset of suction.

Complementary spatial attribution examples illustrate the visual evidence associated with fused state and reason probabilities (Supplementary Sections~S10.1--S10.2 and Figs.~S26--S27). These selected examples also show that confident state recognition need not imply confident attribution of a specific interruption reason. The maps characterize a restricted feature pathway.

The confusion pattern in Fig.~\ref{fig:endpoint-errors}a reveals an asymmetry in the consequences of residual prediction errors. The fused predictor classified 20.6\% of D steps and 19.7\% of E steps as V, compared with 5.0\% classified as E and 4.6\% as D, respectively. Misclassifying an interruption as V can locally overestimate inspection opportunity. Confusion between D and E changes the interpretation of an interruption without directly changing valid-time accumulation. Errors in opposite directions can offset one another, so this pattern alone does not imply systematic overestimation at the procedure level.

The clinical excerpts in Supplementary Figs.~S16--S18 further illustrate how state disagreements translate into cumulative measurement differences. In one example, 2.2~s of reference E were decoded as D without directly affecting valid-time accumulation, whereas opposing disagreements involving V partially cancelled (Table~S33A). These examples demonstrate why accurate cumulative time estimation does not necessarily imply accurate recognition of every local inspection event.

Accuracy was lowest and the Brier score highest within 1~s of annotated endpoints (Fig.~\ref{fig:endpoint-errors}b--c). Together with the asymmetry in state errors, this finding motivates separate evaluation of temporal recognition and cumulative time. The corresponding baseline analyses show the same distance gradient (Fig.~S14, Table~S33). The present evaluation cannot separate visual ambiguity from annotation error, including disagreements within implicit V (Fig.~S18). Excluding the ten landmark-pilot procedures left 47 of 75 short events recovered and a valid-time MAE of 11.49~s with the frozen model (Table~S30).

\subsection{Transient Event Recovery under Cumulative Time Constraints}
\label{sec:diagnostics}

In the synchronized excerpt, framewise prediction split a prolonged exclusion into multiple apparent state changes. The plain GRU and TeCNO still interrupted the exclusion, whereas IntervalSup-GRU and both decoders operating on the fused predictions preserved it (Fig.~\ref{fig:streaming}, Supplementary Video~2). Across the 24 withdrawals, even a temporally coherent sequence could miss a brief interruption. IntervalSup-PB recovered 78/134 events lasting at most 2~s (58.2\%) and 67/77 lasting over 5~s (87.0\%, Fig.~\ref{fig:diagnostics}). This difference identifies brief events as a specific target for refinement.

\begin{figure*}[!b]\centering
\includegraphics[width=.78\textwidth]{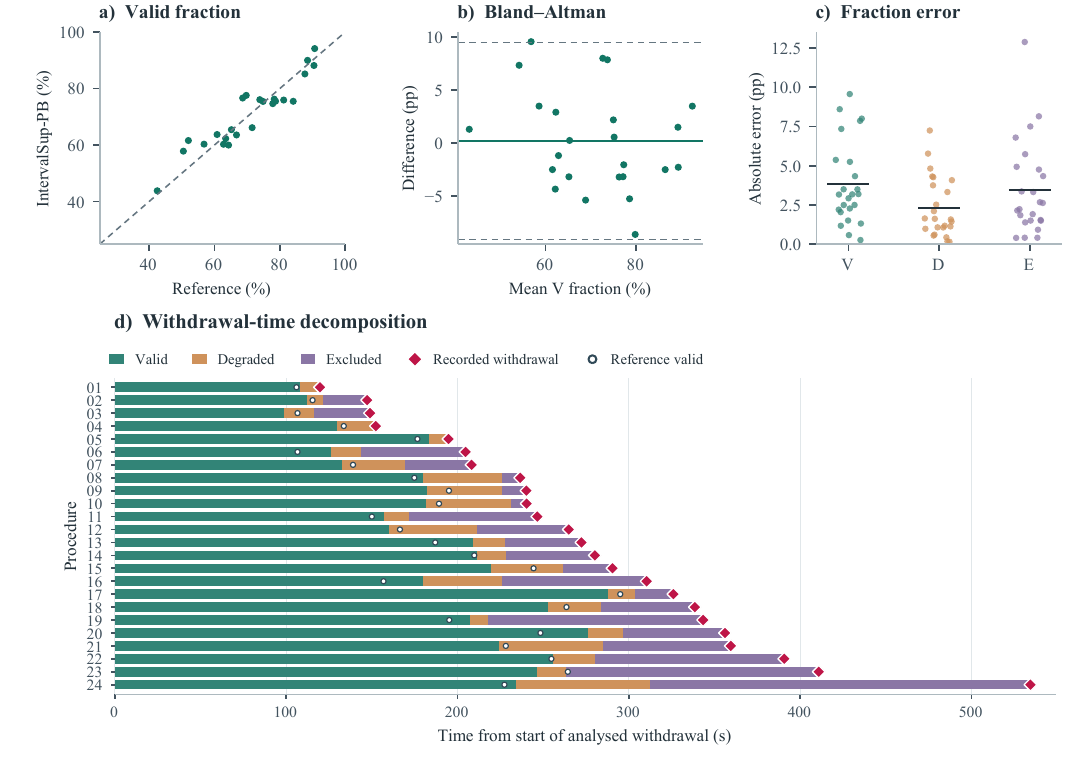}
\caption{\textbf{Procedure-level time agreement for IntervalSup-PB.} Each observation is a fixed test withdrawal. (a) Inspection-valid fraction against the annotation-derived reference. (b) Bland--Altman plot with mean bias and descriptive limits of agreement (mean difference $\pm$ 1.96 standard deviations). (c) Absolute fraction error for V/D/E. (d) Predicted V/D/E times, recorded nominal withdrawal time (filled diamonds) and annotation-derived reference V time (open circles).}
\label{fig:profiles}
\end{figure*}

\begin{figure*}[t]
\centering\includegraphics[width=\textwidth]{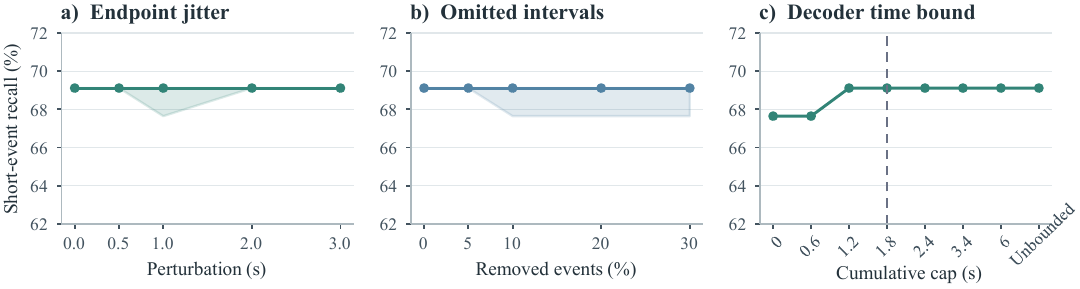}
\caption{\textbf{Prototype-library annotation perturbations and time-bound sensitivity.} (a--b) Short-event recall on the 12-procedure Enze validation set after rebuilding prototype libraries from labels with perturbed endpoints or removed events. Points indicate medians across three perturbation seeds, and shaded bands indicate the corresponding ranges. (c) One-factor sensitivity analysis of the cumulative time bound on the same validation set. The upstream model and all other decoder parameters remain fixed. The vertical dashed line indicates the frozen 1.8-s operating point.}
\label{fig:prototype-stress}
\end{figure*}

With a common two-sample hold, five-expert prediction reduced valid-time MAE from 13.01 to 10.75~s. The duration-aware reference reduced it further to 10.33~s and raised SegF1@50 from 59.11 to 61.29. With the probabilities fixed, prototype-guided bounded decoding recovered four additional short events across three procedures and lost no short matches relative to the duration-aware reference (Table~\ref{tab:prototype-ablation}). Valid-time MAE was nearly unchanged (10.34 versus 10.33~s). Figure~\ref{fig:recovered-events} shows all four additional matches, and Supplementary Videos~5 and 6 show event-level decisions on synchronized timelines. Among 219 events matched by both decoders, the median absolute errors for onset and offset were each 0.4~s for both paths. Mean absolute errors at each endpoint differed by less than 0.01~s. The gain came principally from recovering additional events, with little change in the timing of events already detected.

Removing the hard bound recovered one further event but increased the maximum cumulative shift from the reference trajectory from 1.8 to 3.0~s (Fig.~\ref{fig:evidence}c, Table~S23). At the same 1.8-s bound, prototypes recovered one more short event than event-rate-matched probability proposals (78 versus 77) and both endpoints within 1~s for five more events (154 versus 149 of 324). None of the 70 paired decoder contrasts remained significant after Holm correction (Tables~S23 and S26--S28). In the development sweep, short-event recall plateaued from a bound of 1.2~s onwards (Fig.~\ref{fig:prototype-stress}c). The frozen 1.8-s choice lay on this plateau.

Supplementary Fig.~S28 visualizes the training exemplars retrieved for individual test observations and illustrates both accepted and rejected state revisions. In particular, a proposed revision consistent with the annotated state can still be rejected when accepting it would violate the cumulative-time bound. This example clarifies that the constraint prioritizes bounded reference-relative revision.

Supplementary Videos~7 and 8 illustrate the distinction between a cumulative constraint and a correct local decision. The decoder missed an annotated irrigation event and detected a suction event 2.4~s late. Other disagreements involved implicit V, where an omitted annotation could also explain the discrepancy. The prefix constraint limits net changes in valid time, so local errors can persist or cancel in the accumulated total. We retained all original labels and failure cases in the quantitative analysis.

The matched decoder experiments illustrate why temporal refinement for clinical measurement cannot be evaluated solely by the number of recovered events. Additional local detections may alter cumulative inspection-time estimates, even when overall temporal segmentation remains similar. The prefix-wise constraint controls this variation by bounding the cumulative effect of revisions at every decision step relative to the reference decoder.

\subsection{Procedure-Level Agreement and Decomposition of Inspection Opportunity}

Predicted and annotation-derived inspection-valid fractions were strongly correlated across withdrawals ($r=0.933$, Fig.~\ref{fig:profiles}a). The small mean bias of $+0.21$ percentage points concealed individual differences. Bland--Altman limits of agreement extended from $-9.07$ to $+9.48$ points (Fig.~\ref{fig:profiles}b). The model preserved differences across withdrawals, but the average bias understated the size of errors in individual procedures. Absolute V-fraction error averaged 3.84 points. Figure~\ref{fig:profiles}c shows the error distributions for all three states. Figure~S19 gives complementary D and E results for IntervalSup-GRU.

Median recorded withdrawal time was 268.6~s and median predicted valid time was 182.9~s. The median within-procedure difference was 73.4~s (95\% CI 57.8--89.4~s). Figure~\ref{fig:profiles}d separates the recorded duration from the analysed crop. Within the crop, visual degradation accounted for a mean of 29.8~s per procedure and procedural exclusion for 56.2~s. Within D, the estimated time affected by occlusion or lens soiling averaged 16.8~s, counting overlapping reasons once. The recorded duration and the crop can differ, so the entire 73.4-s gap cannot be attributed to D and E. Supplementary Video~1 shows how the valid-time estimate accumulates as the predicted state changes.

The decomposition provides an interpretation of withdrawal time that is not available from elapsed duration alone. Two procedures of similar duration may contain different proportions of inspection-valid observation, visual degradation, and procedural exclusion. Moreover, similar valid-time fractions may arise from different interruption profiles. Joint estimation of states and reasons provides complementary information about how the available observation time is distributed.

The predicted valid fraction had a Spearman correlation of 0.24 with the Boston Bowel Preparation Scale score. None of the nine exploratory associations with bowel preparation survived Holm correction (Table~S29). The valid-time profile complements elapsed withdrawal time. Its relationship to bowel preparation and clinical outcomes requires further study.

\subsection{Sensitivity to Annotation and Distribution Shifts}

\begin{table}[!b]
\centering\footnotesize
\caption{Sensitivity of selected-clip calibration to search bounds.}
\label{tab:clip-calibration}
\setlength{\tabcolsep}{1.5pt}
\begin{tabular*}{\columnwidth}{@{\extracolsep{\fill}}lccc@{}}\toprule
Endpoint & Zero-shot & Historical & Expanded \\ \midrule
\multicolumn{4}{@{}l}{\textbf{IntervalSup-GRU}} \\
Calibration F1 $\uparrow$ & 0.342 & 0.432 & \textbf{0.484} \\
Held-out F1 $\uparrow$ & 0.593 & \textbf{0.665} & 0.529 \\
95\% patient CI & 0.524--0.641 & 0.589--0.725 & 0.442--0.594 \\
D/E AUROC $\uparrow$ & 0.825 & \textbf{0.855} & 0.809 \\
Reason mAP $\uparrow$ & \textbf{0.425} & \textbf{0.425} & \textbf{0.425} \\
\midrule
\multicolumn{4}{@{}l}{\textbf{IntervalSup-PB}} \\
Calibration F1 $\uparrow$ & 0.341 & 0.438 & \textbf{0.476} \\
Held-out F1 $\uparrow$ & 0.550 & \textbf{0.652} & 0.622 \\
95\% patient CI & 0.486--0.613 & 0.581--0.697 & 0.553--0.664 \\
D/E AUROC $\uparrow$ & 0.821 & 0.860 & \textbf{0.866} \\
Reason mAP $\uparrow$ & \textbf{0.451} & \textbf{0.451} & \textbf{0.451} \\
\bottomrule\end{tabular*}
\par\smallskip\footnotesize F1 denotes State macro-F1. Biases were fitted on 144 clips from three patients. All other rows use 344 clips from 13 separate patients. Bold marks row maxima. Expanding the range beyond $\pm5$ left both solutions unchanged.
\end{table}

\noindent\textbf{Sensitivity to imperfect annotations.}
We rebuilt the prototype library from the 48 fitting procedures using three perturbation seeds per level. Shifting endpoints by up to 3~s or omitting up to 30\% of training events left median short-event recall close to the clean-library value of 69.1\% on 12 development procedures, with some losses across perturbation seeds (Fig.~\ref{fig:prototype-stress}a--b). Holding the prediction heads fixed isolated the sensitivity of prototype retrieval to the annotated library. Removing reason tags left the library unchanged by construction, so this control provides no estimate of robustness to missing reason labels during training.

\noindent\textbf{Sensitivity to altered visual observations.}
We replayed both frozen systems on identical altered frames with the original labels (Fig.~S21, Table~S34). At Joint Photographic Experts Group (JPEG) quality 10, SegF1@50 fell from 58.11 to 43.86 for IntervalSup-GRU and from 61.13 to 55.39 for IntervalSup-PB. Under severe blur, IntervalSup-PB retained a higher SegF1@50 (50.62 versus 48.99) but had lower State macro-F1 (0.655 versus 0.667). Sensitivity thus depended on the perturbation and endpoint \citep{jaspers2024robustness}.

\begin{table*}[t]\centering\footnotesize
\renewcommand{\arraystretch}{1.22}\setlength{\tabcolsep}{3pt}
\caption{Segmentation, clip transfer and workstation latency. Bold marks the best point estimate in each column.}
\label{tab:foundation}
\begin{tabular*}{\textwidth}{@{\extracolsep{\fill}}lrrrrrrrrr@{}}\toprule
 & \multicolumn{4}{c}{24 withdrawals} & \multicolumn{2}{c}{344 independent clips} & \multicolumn{3}{c}{Median latency (ms)} \\
\cmidrule(lr){2-5}\cmidrule(lr){6-7}\cmidrule(lr){8-10}
Model & SegF1@50 $\uparrow$ & Event prec. $\uparrow$ & Short rec. $\uparrow$ & ECE $\downarrow$ & State macro-F1 $\uparrow$ & Reason mAP $\uparrow$ & CPU $\downarrow$ & GPU $\downarrow$ & Replay $\downarrow$ \\ \midrule
VideoMAE-B \citep{tong2022videomae} & 27.10 & 0.150 & 0.448 & 0.140 & 0.517 & 0.367 & 800.2 & 24.42 & 55.13 \\
Video Swin-T \citep{liu2022video} & 23.30 & 0.176 & 0.157 & 0.182 & 0.278 & 0.203 & 750.7 & 32.68 & 60.08 \\
MViTv2-S \citep{li2022mvitv2} & 40.50 & 0.277 & 0.455 & 0.076 & \textbf{0.606} & \textbf{0.458} & 624.1 & 34.58 & 69.42 \\
TimeSformer-B \citep{bertasius2021space} & 34.90 & 0.226 & 0.410 & 0.122 & 0.579 & 0.364 & 968.9 & 31.23 & 64.79 \\
\midrule
IntervalSup-GRU & 58.11 & 0.575 & 0.552 & 0.065 & 0.593 & 0.425 & \textbf{40.3} & \textbf{6.37} & \textbf{34.82} \\
\textbf{IntervalSup-PB (Ours)} & \textbf{61.13} & \textbf{0.607} & \textbf{0.582} & \textbf{0.052} & 0.550 & 0.451 & 155.3 & 25.64 & 56.12 \\
\bottomrule\end{tabular*}
\par\smallskip\begin{minipage}{\textwidth}\footnotesize
CPU and GPU columns report batch-one forward times on an Intel Core i7-12700K (four threads, FP32) and an RTX~3060, respectively. Clip models re-encode 8 or 16 frames per forward pass (50 timed passes, GPU FP16). Streaming models use cached states (600 decisions, GPU mixed precision). Replay measures scheduled frame release to software presentation feedback at 5~Hz (180 decisions per model). Each clip model runs at every replay step, compared with every second step for the archived withdrawal scores.
\end{minipage}
\end{table*}

\noindent\textbf{Transfer across annotation protocols.}
Physicians explicitly rated 488 selected 4-s clips from 16 new patients at the same centre. Selection enriched ambiguous views. V accounted for 46.5\% of clips, compared with 71.3\% of continuous development time (Fig.~S23). Agreement on 24 double-read clips was high ($\kappa=0.874$), but the exercise did not measure agreement on continuous event boundaries. Across 344 held-out clips, the unadapted IntervalSup-PB predictions had lower State macro-F1 than IntervalSup-GRU (0.550 versus 0.593) and higher reason mAP (0.451 versus 0.425). Fitting state biases on three separate patients raised State macro-F1 to 0.652 and 0.665, respectively. Expanding the search improved calibration-set scores but reduced held-out scores to 0.622 and 0.529 (Table~\ref{tab:clip-calibration}). The limited calibration cohort therefore affected both models. These scores use window-averaged probabilities. Section~S8.5 also reports a decoded-state vote.

\noindent\textbf{Transfer under label mismatch.}
On HyperKvasir \citep{borgli2020hyperkvasir}, the MB-Head occlusion score distinguished poor-preparation from clean-reference images with an AUROC of 0.772. The IntervalSup-GRU excluded-time fraction distinguished instrument-associated videos with an AUROC of 0.831 (Fig.~S22). The image comparison used 731 poor-preparation and 2,200 clean-reference images. The video comparison used 370 recordings. Both tests used proxy categories that differ from our clinical states. Supplementary Video~3 shows IntervalSup-PB on an unlabelled withdrawal from the exploratory training pool. These tests leave the accuracy of IntervalSup-PB on external continuous withdrawals unknown.

\subsection{Computational Feasibility and the Impact of Withdrawal Localization}
\label{sec:overlay-results}

\begin{figure}[!b]
\centering\includegraphics[width=\columnwidth]{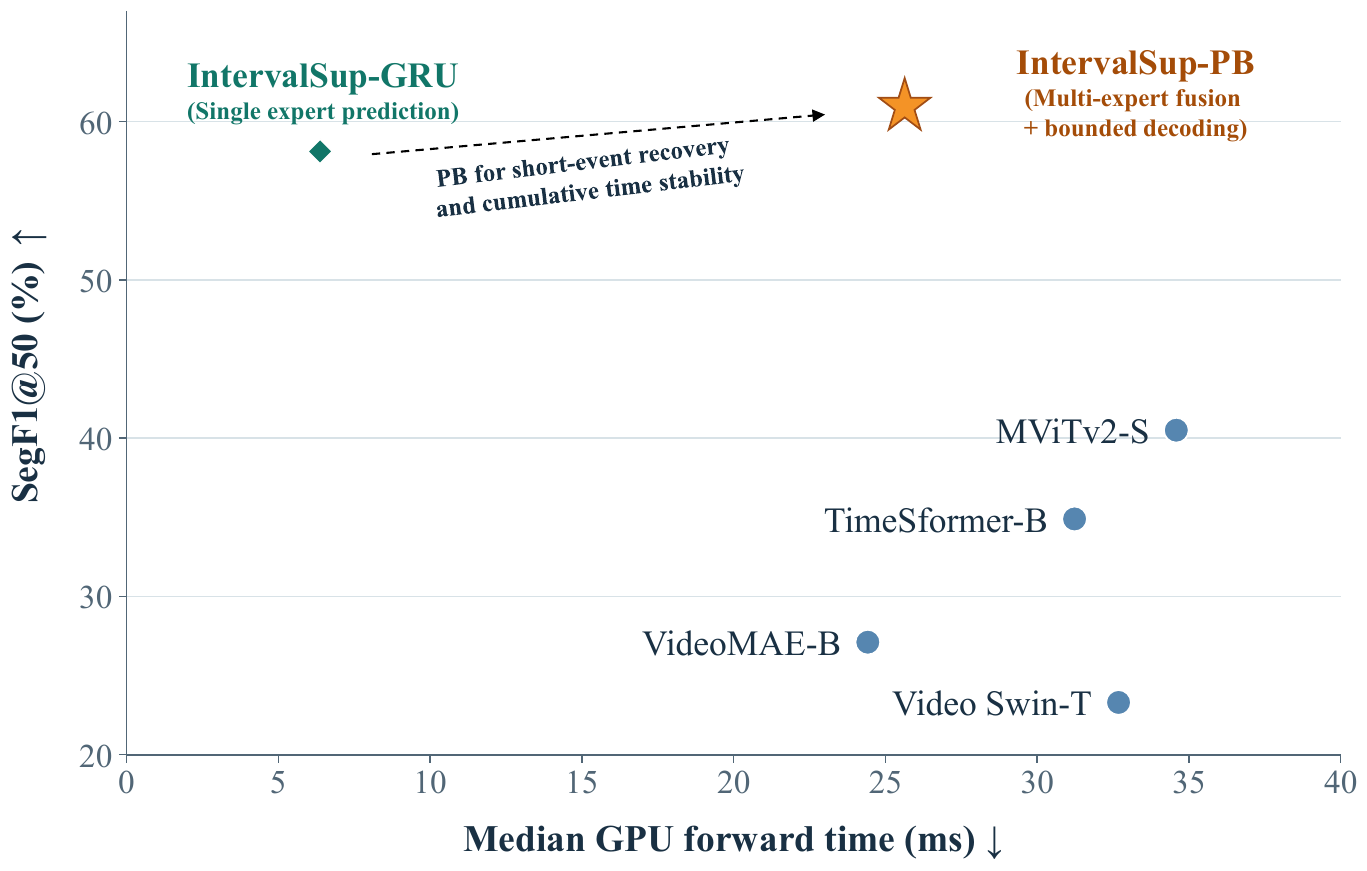}
\caption{\textbf{Segmentation accuracy and computational cost.} Each point pairs SegF1@50 on 24 withdrawals with the median GPU forward time per decision. The dashed arrow compares two complete streaming systems. IntervalSup-GRU averages predictions from three seeds of one expert type. IntervalSup-PB (orange star) fuses five expert branches and applies bounded decoding. Both systems update cached state. The four clip models process a full input clip at each decision. Table~\ref{tab:foundation} reports software replay separately.}
\label{fig:efficiency}
\end{figure}

Streaming models achieved higher segmental scores than the four clip models under the evaluated training protocols (Fig.~\ref{fig:efficiency}, Table~\ref{tab:foundation}). IntervalSup-PB increased SegF1@50 from 58.11 to 61.13 relative to IntervalSup-GRU, with median GPU forward time rising from 6.37 to 25.64~ms per decision. Even with the additional experts and prototype retrieval, the median forward pass used only 13\% of the 200-ms decision interval. MViTv2-S achieved the highest SegF1@50 among the clip models (40.50). On independently selected clips it exceeded IntervalSup-GRU in State macro-F1 (0.606 versus 0.593). The ordering therefore depended on whether the task involved isolated clips or continuous state sequences. Training budgets and seed counts also differed between model families.

In software replay, median latency from frame release to presentation feedback ranged from 55.13 to 69.42~ms across the four clip models. IntervalSup-PB had a median of 56.12~ms and a 95th percentile of 69.76~ms. All 180 decisions finished within the 200-ms update interval, supporting 5-Hz assessment on this workstation. A newly visible event may still require additional samples for confirmation. Live acquisition and optical display latency were outside the measurement. Supplementary Section~S9 and Table~S36 detail component timings, replay conditions and confirmation delays.

\begin{figure*}[!t]
\centering\includegraphics[width=\textwidth]{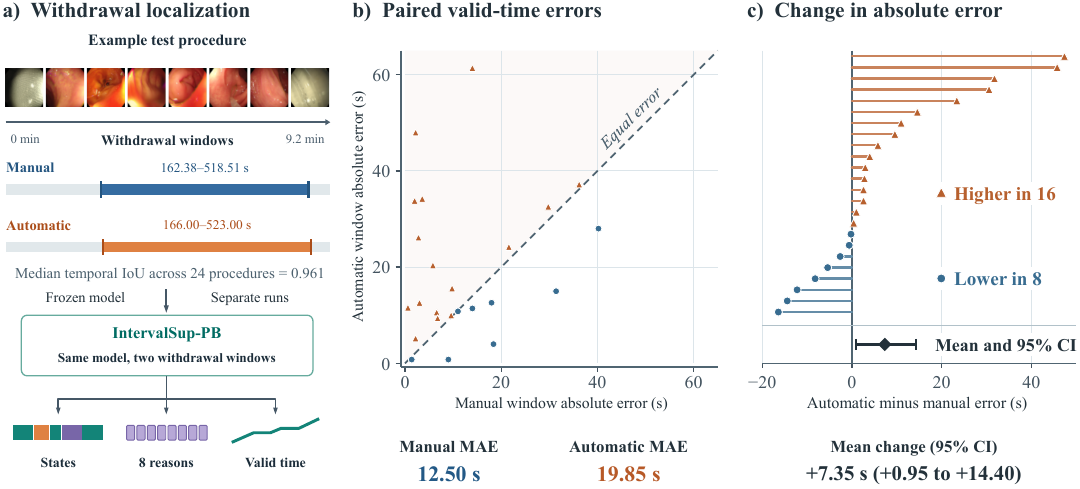}
\caption{\textbf{Effect of withdrawal localization on valid-time estimates.} (a) For the example test procedure, IntervalSup-PB starts separately in the physician-defined window and the window selected by the offline localizer. (b) Each point compares absolute errors against the same annotation-derived reference for one of 24 procedures. The dashed line marks equal error. (c) Each row shows the change in absolute error (automatic minus manual), ordered from largest to smallest. Error increased in 16 procedures (orange triangles) and decreased in eight (blue circles). The diamond and whiskers show the paired mean change and its 95\% bootstrap confidence interval. Both windows are reconstructed from the original full-procedure recordings using the same replay protocol. The manual-window MAE of 12.50~s should therefore be distinguished from the archived-crop MAE of 10.34~s reported in the primary model comparison.}
\label{fig:workflow}
\end{figure*}

Even with the inspection model frozen, the choice of withdrawal window affected cumulative estimates. Automatic and physician-defined windows had a median temporal overlap of 0.961. Manual-window replay yielded a valid-time MAE of 12.50~s, compared with 10.34~s in the archived-crop evaluation. The former reconstructs the withdrawal input from the original full-procedure recording, whereas the latter uses archived withdrawal crops. The two values therefore characterize different input-processing protocols rather than the isolated effect of withdrawal localization. To isolate the effect of window selection within the replay protocol, we compare the manual and automatic windows reconstructed from the same original recordings. Automatic localization increased MAE from 12.50 to 19.85~s (Fig.~\ref{fig:workflow}, Table~S37). Errors increased in 16 of 24 procedures. The mean paired increase of 7.35~s (pointwise 95\% CI 0.95--14.40~s) fell short of significance after adjustment (raw $p=0.0489$, Holm $p=0.0872$). Changing the window alters which frames enter the total and where the causal decoder starts. High overlap can therefore coexist with appreciable time errors. Figure~S24 and Supplementary Video~4 illustrate the offline localization stage. Together, these results distinguish the computational feasibility of causal inspection assessment within a specified withdrawal window from the remaining challenges of complete live clinical deployment.

\section{Discussion}

The central challenge of continuous colonoscopy inspection assessment is to estimate how inspection opportunity evolves over time under imperfect clinical supervision. Recognizing individual visual artefacts or procedural activities addresses only part of that challenge. Our results identify three interconnected methodological considerations: the structured nature of annotation uncertainty, the need to integrate heterogeneous observation cues, and the cumulative consequences of local state revisions.

First, coarse clinical intervals introduce supervision assumptions that affect different prediction objectives. The component experiments indicate that implicit-state supervision and boundary weighting primarily influence temporal segmentation, whereas reason observability has a stronger influence on reason attribution. These observations support annotation-aware learning. However, the absence of independent continuous annotations from multiple physicians prevents direct estimation of the underlying temporal annotation uncertainty.

Second, inspection interruptions differ in their temporal characteristics and visual presentation. The matched fusion and event-level analyses suggest that complementary appearance, motion, and temporal evidence can improve the joint prediction profile. In particular, fused predictions retained lower near-endpoint NLL under the evaluated calibration protocols. The heterogeneous contributions observed in expert-omission experiments nevertheless indicate that the benefit of the complete architecture should not be interpreted as evidence that every individual expert is indispensable.

The qualitative occlusion and suction examples further illustrate the distinction between visible degradation and procedural activity. Their predicted reason probabilities may overlap or exhibit different temporal profiles, consistent with the heterogeneous evidence required to interpret inspection interruptions. Because these examples were selected retrospectively and lack independently verified action-onset labels, they motivate temporal evidence integration without demonstrating that the predicted sequence is more accurate than the physician annotation.

Third, temporal prediction accuracy and cumulative measurement accuracy represent distinct objectives. The matched decoder experiments show that additional short events can be recovered without materially changing procedure-level time-estimation error. The prefix-wise bound explicitly limits cumulative deviation from the reference decoder, although it does not constrain error relative to physician annotations or guarantee accurate recognition of individual events. This distinction is important for clinical temporal measurements, where local prediction changes may accumulate into clinically interpretable quantities.

From a clinical perspective, separating inspection-valid observations, visual degradation, and procedural exclusions provides information beyond elapsed withdrawal duration. The reason-specific predictions additionally characterize different interruption profiles. Nevertheless, inspection-valid time remains a protocol-defined measure of inspection opportunity. Its association with adenoma detection, lesion miss rates, and clinically actionable thresholds requires independent outcome-linked validation.

Under the selected-clip protocol, the full system ranked reasons better than IntervalSup-GRU but had lower unadapted State macro-F1. The 13-patient comparison leaves the direction of the state difference uncertain. The public images and videos carried proxy labels. Software replay met the 200-ms decision interval. Time errors were larger on average with automatic localization, although the paired difference remained uncertain after adjustment. The full live acquisition-to-display pathway awaits validation.

Our retrospective, single-centre evaluation used a fixed patient-disjoint test set. The prototype perturbation experiments isolate retrieval sensitivity with fixed upstream prediction heads. Rare reasons, particularly lens soiling and reflection, remain challenging. Future work should investigate prospective multicentre continuous-video evaluation, repeated physician annotations, clinical outcome associations, and live clinical deployment.

\section{Conclusion}

This study investigates the joint challenges of imperfect clinical supervision, heterogeneous interruption evidence, and cumulative time estimation in online colonoscopy inspection assessment. We introduced IntervalSup-PB to address these challenges through reliability-aware temporal learning, context-adaptive evidence integration, and prefix-bounded event refinement. Clinical video experiments demonstrated consistent mean improvements from reliability-aware supervision and characterized the trade-off between transient event recovery and cumulative inspection-time stability. The framework provides a temporally resolved description of inspection opportunity beyond elapsed withdrawal duration. Further prospective multicentre and outcome-linked evaluation is needed to establish clinical validity and generalizability.

\section*{Declaration of competing interest}
The authors declare the absence of competing financial interests or personal relationships relevant to the work reported in this paper.

\section*{Ethics approval}
The Ethics Committee of Zhejiang Taizhou Hospital approved the study under K20260312 (EZ). The committee reviewed the protocol on 16 March 2026 and issued the approval letter on 19 March 2026. The requirement for informed consent was waived.

\section*{Funding}
This work was supported by the Ministry of Science and Technology (MOST) of China Key Projects (2025YFE0122500 and 2024YFE0216200); the Innovation and Technology Fund (ITF) of the Hong Kong Special Administrative Region (MHP/185/24); and the Hong Kong Research Grants Council (RGC), through the General Research Fund (14216022, 14204524, 14203323, and 14206125), Research Impact Fund (R4020-22), and Strategic Topics Grant (STG 1/M-405/25-N).

\section*{Contributor Roles Taxonomy (CRediT) statement}
\textbf{Chi Kit Ng:} Conceptualization, Methodology, Software, Formal analysis, Visualization, Writing -- original draft, Writing -- review \& editing.
\textbf{Xinxin Liu:} Data curation, Investigation, Validation, Writing -- review \& editing.
\textbf{Zhengcheng Wu:} Methodology, Software, Validation, Writing -- review \& editing.
\textbf{Hongwei Pan:} Resources, Investigation, Data curation, Validation, Writing -- review \& editing.
\textbf{Hongliang Ren:} Conceptualization, Supervision, Project administration, Funding acquisition, Writing -- review \& editing.

\section*{Declaration of generative AI and AI-assisted technologies in the manuscript preparation process}
ChatGPT (OpenAI) assisted with language revision. The schematic colon outline and endoscope illustration in Figure~1a were generated using ChatGPT Images 2.0 (OpenAI) and subsequently reviewed by the authors. All endoscopic images are original clinical video frames and were not generated or altered using generative AI. The authors take responsibility for the content of the published article.

\makeatletter
\def\bibinfo@X@journal#1{#1\@ifnextchar.{}{\@ifnextchar,{}{\space}}}
\makeatother
\renewcommand{\bibfont}{\fontsize{8.35}{9.45}\selectfont}
\onecolumn
\begin{multicols}{2}
\bibliographystyle{elsarticle-harv}
\bibliography{references}
\end{multicols}

\end{document}


\begin{frontmatter}

\title{Supplementary Information\texorpdfstring{\\[4pt]}{. }{\large IntervalSup-PB: Reliability-Aware Learning from Coarse Temporal Annotations for Online Colonoscopy Inspection Assessment}}

\author[1]{Chi Kit Ng\fnref{equal}}
\author[3]{Xinxin Liu\fnref{equal}}
\author[1]{Zhengcheng Wu\fnref{equal}}
\author[2]{Hongwei Pan}
\author[1]{Hongliang Ren\corref{cor1}}
\ead{hlren@ee.cuhk.edu.hk}
\fntext[equal]{Chi Kit Ng, Xinxin Liu and Zhengcheng Wu contributed equally to this work and share first authorship.}
\cortext[cor1]{Corresponding author.}
\affiliation[1]{organization={Department of Electronic Engineering, The Chinese University of Hong Kong},city={Hong Kong Special Administrative Region},country={China}}
\affiliation[2]{organization={Enze Hospital, Taizhou Enze Medical Center (Group)},city={Taizhou},state={Zhejiang},country={China}}
\affiliation[3]{organization={Department of Surgery, The Chinese University of Hong Kong},city={Hong Kong Special Administrative Region},country={China}}

\end{frontmatter}
\raggedbottom

\section{Clinical Cohorts and Annotation Protocol}

\subsection{Statistical units and cohort accounting}

Each continuous withdrawal in the 96-procedure cohort corresponds to one patient. Temporal annotations comprise intervals spanning multiple 5-Hz decision steps, whereas the independent selected-clip cohort comprises individual 4-s review items. Statistical analyses resample patients rather than individual frames or clips to preserve within-patient dependence.

The 96 annotated procedures used Olympus endoscopy systems. The additional 222 withdrawals used for exploratory pretraining and self-training had no continuous state annotations. These recordings were separate from the 96 annotated procedures. Supplementary Video~3 uses one of these 222 recordings for illustration only.

The independent clip archive contained 560 reads. Primary evaluation used 488 unique first-read clips from 16 patients; 72 repeat reads supplied reader-process context and were removed from unique-item counts. A predefined export containing 144 clips from three patients supplied the prior-calibration subset. The remaining 344 clips from 13 patients supplied the patient-disjoint independent test. Fifteen additional independent withdrawals had crop-only video and supported qualitative inference. Table~S1 gives the complete accounting.

\begin{table*}[t]
\centering
\caption{Cohorts and evaluation units. Prototype-library fitting and decoder selection use a nested 48/12 partition of the 60 training procedures, as detailed in Table~S4.}
\renewcommand{\arraystretch}{1.05}
\label{tab:s1}
\footnotesize
\begin{tabularx}{\textwidth}{@{}lrrXXl@{}}
\toprule
Cohort/subset & Patients & Duration/items & Labels & Role & Unit \\
\midrule
Development, all & 96 & 7.8613 h; 141,548 label steps & 1,373 coarse intervals; 1,698 spatial clicks & Model development and fixed-split evaluation & Procedure \\
Training & 60 & 5.0606 h & 888 intervals & Parameter fitting & Procedure \\
Validation & 12 & 0.9625 h & 158 intervals & Clinical model and checkpoint selection; development evaluation. & Procedure \\
Held-out test & 24 & 1.8382 h & 327 intervals & Primary temporal evaluation & Procedure \\
Independent, clip-labelled & 16 & 488 unique clips & 227 V, 132 D, 129 E & Same-centre transport under selected-clip review & Patient \\
Full clip-review archive & 16 & 560 reads & 488 primary reads plus 72 repeat reads & Review-process accounting & Read nested in clip \\
Prior calibration & 3 & 144 clips & State and reasons & Two additive state-prior biases & Patient \\
Independent test & 13 & 344 clips & State and reasons & Zero-shot and recalibrated evaluation & Patient \\
Frozen double read & --- & 24 clips & Independent second reading & Descriptive reader context & Clip \\
Independent crop-only & 15 & 1.2014 h & Unlabelled & Qualitative deployed view & Procedure \\
Withdrawal localizer & 127 & Full procedures & Withdrawal start/end & Auxiliary temporal localization & Procedure \\
\bottomrule
\end{tabularx}
\end{table*}

\subsection{Clinical examples in the main figures}

Figure~1 uses three original 400$\times$400-pixel frames from the same withdrawal. For each compiled state, the second-longest contiguous reference segment was selected and its midpoint sampled, giving Inspection-valid (V) at 134.2 s, Visually degraded (D) at 235.4 s, and Inspection-excluded (E) at 81.8 s. The corresponding interval record supplies blur (BLUR), red-out (REDOUT), and reflection (REFLECTION) for D and irrigation (IRRIGATION) for E. Selection followed the duration ranking of reference intervals. These examples illustrate the operational label definitions. Formal performance estimates use the complete held-out cohort and the original compiled references. Figure~2 uses three adjacent real frames from the same withdrawal at 133.8, 134.0, and 134.2 s. The schematic timeline in Fig.~1 illustrates the compilation rule independently of these example timestamps.

\subsection{Patient-disjoint development split}

Patient-disjoint splitting used a fixed random seed, stratification by annotation batch and endoscopist, and greedy duration balancing. Ten procedures selected previously for a landmark pilot were placed in the held-out test set before quality evaluation, so segment-profile visualization remained test-only. Pilot membership determined this allocation before the quality analysis. Five-fold patient-level cross-validation with the EfficientNet-B0 convolutional encoder assessed Frame, the online temporal convolutional model TeCNO, and the multi-branch temporal head (MB-Head); the primary hybrid IntervalSup-GRU ensemble was evaluated on the fixed split.

\begin{table}[t]
\centering
\caption{Development split composition. State proportions are pooled over label-grid time within each split.}
\label{tab:s2}
\footnotesize
\begin{tabular}{@{}lrrrrr@{}}
\toprule
Split & Proc. & Hours & Intervals & D time & E time \\
\midrule
Training & 60 & 5.0606 & 888 & 8.84\% & 19.60\% \\
Validation & 12 & 0.9625 & 158 & 9.07\% & 15.64\% \\
Test & 24 & 1.8382 & 327 & 10.04\% & 21.46\% \\
\bottomrule
\end{tabular}
\end{table}

\subsection{Interval compilation and reason supply}

The continuous-video cohort has one annotation record per video. Independent same-video double annotation was available for selected clips only. Two physicians annotated disjoint development videos: 17 procedures belonged to a less-experienced batch and 79 were labelled or checked by a senior annotator. Annotation batch was balanced during splitting and retained for subgroup analysis. Direct development-set inter-reader reliability requires a future same-video double-read study.

Physicians marked intervals as Visually degraded (D) or Inspection-excluded (E). Unannotated time defaulted to Inspection-valid (V). In the figures, Valid, Degraded and Excluded denote V, D and E, respectively. D intervals carried BLUR, lens soiling (LENDIRTY), occlusion (OCCLUSION), REDOUT, or REFLECTION. Inspection-excluded intervals carried instrument use (INSTRUMENT), suction (SUCTION), or IRRIGATION. E took priority when D and E overlapped; all active reason tags were retained. The 892 D intervals had median duration 1.935 s (interquartile range, IQR, 1.23--3.445 s), and the 481 E intervals had median 4.03 s (IQR 2.20--10.24). Compiled fractions were 71.31\% V, 9.15\% D, and 19.55\% E.

\begin{figure*}[t]
\centering
\includegraphics[width=\textwidth]{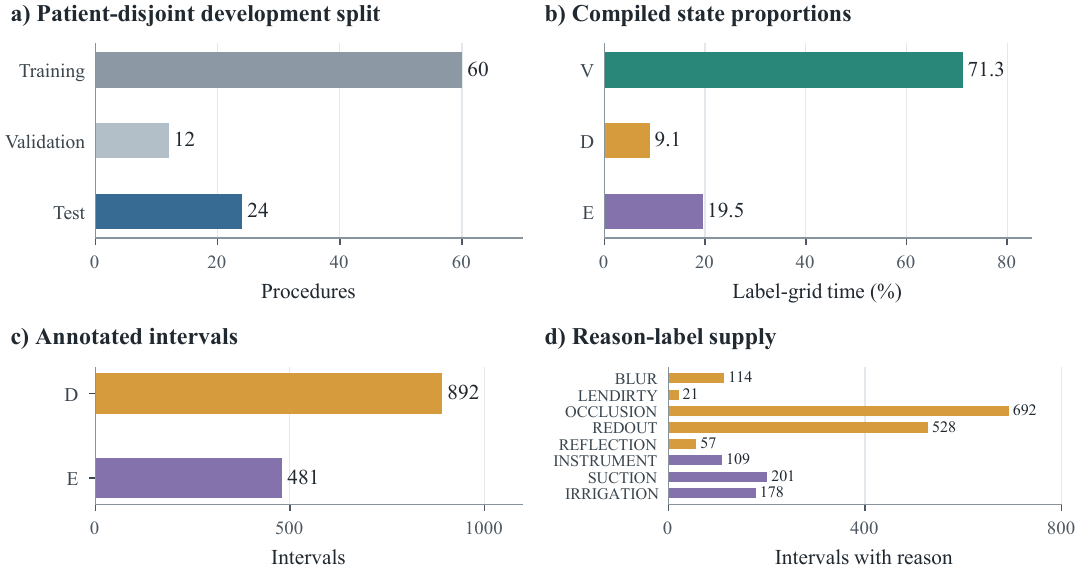}
\caption{\textbf{Development data and annotation composition.} (a) Patient-disjoint split. (b) Compiled V/D/E withdrawal-time fractions. (c) Counts of annotated D and E intervals; their median durations were 1.94 and 4.03 s, respectively. (d) Multi-label interval support for all eight reasons. Colours are consistent with the main figures: green V, orange D, and purple E.}
\label{fig:s1}
\end{figure*}

\subsection{Reason-label supply}

Reason labels differ substantially in frequency, patient support, and duration (Table~S3). Reason annotations overlap within intervals; each row reports that reason's own count and time fraction. INSTRUMENT combines moderate interval count with long median duration, while LENDIRTY and REFLECTION are both rare and short. These supply differences align with the reason-specific AP profile in the main text.

\begin{table*}[!t]
\centering
\caption{Development reason-label supply.}
\label{tab:s10}
\footnotesize
\begin{tabular}{@{}lrrrrrl@{}}
\toprule
Reason & Intervals & Patients & Median (s) & Time fraction & Intervals/h & Inspection state \\
\midrule
BLUR & 114 & 46 & 2.25 & 1.585\% & 14.50 & Visually degraded (D) \\
LENDIRTY & 21 & 11 & 2.00 & 0.162\% & 2.67 & Visually degraded (D) \\
OCCLUSION & 692 & 92 & 2.785 & 10.410\% & 88.03 & Visually degraded (D) \\
REDOUT & 528 & 88 & 1.93 & 6.334\% & 67.16 & Visually degraded (D) \\
REFLECTION & 57 & 21 & 1.44 & 0.599\% & 7.25 & Visually degraded (D) \\
INSTRUMENT & 109 & 59 & 27.17 & 13.494\% & 13.87 & Inspection-excluded (E) \\
SUCTION & 201 & 79 & 3.56 & 3.785\% & 25.57 & Inspection-excluded (E) \\
IRRIGATION & 178 & 66 & 2.72 & 2.772\% & 22.64 & Inspection-excluded (E) \\
\bottomrule
\end{tabular}
\end{table*}

Low-level blur and glare proxies separated their algorithmic targets with AUROC 0.960 and 0.928 but aligned less strongly with physician BLUR (0.801) and REFLECTION (0.662) labels over 33,096 evaluated steps. The weaker alignment between low-level image-quality proxies and physician-provided reasons suggests that simple image statistics do not fully capture the clinical interpretation of inspection interruptions. This motivates learning reason attribution from clinical annotations and temporal context.

\section{Reliability-Aware Interval Supervision}

\subsection{Compiled targets and their annotation origin}

For a withdrawal with frames $x_{1:T}$, the inspection state is $z_t\in\{\V,\D,\E\}$. A physician produces $\mathcal A=\{(s_k,e_k,c_k,R_k)\}$, where $(s_k,e_k)$ are coarse endpoints, $c_k\in\{\D,\E\}$, and $R_k$ is a multi-label reason set.

The annotation protocol motivates three distinct supervision assumptions: temporal labels may be less reliable near annotated endpoints; V is assigned implicitly outside annotated intervals; and negative reason labels outside annotated intervals may provide weaker supervision. IntervalSup encodes these assumptions through boundary-dependent weights, asymmetric implicit-state targets, and reason-specific observation weights. Interior consistency additionally discourages unnecessary posterior variation away from annotated transitions.

\subsection{State target and boundary confidence}

Let $d_t$ denote the distance in seconds to the closest annotated endpoint, including endpoints within overlaps. The boundary weight is
\begin{equation}
 b_t=\max\left\{w_{\min},\min\left(1,\frac{d_t}{\tau}\right)\right\},
 \qquad \tau=1.0~\mathrm{s},\quad w_{\min}=0.2 .
 \label{eq:boundary-confidence}
\end{equation}
For implicit V, set $a_t=0.5$, $y_t=(0.90,0.05,0.05)$ in V/D/E order and $m_t=0.1$. For explicitly annotated D/E, use $a_t=m_t=1$ and a one-hot target $y_t$ for $\widetilde z_t$. The smaller $m_t$ reflects weaker negative evidence outside annotated intervals. State class weights are $c_{\V}=1.0$, $c_{\D}=2.0$ and $c_{\E}=1.5$.

\subsection{Reason observability and interior consistency}

Let $\mathcal U$ index all unpadded minibatch steps and $\mathcal I^\circ$ index adjacent pairs within the same window whose two steps lie more than $\tau$ from every annotated endpoint. For each $t\in\mathcal U$, set $w_t=b_t a_t c_{\widetilde z_t}$ and $v_t=b_t m_t$. The objective combines cross-entropy (CE), binary cross-entropy (BCE) and total variation (TV).
We use the following normalization for each term.
\begin{align}
\mathcal L_g&=\frac{\sum_{t\in\mathcal U} w_t\,\mathrm{CE}(y_t,p_t)}
                  {\max(1,\sum_{t\in\mathcal U} w_t)},\\
\mathcal L_r&=\frac{\sum_{t\in\mathcal U}v_t\,\frac{1}{8}\sum_{j=1}^{8}
                        \mathrm{BCE}(\widetilde r_{tj},\widehat r_{tj})}
                  {\max(1,\sum_{t\in\mathcal U} v_t)},\\
\mathcal L_{\mathrm{TV}}&=\frac{\sum_{(t-1,t)\in\mathcal I^\circ}\|p_t-p_{t-1}\|_1}
                  {\max(1,|\mathcal I^\circ|)},\\
\mathcal L_{\mathrm{IS}}&=\mathcal L_g+\mathcal L_r+0.1\,\mathcal L_{\mathrm{TV}}.
\label{eq:intervalsup}
\end{align}
The denominator floors reproduce the implementation. An empty eligible set contributes zero. State class weights act on the compiled class even for the soft V target.

A 1-s band limits attenuation to five decision intervals on each side of an annotated endpoint. The 0.2 floor retains supervision near short events. The 0.5 observation weight and soft target retain V as the dominant class with reduced influence. The 0.1 reason weight preserves weak negative evidence. The 0.1 TV coefficient places a secondary smoothing penalty on predictions away from annotated transitions. These constants express fixed annotation assumptions. The component study changes individual rules with the architecture and fitting recipe held fixed to assess their effects (main Table~7).

Transition-conditioned sampling is an optimization choice. A procedure is sampled in proportion to duration; with probability 0.5, a 128-step (25.6-s) window is constrained to contain a state transition, and otherwise its start is sampled uniformly. Constant-state procedures supply uniformly sampled windows. Transition sampling increases exposure to short D/E episodes during optimization; evaluation retains the original full-sequence prevalence.

\section{Multi-Expert Architecture and Training}

\label{sec:training-details}

Sections~S3.1--S3.3 describe the auxiliary supervision, training partitions, and fusion procedure of the final IntervalSup-PB framework. Sections~S3.4--S3.9 document the representation and temporal-model development experiments, including the supervision-only IntervalSup-GRU comparator and auxiliary models.

\onecolumn
\setlength{\intextsep}{9pt plus 1pt minus 1pt}\setlength{\textfloatsep}{12pt plus 1pt minus 1pt}\setlength{\floatsep}{12pt plus 1pt minus 1pt}

\subsection{Auxiliary source-domain supervision and checkpoint provenance}
\label{sec:aux-source}
InfoColon \citep{choi2026infocolon} provides second-level annotations for colonoscopy videos. Our source-domain cohort is from Seoul National University Hospital (SNUH). Its native categories are informative, wall, bubble, blurry, bad light, tool and obstacles. The SNUH partition contains 100 fitting, 20 source diagnostic and 31 held-out procedures. The Enze partition contains 60 fitting, 12 validation and 24 fixed test withdrawals with V/D/E and eight reason labels. A nested 48/12 split of the 60 Enze training procedures supplies prototype fitting and decoder selection.

Each update for the dense short-event branch uses 32 clinical windows, 12 regular SNUH windows and 12 short-event SNUH windows. Regular source windows are the first and last 24 observations of the archived source sequences. The short-event cache supplies additional 24-observation windows. 

A shared recurrent representation supports a clinical state/reason head and a separate native seven-category head. The clinical loss includes IntervalSup, while source training uses class-weighted cross-entropy (coefficient 0.40), short-event support (0.12) and non-event suppression (0.18). The 20-procedure SNUH partition supplies source-domain diagnostics. The 31-procedure partition remains held out. The 12-case Enze validation set supplies checkpoint selection. All three frozen dense-branch checkpoint SHA-256 digests match the joint-training receipts. EndoVLM supplies frozen visual embeddings \citep{yi2026endovlm}.

Two author-released models provide scores during inference. The released method is accuracy-driven adaptive threshold Bayesian active learning by disagreement (AD-BALD). Choi et al. report SNUH and publicly sourced frames in the classifier development material \citep{choi2026infocolon}. The release overlaps with the SNUH source domain; its documentation does not establish the exact case-level intersection with our split. We froze the two classifiers for the Enze experiments. Fusion uses their nine logits. The feature cache also retains the 384-dimensional class-token embedding from the seven-class model.

\subsection{Training partitions and cross-fitting}

The prototype library was built from 48 of the 60 Enze training procedures. The remaining 12 form the internal shadow set for decoder selection. The separately held 12-case Enze validation partition is used for clinical branch checkpoint selection and development analyses. The 24 fixed test procedures had been examined in earlier model comparisons. We applied the frozen policies to these procedures without refitting. We use the same fused state and reason probabilities throughout the decoder ablation.

\begin{table}[!htbp]\centering\small
\caption{Role of each patient-disjoint or nested data partition in training and evaluation.}
\begin{tabular}{lrll}\toprule
Partition & Procedures & Labels & Role \\\midrule
Enze fitting & 60 & Three states and eight reasons & Clinical branch fitting \\
Enze validation & 12 & Three states and eight reasons & Clinical checkpoint and development evaluation \\
Enze fixed test & 24 & Three states and eight reasons & Frozen-model evaluation \\
Enze fitting, nested & 48 & Three states and eight reasons & Prototype library, decoder and temperature fitting \\
Enze selection, nested & 12 & Three states and eight reasons & Decoder and temperature selection \\
InfoColon SNUH fitting & 100 & Native seven categories & Auxiliary gradient updates \\
InfoColon SNUH diagnostic & 20 & Native seven categories & Source-domain diagnostic evaluation \\
InfoColon SNUH held-out & 31 & Native seven categories & Held-out source partition \\
\bottomrule\end{tabular}
\end{table}

To control in-sample stacking bias, the training packets use out-of-fold expert predictions. The meta-learner uses a second five-fold patient split on the 60 Enze training procedures. In each meta-fold, the remaining 48 procedures supply 40 optimization and eight checkpoint-selection cases. The omitted fold receives predictions from two independently fitted fusion models. Final fusion fits use three seeds with seed-specific 48/12 optimization and shadow partitions inside the 60 training cases. The cross-fitted predictions support calibration and decoder development.

\subsection{Fusion parameterization and objective}

Each packet contains $5\times3$ log state probabilities, $5\times8$ reason probabilities and 24 context values. The latter comprise three posterior means, three between-expert standard deviations, nine differences at lags of 1, 5 and 15 samples and nine source logits transformed by $\tanh(u/4)$. For an unavailable lag at the start of a video, the first posterior supplies the boundary value. The 384-dimensional cached class token is unused by this fusion computation.

For the ContextPool model in main Section~3.5.3, write the 20 MLP outputs in implementation order as 15 weight offsets $g_{t,i,k}$, one reason offset $u_t$, three bias offsets $v_{t,k}$ and one temperature offset $w_t$. Let $m_i$, $b_k$ and $\theta$ denote learned, time-independent parameters. The model uses
\begin{align}
 \alpha_{t,i,k} &=
 \frac{\exp(m_i+0.75\tanh g_{t,i,k})}
 {\sum_{\ell=1}^{5}\exp(m_\ell+0.75\tanh g_{t,\ell,k})},\\
 \gamma_t &=0.15\tanh u_t,\qquad
 \beta_{t,k}=0.24\tanh(b_k+v_{t,k}),\\
 \mathcal T_t &=\exp\!\left[0.30\tanh(\theta+w_t)\right].
\end{align}
We initialize $m_i$ to the logarithm of the corresponding entry of $(0.22,0.22,0.22,0.22,0.12)$ in branch order. The final MLP layer, $b_k$ and $\theta$ start at zero. Each seed applies the state softmax and clips the corrected reasons before probability averaging.

The event-aware fusion objective is
\begin{equation}
\begin{aligned}
 \mathcal L_{\rm fuse}={}&L_{\rm NLL}+0.32L_{\rm near}+0.20L_{\rm Brier}
 +0.36L_{\rm reason}\\
 &+0.70L_{\rm time}+0.08L_{\rm short}+0.12L_{\rm false}.
\end{aligned}
\end{equation}
$L_{\rm NLL}$ averages state negative log likelihood (NLL) over all samples and $L_{\rm near}$ averages it within 1~s of an annotated endpoint. $L_{\rm Brier}$ is the mean sum of squared class-probability errors. $L_{\rm reason}$ is binary cross-entropy averaged with weights $0.2+0.5\mathbf{1}\{\widetilde r_{tj}>0\}+0.3\mathbf{1}\{\widetilde z_t\ne\mathrm V\}$ and normalized by their sum. For $L_{\rm time}$ and $L_{\rm false}$, a differentiable two-sample persistence filter acts on the fused logits at an additional temperature of 0.24. The time term applies smooth $L_1$ loss (transition at 0.08) to each window's signed valid-fraction error after the first five samples. The false-transition term penalizes entry into D or E on adjacent implicit V samples both more than 1.4~s from an annotated endpoint. The short-event term rewards at least one adjacent pair supporting the correct state in each complete D/E run of two to ten samples. Training uses 17 epochs of 52 updates, with 20 windows of 128 samples per update.

The fusion objective addresses three complementary aspects of inspection assessment: probability quality, event recognition, and cumulative measurement accuracy. The NLL, near-endpoint, Brier, and reason terms supervise probabilistic predictions, while the time, short-event, and false-transition terms encourage accurate inspection-time accounting and coherent temporal behaviour. This objective complements the downstream bounded decoder, which imposes an explicit deterministic constraint on cumulative state revisions during inference.

For probability-based evaluation, we applied a separate context-dependent temperature model to the fused state distribution. The model produces a positive scalar temperature at each decision step using four coefficients shared across the sequence. This step follows the learned temperature inside each fusion network. Let $x_t$ contain an intercept, $\|q_t-q_{t-1}\|_1$, the sum of the three across-expert standard deviations of state probabilities, and an indicator that the argmax state is D or E. The first difference is zero at the initial step. We used
\[
T_t^{\mathrm{eval}}=\exp\{\operatorname{clip}(x_t^\top\theta,-0.35,0.42)\},\qquad
p_t^{\mathrm{eval}}=\operatorname{softmax}\!\left(
\frac{\log\max(q_t,10^{-9})}{T_t^{\mathrm{eval}}}\right),
\]
with $\theta\approx(-0.177394,0.144968,0.203059,0.300000)^\top$.
The matched decoders use identical fused inputs before this evaluation step. Reason probabilities and decoded states are unchanged.

\paragraph{Fitting and selection}
We used five-fold out-of-fold state predictions from the 60 training procedures. A fixed nested split assigned 48 procedures to coefficient fitting and 12 to candidate selection. The separate 12-procedure clinical validation set and the 24 fixed test procedures contributed no annotations to this fit or selection. We froze the selected coefficients before applying them to the test predictions.

Let $w_{it}=1/(48n_i)$ for step $t$ of procedure $i$ with $n_i$ steps. Let $b_{it}$ indicate an annotated endpoint within 1~s, $c_{it}$ denote the maximum calibrated probability and $a_{it}$ indicate a correct argmax. The temperature preserves the argmax. With $\ell_{it}=-\log\max(p_{it}^{\mathrm{eval}}(\widetilde z_{it}),10^{-8})$, we minimized
\[
\begin{aligned}
J_{\lambda}(\theta)={}&0.52\sum_{it}w_{it}(1+0.75b_{it})\ell_{it}
 +\lambda\sum_{j=1}^{14}\sqrt{R_j^2+2\times10^{-8}}+0.008\|\theta\|_2^2,\\
R_j={}&\sum_{it} w_{it}(c_{it}-a_{it})
 \max\!\left(0,1-\frac{|c_{it}-u_j|}{0.062}\right).
\end{aligned}
\]
The 14 centres $u_j$ are equally spaced from 0.365 to 0.985 inclusive. These overlapping triangular weights smooth the calibration penalty during fitting. Reported expected calibration error (ECE) uses 15 non-overlapping bins (Section~S7.1).

For each $\lambda\in\{0.45,1.1,2.0\}$, we initialized the limited-memory Broyden--Fletcher--Goldfarb--Shanno optimizer with box constraints (L-BFGS-B) at zero and bounded the four absolute coefficients by $(0.30,0.40,0.45,0.30)$. We compared the zero vector, each fitted vector and its half-scale version. On the 12 nested selection procedures, we minimized the patient mean of $0.72\,\mathrm{ECE}+0.12\,\mathrm{NLL}+0.16\,\mathrm{NLL}_{\mathrm{near}}$, substituting overall NLL when a procedure had no near-endpoint steps. The fourth selected coefficient reached its upper bound. Table~\ref{tab:extra23C} separates this frozen protocol from a post-hoc clinical validation refit.

\subsection{Frozen encoder screen}

\begin{figure}[!htbp]
\centering
\includegraphics[width=\textwidth]{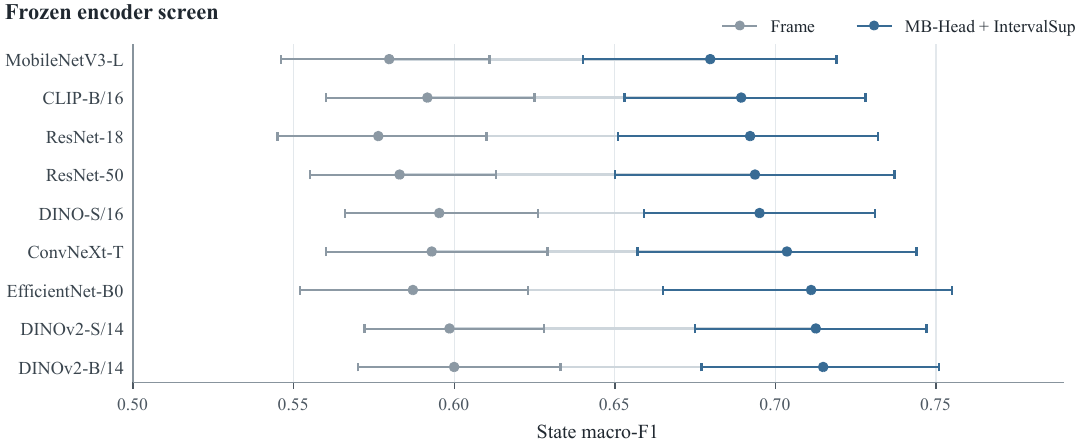}
\caption{\textbf{Frozen encoder screen.} State macro-F1 averages the class-specific F1 scores. Each configuration used one training seed. Points show patient-macro scores for Frame and for MB-Head with IntervalSup. Horizontal bars show 95\% confidence intervals from patient-level bootstrap resampling. Connecting lines pair results for the same encoder. The primary comparison uses three-seed ensembles.}
\label{fig:s2}
\end{figure}

The frozen representation screen covered ImageNet-pretrained residual networks with 18 or 50 layers (ResNet-18/50) \citep{he2016deep}, EfficientNet-B0 \citep{tan2019efficientnet}, MobileNetV3-Large (MobileNetV3-L) \citep{howard2019searching}, and ConvNeXt-Tiny (ConvNeXt-T) \citep{liu2022convnet}. The screen also included vision transformers (ViTs) pretrained with self-distillation with no labels (DINO) \citep{caron2021emerging}, DINOv2 \citep{oquab2023dinov2}, or contrastive language--image pretraining (CLIP) \citep{radford2021learning}. ViT-S and ViT-B are the small and base variants. The suffixes /14 and /16 indicate square patches with 14- or 16-pixel sides. Each configuration in Fig.~\ref{fig:s2} uses the indicated encoder size and patch size. Each representation was paired with Frame under plain supervision and MB-Head under IntervalSup.

The exploratory representation screen indicates that introducing temporal modelling produced a larger observed performance change than switching among the evaluated frozen image encoders. The temporal comparison also changed supervision. These results motivated the use of a fixed hybrid visual representation combining EfficientNet-B0 and DINOv2-S/14 for the subsequent controlled temporal-supervision comparisons.

\subsection{IntervalSup-GRU}

The 1,664-dimensional hybrid feature was regularized with input dropout 0.2, layer-normalized, projected to 256 dimensions, and passed through a Gaussian error linear unit (GELU). A two-layer causal gated recurrent unit (GRU) \citep{cho2014learning} used width 256 and inter-layer dropout 0.1. Separate linear heads produced three state logits and eight reason logits. The temporal head contained 1,221,899 trainable parameters; image encoders remained frozen.

\begin{table}[!htbp]
\centering
\caption{Primary training configuration.}
\label{tab:s3}
\begin{minipage}{.8506\linewidth}
\fontsize{8.5}{10}\selectfont
\renewcommand{\arraystretch}{1.218}
\setlength{\tabcolsep}{0pt}
\begin{tabular}{@{}>{\raggedright\arraybackslash}p{.225\linewidth}>{\raggedright\arraybackslash}p{.28\linewidth}>{\raggedright\arraybackslash}p{.255\linewidth}>{\raggedright\arraybackslash}p{.24\linewidth}@{}}
\toprule
\multicolumn{2}{@{}l}{\textbf{A. Sampling and training}} &
\multicolumn{2}{l@{}}{\textbf{B. Optimization}} \\
\cmidrule(r{14pt}){1-2}\cmidrule{3-4}
Sampling rate & 5~Hz & Optimizer & AdamW \\
Window length & 128 steps (25.6~s) & Peak learning rate & $5\times10^{-4}$ \\
Planned epoch size & 2,000 windows & Weight decay & 0.01 \\
Window sampling & 50\% transition-centred & Learning rate schedule & OneCycle \\
Batch size & 32 windows & Warm-up fraction & 10\% \\
Maximum epochs & 40 & Gradient clipping & $\ell_2$ norm capped at 5.0 \\
\addlinespace[6pt]
\multicolumn{2}{@{}l}{\textbf{C. Model and checkpoint selection}} &
\multicolumn{2}{l@{}}{\textbf{D. Interval supervision and decoding}} \\
\cmidrule(r{14pt}){1-2}\cmidrule{3-4}
Hybrid features & 1,664 dimensions & Boundary radius & $\tau=1.0$~s \\
GRU hidden width & 256 units & Minimum boundary weight & $w_{\min}=0.2$ \\
Input dropout & 0.20 & Implicit V weight & 0.5 \\
GRU dropout & 0.10 & Implicit V smoothing & 0.1 \\
Random seeds & 0, 1, 2 & Reason weights & 1.0 (D/E), 0.1 (implicit V) \\
Early stopping patience & 8 epochs & Interior TV coefficient & 0.1 \\
Selected checkpoint & Best validation score & State confirmation & 2 samples (0.2~s delay) \\
\bottomrule
\end{tabular}
\par\smallskip\footnotesize\noindent
AdamW denotes adaptive moment estimation with decoupled weight decay.\\ The validation score gives equal weight to State macro-F1 and reason mean average precision (mAP).
\end{minipage}
\end{table}

\subsection{Multi-branch temporal head}

The primary MB-Head used IntervalSup and projected features to 192 dimensions and fused four causal branches: identity; five residual dilated-convolution blocks with kernel size three and dilations 1, 2, 4, 8, and 16 \citep{farha2019ms}; a one-layer GRU \citep{cho2014learning}; and exponential feature memories with 2-, 10-, and 60-s time constants. Learned sigmoid gates fused the branches, and one variant appended a detached state posterior to the reason-head input. MB-Head contained 1,548,199 trainable parameters with hybrid features. Component ablations removed convolution, recurrence, memory, hierarchy, or causality.

\subsection{Training Conditions}

LR denotes learning rate. The six shared-feature models use the same frozen hybrid representation, patient split, window sampler, optimization budget, and selection criterion. Their architectural and supervision choices are explicit in Table~S6. The matched plain-versus-IntervalSup comparisons in Table~S16 hold the temporal trunk fixed. These comparisons address different questions: the primary table compares implemented systems, while the matched supervision pairs estimate the effect of the supervision package.

\begin{table}[!htbp]\centering\footnotesize
\caption{Controlled factors and experiment-specific training conditions.}
\label{tab:s17}
\begin{tabular}{@{}lp{3.3cm}p{3.9cm}p{5.0cm}@{}}\toprule
Experiment & Input and data & Optimization & Interpretation \\ \midrule
Matched supervision & Same hybrid features and split as the primary study & Same 40-epoch recipe within each trunk & GRU, LRCN, TeCNO, and MB-Head each have plain and IntervalSup runs. \\
Hybrid Transformer & Same hybrid features and 60/12/24 split & Same 40-epoch recipe; input dropout 0.2; seeds 0, 1, 2 & Representation-matched causal-attention control with plain supervision. \\
B0 screen / ablations & Frozen EfficientNet-B0, 1280 dimensions; fixed split or cross-validation fold & 30-epoch ceiling; batch 32; peak LR $10^{-3}$; patience 8 & Architecture, supervision, and encoder effects are evaluated within the stated feature condition. \\
Self-training & 60 labelled training patients plus 222 unlabelled withdrawals & 40-epoch ceiling; paired batches of 32 labelled and 32 pseudo-labelled windows; patience 10 & Additional-data experiment with a three-seed teacher ensemble and three student seeds. \\
End-to-end controls & Jointly trained image or clip encoders; 60/12/24 split & Image: 20-epoch ceiling; clip: 8; peak LR $10^{-4}$; patience 3 & Single-seed system comparisons with explicit model-specific batch sizes and inference strides. \\
Primary six systems & Frozen hybrid, 1664 dimensions; 60/12/24 patients & 40-epoch ceiling; batch 32; peak LR $5\times10^{-4}$; patience 8 & Frame, GRU, LRCN, TeCNO, and MB-Head use plain supervision. IntervalSup-GRU uses the reliability-weighted objective. Seeds 0, 1, 2. \\
\bottomrule\end{tabular}

\end{table}

\subsection{Shared Training and Checkpoint-Selection Protocol}
The primary feature-based runs use 128 consecutive 5-Hz feature steps (25.6 s), sampled in proportion to procedure length. Half of window draws target a compiled state transition; the remaining draws sample a uniform start within the selected procedure. The configured epoch contains 2,000 windows. With batch size 32 and incomplete final batches dropped, each epoch performs 62 minibatch iterations and consumes 1,984 sampled windows. All six primary heads apply input dropout 0.2. Encoder weights stay frozen. AdamW uses weight decay 0.01 and a one-cycle schedule with a peak learning rate of $5\times10^{-4}$ and a 10\% warm-up fraction. Training uses mixed precision on the Compute Unified Device Architecture (CUDA) platform and gradient-norm clipping at 5. The scheduler spans the configured 40-epoch ceiling; an early-stopped run retains the corresponding schedule prefix.

After every epoch, evaluation uses all 12 validation procedures at the full 5-Hz grid. The selection score is $0.5\,\text{State macro-F1}_{\mathrm{val}}+0.5\,\mathrm{reason\ mAP}_{\mathrm{val}}$. A strict improvement saves the checkpoint; patience eight ends fitting eight epochs after the last improvement. Seed identities are 0, 1, and 2. The selected weights produce the corresponding test results in Tables~S7, S11 and S12. A probability ensemble averages the three independently trained models before patient metrics and decoding; mean-seed results instead average three scalar metric values.

Training losses have objective-specific scales. Multi-stage convolutional models sum their intermediate-stage losses, IntervalSup changes weights and target distributions, and self-training adds a pseudo-label term. The curves therefore describe optimization within each model. The common validation criterion supplies the shared checkpoint-selection endpoint. Dots identify selected checkpoints, and every trajectory ends at its recorded stopping epoch.

\begin{table}[!htbp]\centering\footnotesize
\caption{Primary six models: complete per-seed training and test records.}
\label{tab:s18}
\begin{tabular}{@{}lrr rrrrrrr@{}}\toprule
Model & Seed & Stop & Select & Val. score $\uparrow$ & State macro-F1 (test) $\uparrow$ & Reason AP $\uparrow$ & Seg. F1 $\uparrow$ & Edit $\uparrow$ & Minutes \\ \midrule
Frame (plain) & 0 & 21 & 13 & 0.537 & 0.601 & 0.410 & 33.2 & 39.2 & 0.69 \\
Frame (plain) & 1 & 19 & 11 & 0.532 & 0.604 & 0.413 & 32.1 & 36.3 & 0.62 \\
Frame (plain) & 2 & 21 & 13 & 0.538 & 0.595 & 0.414 & 31.5 & 36.5 & 0.70 \\
GRU (plain) & 0 & 22 & 14 & 0.690 & 0.708 & 0.565 & 51.5 & 70.7 & 1.00 \\
GRU (plain) & 1 & 19 & 11 & 0.659 & 0.718 & 0.569 & 54.6 & 77.2 & 0.86 \\
GRU (plain) & 2 & 23 & 15 & 0.669 & 0.709 & 0.551 & 52.8 & 75.9 & 1.04 \\
LRCN (plain) & 0 & 22 & 14 & 0.683 & 0.706 & 0.564 & 53.0 & 72.2 & 0.98 \\
LRCN (plain) & 1 & 26 & 18 & 0.673 & 0.699 & 0.557 & 51.4 & 73.7 & 1.15 \\
LRCN (plain) & 2 & 21 & 13 & 0.676 & 0.720 & 0.562 & 53.9 & 71.5 & 0.93 \\
TeCNO (plain) & 0 & 22 & 14 & 0.652 & 0.715 & 0.534 & 51.2 & 69.4 & 1.29 \\
TeCNO (plain) & 1 & 25 & 17 & 0.653 & 0.695 & 0.536 & 48.2 & 65.6 & 1.43 \\
TeCNO (plain) & 2 & 21 & 13 & 0.644 & 0.706 & 0.532 & 49.1 & 69.4 & 1.23 \\
MB-Head (plain) & 0 & 22 & 14 & 0.676 & 0.710 & 0.551 & 52.3 & 72.6 & 2.76 \\
MB-Head (plain) & 1 & 20 & 12 & 0.678 & 0.699 & 0.568 & 55.5 & 75.1 & 2.50 \\
MB-Head (plain) & 2 & 38 & 30 & 0.679 & 0.708 & 0.553 & 51.2 & 71.1 & 4.75 \\
IntervalSup-GRU & 0 & 21 & 13 & 0.700 & 0.714 & 0.584 & 56.8 & 77.8 & 0.70 \\
IntervalSup-GRU & 1 & 19 & 11 & 0.685 & 0.722 & 0.583 & 56.8 & 74.3 & 0.49 \\
IntervalSup-GRU & 2 & 20 & 12 & 0.682 & 0.729 & 0.581 & 56.8 & 76.7 & 0.51 \\
\bottomrule\end{tabular}

\par\smallskip\begin{minipage}{\textwidth}\footnotesize Epochs are one-based. Stop is the last completed epoch; Select is the first epoch attaining the maximum validation score. State macro-F1 (test) and reason AP use the 0--1 scale; segmental F1@50 and edit use 0--100. Minutes sum the recorded training-plus-validation epoch durations and exclude feature extraction, initialization, and final evaluation. Each row is one trained model; probability ensembles are reported separately.\end{minipage}

\end{table}

\begin{figure}[!htbp]\centering\includegraphics[width=\textwidth]{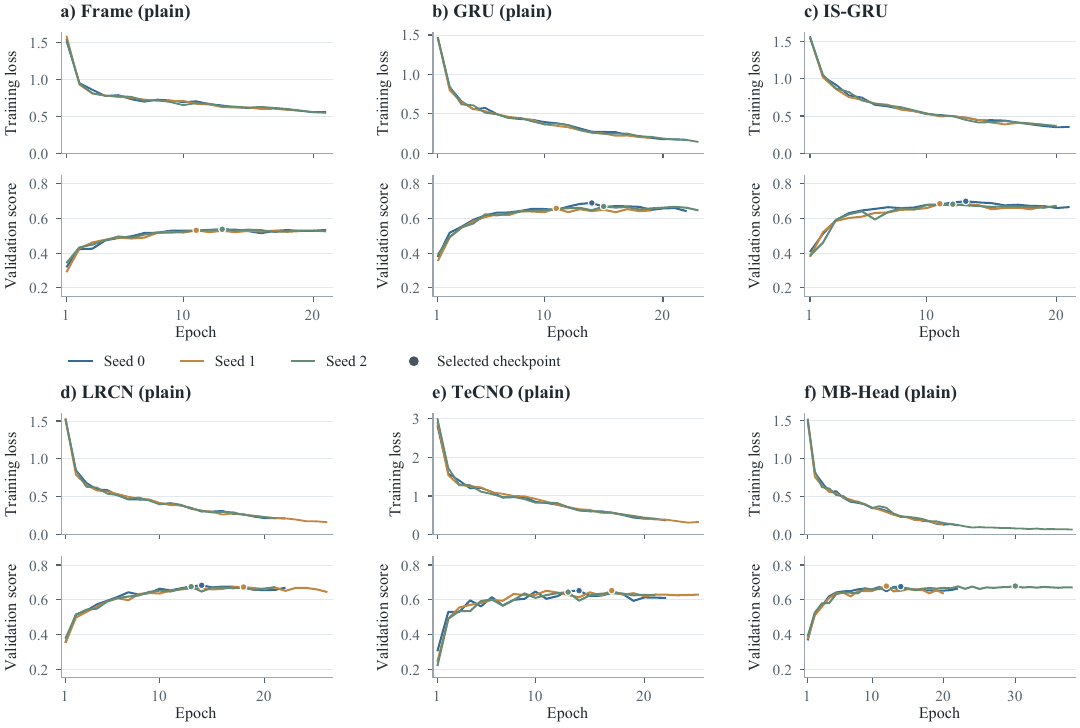}
\caption{\textbf{Primary learning trajectories.} Each model has a training-loss panel and a validation-selection panel. Colors identify seeds 0, 1, and 2; dots mark the selected checkpoints. MB-Head uses plain supervision. Curves retain every observed epoch and the actual stopping point. The validation score is the equally weighted mean of raw State macro-F1 and patient-macro reason mAP. Loss scales follow each model\textquotesingle{}s objective.}
\label{fig:s9}
\end{figure}

\subsection{Pretraining and auxiliary localization}
MTFM initializes a temporal trunk using 282 sequences: the 60 labelled training withdrawals and the 222 unlabelled withdrawals described in Section~S1.1. The pretraining set excluded all clinical validation and test withdrawals. Pretraining uses seed zero, 30 epochs, 4,000 windows per epoch, batch size 32, window length 128, AdamW with peak learning rate $5\times10^{-4}$ and weight decay 0.01, one-cycle warm-up fraction 0.1, and gradient-norm clipping at 5. The objective sums masked-step reconstruction and forecasts at one, five, and 25 steps, using standardized-feature mean squared error plus cosine distance. Masked spans contain five to 25 steps with an approximately 15\% masking budget. The final pretrained trunk initializes three independently fitted supervised seeds. The archive retains GRU, LRCN, and MB-Head pretraining histories; the reported GRU objective comparison uses the GRU initialization. The event-timing variant uses timing weight one, margin 0.2, onset support two steps, and early-event support ten steps, as specified in its saved supervision configuration.

The auxiliary withdrawal localizer uses frozen MobileNetV3-Large features at 1 Hz, a 128-dimensional projection, a two-layer GRU with 128 hidden units, and one binary output. Its split contains 91 training, 12 validation, and 24 test procedures. Each epoch draws one random 300--900-s crop per training procedure and applies binary cross-entropy with AdamW (learning rate $10^{-3}$, weight decay 0.01). The recorded run completed 40 epochs and selected epoch 19 by maximum validation temporal IoU (0.978). A centered 15-s moving average and longest above-0.5 interval define the withdrawal crop offline. Test median absolute start and end errors were 3.53 and 3.66 s, with mean temporal IoU 0.912. Figure~S4 includes its training and selection curves alongside feature pretraining.

\begin{figure}[!htbp]\centering\includegraphics[width=\textwidth]{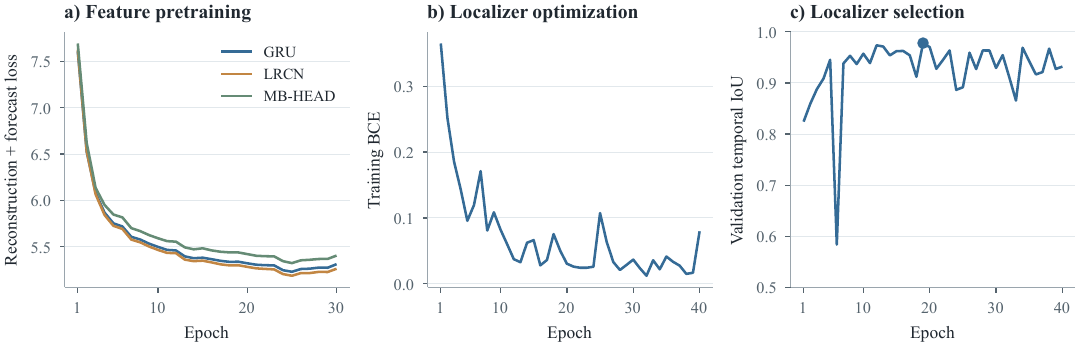}
\caption{\textbf{Additional training stages.} (a) Complete 30-epoch feature-pretraining losses for GRU, LRCN, and MB-Head. These objectives combine masked reconstruction and future-feature prediction. (b) Auxiliary localizer binary cross-entropy. (c) Localizer validation temporal IoU, with the selected epoch marked. The localizer supplies an offline withdrawal crop; the quality model subsequently processes that crop causally.}
\label{fig:s16}
\end{figure}

\FloatBarrier
\section{Reference Decoder and Prototype-Guided Bounded Decoding}

\subsection{Causal decoding}

For the standard persistence comparator, a candidate state replaces the current output only after remaining the argmax for two consecutive decision steps. The final IntervalSup-PB framework instead uses the duration-aware reference trajectory and prototype-guided refinement described below.

The recurrent state updates one frame at a time on the 5-Hz grid. Probability ensembling averages three seed-specific state and reason outputs. Two-sample persistence adds one 0.2-s confirmation interval after the first candidate sample. Frame discrimination uses raw probabilities. Segment, event, and procedure-profile endpoints use the decoded sequence where stated.

\subsection{Reference trajectory}

Let $q_t$ denote the fused state probabilities before the separate calibration step used for probability evaluation. Let $h_t$ estimate proximity to a boundary and $v_t$ estimate valid occupancy. We fitted logistic models for proximity to an annotated endpoint within 0.6~s and for the valid state, respectively, using out-of-fold predictions. Both models used the 48 fitting procedures, equal total weight per procedure, inverse regularization strength $C=0.024$, the current posterior, absolute changes over one and five steps, the first three auxiliary visual scores and three-step changes in all nine scores. We used $v_t=0.60\,p_t^{\mathrm{valid}}+0.40\,q_{t,V}$, where $p_t^{\mathrm{valid}}$ is the output of the valid-state logistic model.

\par\smallskip\noindent\textbf{Directional evidence.}
The directional path starts at $y_1=\arg\max_k q_{1,k}$ with zero accumulated evidence. Write $I(k)=\mathbf{1}\{k=V\}$, $i=y_{t-1}$ and $\ell_{t,k}=\log\max(q_{t,k},10^{-8})$. For each $k\ne i$, the path uses
\begin{align*}
D_{t-1}&=\sum_{u<t}\big[v_u-I(y_u)\big],\\
m_{t,k}&=\ell_{t,k}-\ell_{t,i}
 +0.25\,[I(k)-I(i)]\tanh(D_{t-1}/25),\\
A_{t,k}&=\max\{0,\,0.55 A_{t-1,k}
 +\operatorname{clip}(m_{t,k},-1.3,1.3)\},\\
g_t&=\operatorname{clip}\big(1-0.45(h_t-0.20),0.60,1.30\big),\\
\tau_V&=1.00,\qquad \tau_D=\tau_E=0.65.
\end{align*}
Among candidates with $m_{t,k}>0$, the path switches to the state with the largest positive excess $A_{t,k}-g_t\tau_k$ and resets all evidence to zero. It retains the current state if no candidate meets these conditions. The directional path has its own occupancy residual $D_{t-1}$. The prefix bound in the main text applies later, during prototype-guided refinement.

\par\smallskip\noindent\textbf{Path selection.}
For a current path $a$ and an alternative $b$, let $u$ be the first step of a disagreement. Define $d$ as the accumulated count of valid steps in $a$ minus that in the selected output before $u$. At each stage, the selection rule starts with $d=0$ and follows $b$ until the next agreement if
\[
s_u+\lambda [I(b_u)-I(a_u)]\tanh(d/6)>c.
\]
Otherwise it follows $a$ until the next agreement. The initial comparison uses two-sample persistence as $a$ and the directional path as $b$. The onset score $s_u$ is a ridge regression estimate of the reduction in local error from the current posterior, its one-step change, expert disagreement and lag features, both candidate states, $h_u$, $v_u$, the posterior margin and the log-transformed ages of both paths at onset. The initial threshold and feedback coefficient are $(c,\lambda)=(-0.08,0.12)$.

\par\smallskip\noindent\textbf{Reason-conditioned update.}
A three-class logistic model estimates $p^R_t$ from logits of mean reason probabilities, absolute one-step changes in mean reason probabilities, between-expert reason dispersions, the dense expert's state probabilities and seven auxiliary visual scores. We compute $R_{t,k}=\operatorname{clip}(\log p^R_{t,k}-\ell_{t,k},-1.4,1.4)$. A new directional candidate uses $\operatorname{softmax}(\ell_t+0.40R_t)$ and a base threshold of $0.80\times0.65=0.52$ for D and E. Its threshold for V remains 1.00. The onset score is $R_{u,b_u}-R_{u,a_u}-0.60 I(b_u)$, with $(c,\lambda)=(0.80,0.10)$.

\par\smallskip\noindent\textbf{Duration adjustment.}
A forward filter tracks three states and eleven age bins, with the last bin pooling ages of at least eleven samples. Let $H_{k,j}$ denote the estimated probability of leaving state $k$ at age $j$ and $M_{kk'}$ the conditional probability of moving to $k'\ne k$. We estimated $H_{k,j}=(N^{\rm exit}_{k,j}+0.35)/(N^{\rm exposed}_{k,j}+3)$ on the 48 fitting procedures. The last bin counts every exposed sample beyond age ten. We added one to each off-diagonal transition count before row normalization to obtain $M$. The filter uses
\begin{align*}
w_t&=\operatorname{softmax}(0.78\ell_t+0.22\log p^R_t),\\
\rho_{t,k,j}&=\operatorname{clip}\!\left(
H_{k,j}\operatorname{clip}(1+2.20(h_t-0.18),0.50,2.20),
0.002,0.88\right).
\end{align*}
The initial mass is $w_1$ in the first age bin. At each update, the fraction $1-\rho_{t,k,j}$ advances by one bin, capped at the last bin. The remaining mass moves to the first bin of each other state according to $M$. The predicted mass of each state is multiplied by $\max(w_{t,k},10^{-7})^{1.40}$ and the joint distribution is normalized. The state with the highest marginal mass defines the candidate. The final reference uses the onset score
\[
s_u=\log\max(w_{u,b_u},10^{-8})-\log\max(w_{u,a_u},10^{-8})+0.34h_u-0.18 I(b_u)
\]
with $(c,\lambda)=(0.50,0.12)$. The resulting path is the duration-aware reference for all bounded comparisons.

\subsection{Prototype library and proposal screening}

Prototype-guided refinement comprises exemplar retrieval, candidate generation, episode-start screening, and prefix-wise acceptance. The screening and final acceptance stages use separate margins, as specified below.

Inspection-valid prototypes are sampled from implicit V at a distance greater than 2~s from an annotated endpoint, with out-of-fold probability of V above 0.87 and up to 22 samples per training case. The first four ticks of a short D/E interval supply that episode's prototypes. Normalize the embedding and its three-tick differences independently before concatenation and renormalization. Standardize the per-class mean of the top six similarities on training cases; use a minimum scale of 0.03. The proposal decoder uses a base D/E entry threshold of $0.73\times0.65=0.4745$ and adds the standardized prototype evidence with coefficient 0.15. Proposals are screened at episode start using a prototype-margin threshold of 0.40, including a 0.60 penalty for entering V. The screening score includes a correction $0.13\,\delta\,\tanh(d/6)$, where $\delta$ is the proposed change in the V indicator at onset and $d$ counts reference minus proposed V ticks for accepted spans in this screening stage. The final episode margin uses the standardized prototype difference plus 0.52 times the posterior difference, with a base cut of 0.05 and an additional 0.22 for entering V. Candidate prefixes outside the nine-tick bound revert to the reference path. Outputs from per-tick causal inference were verified against the frozen prefix implementation.

\subsection{Decoder selection}

The last-stage frozen search compared thresholds $\{0.05,0.27,0.52,0.72\}$, feedback strengths $\{0,0.30,0.72\}$ and bound sizes $\{4,9,17\}$ ticks for two reference paths. The fitted ranking retained ten candidates for comparison on development procedures. The descriptive sensitivity analysis varied the bound at $\{0,3,6,9,12,17,30,\text{unbounded}\}$ ticks only. The event-rate-matched control selected its thresholds using predictions, without reference labels from its 12-case development set.

All decoder configurations were selected using development procedures. The final configuration was frozen before the reported fixed-test evaluation.

\FloatBarrier
\section{Baseline Implementations and Extended Comparisons}

\subsection{Baseline implementation map}

Feature-based heads received the same cached hybrid features when indicated, isolating temporal aggregation. End-to-end image and clip models used the common patient split with architecture-specific windows and compute budgets. Table~S8 links the baseline models to their originating publications. LRCN is the long-term recurrent convolutional network. MS-TCN and MS-TCN++ are successive multi-stage temporal convolutional networks. TSM-R50 uses the Temporal Shift Module with a 50-layer ResNet. R(2+1)D-18 is an 18-layer residual network with factorized spatial and temporal convolutions. MViTv2 is Multiscale Vision Transformers version 2, and VideoMAE is a video masked autoencoder. The B, S, and T suffixes indicate base, small, and tiny model variants.

\begin{table}[!htbp]
\centering
\caption{Baseline implementation and citation map.}
\label{tab:s4}
\footnotesize
\begin{tabularx}{\textwidth}{@{}>{\raggedright\arraybackslash}p{0.43\textwidth}>{\raggedright\arraybackslash}Xl@{}}
\toprule
Baseline & Implementation in this study & Causality \\
\midrule
ResNet-18/50 \citep{he2016deep} & Frozen encoder screen; ResNet-50 also fine-tuned end-to-end & Frame-causal \\
EfficientNet-B0 \citep{tan2019efficientnet} & Frozen encoder, hybrid branch, and end-to-end image control & Frame-causal \\
MobileNetV3-L \citep{howard2019searching} & Frozen encoder screen & Frame-causal \\
ConvNeXt-T \citep{liu2022convnet} & Frozen encoder screen and end-to-end image control & Frame-causal \\
DINO ViT-S/16 \citep{caron2021emerging} & Frozen self-supervised encoder screen & Frame-causal \\
DINOv2 ViT-S/14, B/14 \citep{oquab2023dinov2} & Frozen screen; S/14 in the hybrid representation & Frame-causal \\
CLIP ViT-B/16 \citep{radford2021learning} & Frozen vision--language encoder screen & Frame-causal \\
Frame & Two-layer per-step multilayer perceptron on hybrid features & Current frame \\
LRCN \citep{donahue2015long} & One-layer long short-term memory network on hybrid features & Causal \\
GRU \citep{cho2014learning} & Two-layer GRU on hybrid features & Causal \\
TeCNO \citep{czempiel2020tecno} & Two-stage causal dilated temporal convolution on hybrid features & Causal \\
MS-TCN/MS-TCN++ \citep{farha2019ms,li2020ms} & Two-stage dual-dilated temporal convolution & Offline \\
Causal Transformer \citep{vaswani2017attention,czempiel2021opera} & Four masked self-attention layers over the causal window & Causal \\
MB-Head \citep{farha2019ms,cho2014learning} & Identity, dilated convolution, GRU, and exponential memories & Causal \\
TSM-R50 \citep{lin2019tsm} & Eight-frame online-shift clip model & Causal \\
R(2+1)D-18 \citep{tran2018closer} & Sixteen-frame spatiotemporal convolution & Windowed \\
TimeSformer-B \citep{bertasius2021space} & Eight-frame space--time attention & Windowed \\
Video Swin-T \citep{liu2022video} & Sixteen-frame shifted-window transformer & Windowed \\
MViTv2-S \citep{li2022mvitv2} & Sixteen-frame multiscale video transformer & Windowed \\
VideoMAE-B \citep{tong2022videomae} & Sixteen-frame masked-video-pretrained model & Windowed \\
SV-RCNet \citep{jin2017sv}, TMRNet \citep{jin2021temporal}, Trans-SVNet \citep{gao2021trans}, SKiT \citep{liu2023skit}, LoViT \citep{liu2025lovit} & Surgical video recurrent convolutional network (SV-RCNet), temporal memory relation network (TMRNet), a transformer with hybrid embedding aggregation (Trans-SVNet), a fast key-information video transformer (SKiT), and a long video transformer (LoViT) & --- \\
\bottomrule
\end{tabularx}
\end{table}

\subsection{Feature-based models}

Table~S9 compares feature-based temporal models under the specified visual representations and training conditions. Mean-seed scores average independently evaluated model scores, whereas ensemble scores are obtained after averaging model probabilities. These two aggregation protocols are reported separately to distinguish training variability from ensemble performance. All rows use hybrid features except the explicitly labelled EfficientNet-B0 Transformer. Self-training rows use pseudo-labels from additional unlabelled withdrawal crops. The prefix IS denotes IntervalSup supervision in compact model names.

\begin{table}[!htbp]
\centering
\caption{Held-out feature-based comparison on 24 procedures. Point estimates are patient-macro; SegF1@50 and edit are percentages.}
\label{tab:s5}
\scriptsize
\begin{tabular}{@{}lrrrrr@{}}
\toprule
Model & State macro-F1 $\uparrow$ & Reason mAP $\uparrow$ & SegF1@50 $\uparrow$ & Edit $\uparrow$ & ECE $\downarrow$ \\
\midrule
IS-LRCN + self-training, ensemble \citep{donahue2015long} & \textbf{0.730} & 0.591 & 54.6 & 75.2 & 0.071 \\
IS-MB + self-training, ensemble & 0.728 & 0.586 & 56.4 & 74.3 & 0.076 \\
IS-MB, mean seeds & 0.712 & 0.568 & 54.1 & 74.7 & 0.074 \\
MB-Head, plain & 0.706 & 0.558 & 53.0 & 72.9 & 0.105 \\
IS-LRCN \citep{donahue2015long} & 0.718 & 0.574 & 53.6 & 73.3 & 0.078 \\
LRCN, plain \citep{donahue2015long} & 0.708 & 0.561 & 52.8 & 72.5 & 0.074 \\
GRU, plain \citep{cho2014learning} & 0.712 & 0.562 & 53.0 & 74.6 & 0.077 \\
IS-TeCNO + self-training, ensemble \citep{czempiel2020tecno} & 0.724 & 0.579 & 54.1 & 71.1 & 0.073 \\
TeCNO, plain \citep{czempiel2020tecno} & 0.705 & 0.534 & 49.5 & 68.1 & 0.095 \\
MS-TCN++ \citep{li2020ms} & 0.710 & 0.546 & 52.2 & 72.2 & 0.084 \\
Causal Transformer, EfficientNet-B0 \citep{vaswani2017attention,czempiel2021opera} & 0.572 & 0.395 & 26.9 & 54.1 & 0.095 \\
Causal Transformer, hybrid (mean seeds) & 0.610 & 0.425 & 31.0 & 55.1 & 0.087 \\
Causal Transformer, hybrid (ensemble) & 0.645 & 0.455 & 35.9 & 56.9 & \textbf{0.064} \\
Frame, mean seeds & 0.600 & 0.412 & 32.2 & 37.3 & 0.069 \\
Frame, probability ensemble & 0.603 & 0.418 & 33.1 & 38.2 & \textbf{0.064} \\
\textbf{IntervalSup-GRU ensemble} & 0.728 & 0.594 & \textbf{58.1} & \textbf{76.7} & 0.065 \\
IntervalSup-GRU, mean seeds & 0.722 & 0.583 & 56.8 & 76.2 & 0.068 \\
IntervalSup-GRU + self-training, ensemble & 0.721 & \textbf{0.600} & 55.0 & 74.4 & 0.069 \\
\bottomrule
\end{tabular}
\end{table}

Among the reported systems, the self-trained IS-LRCN ensemble had State macro-F1 0.002 above the selected IntervalSup-GRU ensemble, while the selected IntervalSup-GRU ensemble achieved higher segmental F1, edit, and reason mAP with lower ECE. The comparative test profile is reported as retrospective computational evidence. The hybrid Transformer achieved mean-seed State macro-F1 0.610 and ensemble State macro-F1 0.645 under the matched hybrid training budget.

The exploratory comparisons supported the selection of IntervalSup-GRU as the supervision-only temporal comparator. Although alternative configurations achieved higher point estimates on individual metrics, IntervalSup-GRU provided a favourable overall balance of temporal segmentation, reason attribution, and calibration under the joint validation-selection criterion.

\subsection{End-to-end image and clip models}

Table~S10 reports exploratory single-seed runs with jointly trained image or clip encoders. MViTv2-S reached State macro-F1 0.665 and segmental F1@50 40.5, while Video Swin-T had the highest edit score, 63.6. These controls compare pipelines with their respective visual representations, temporal windows, and training budgets. The feature-matched comparisons in Table~S16 address the IntervalSup supervision effect.

\begin{table}[!htbp]
\centering
\caption{Held-out end-to-end image and clip baselines. Each model was trained with one seed. These jointly trained encoders provide exploratory comparisons, separate from the feature-matched three-seed ensembles in the main text.}
\label{tab:s6}
\scriptsize
\begin{tabular}{@{}lrrrrr@{}}
\toprule
Model & State macro-F1 $\uparrow$ & Reason mAP $\uparrow$ & SegF1@50 $\uparrow$ & Edit $\uparrow$ & ECE $\downarrow$ \\
\midrule
EfficientNet-B0 \citep{tan2019efficientnet} & 0.519 & 0.230 & 15.7 & 24.0 & 0.122 \\
ResNet-50 \citep{he2016deep} & 0.492 & 0.223 & 21.5 & 32.7 & 0.123 \\
ConvNeXt-T \citep{liu2022convnet} & 0.515 & 0.280 & 17.8 & 26.7 & 0.115 \\
TSM-R50 \citep{lin2019tsm} & 0.547 & 0.293 & 9.0 & 15.7 & 0.099 \\
R(2+1)D-18 \citep{tran2018closer} & 0.623 & 0.464 & 26.5 & 34.2 & 0.110 \\
Video Swin-T \citep{liu2022video} & 0.400 & 0.231 & 23.3 & \textbf{63.6} & 0.182 \\
MViTv2-S \citep{li2022mvitv2} & \textbf{0.665} & \textbf{0.508} & \textbf{40.5} & 53.7 & \textbf{0.076} \\
TimeSformer-B \citep{bertasius2021space} & 0.589 & 0.432 & 34.9 & 49.0 & 0.122 \\
VideoMAE-B \citep{tong2022videomae} & 0.567 & 0.436 & 27.1 & 39.4 & 0.140 \\
\bottomrule
\end{tabular}
\end{table}

\subsection{Extended temporal controls and the matched Transformer}
The EfficientNet-B0 Transformer condition uses frozen 1,280-dimensional features, a 30-epoch ceiling, and peak learning rate $10^{-3}$. The hybrid Transformer uses the same 1,664-dimensional concatenated features, patient split, 128-step windows, maximum 40 epochs, batch size 32, peak learning rate $5\times10^{-4}$, weight decay 0.01, patience eight, and plain supervision as the other hybrid controls. Its four pre-normalized attention layers have width 256, four heads, feed-forward width 1,024, and dropout 0.1. Input dropout is 0.2 before the hybrid projection and zero in the B0 condition. Learned positional embeddings support at most 512 steps; full-procedure inference uses a sliding causal context after this prefix. Validation checkpoint selection follows the common criterion.

\begin{table}[!htbp]\centering\footnotesize
\caption{Additional temporal models: per-seed fitting and held-out results.}
\label{tab:s19}
\begin{tabular}{@{}lrr rrrrrrr@{}}\toprule
Model & Seed & Stop & Select & Val. score $\uparrow$ & State macro-F1 (test) $\uparrow$ & Reason AP $\uparrow$ & Seg. F1 $\uparrow$ & Edit $\uparrow$ & Minutes \\ \midrule
MB-Head (IS) & 0 & 22 & 14 & 0.685 & 0.712 & 0.562 & 51.6 & 74.3 & 3.17 \\
MB-Head (IS) & 1 & 20 & 12 & 0.691 & 0.703 & 0.566 & 56.3 & 75.3 & 2.55 \\
MB-Head (IS) & 2 & 20 & 12 & 0.676 & 0.722 & 0.575 & 54.5 & 74.4 & 2.56 \\
IS-LRCN & 0 & 18 & 10 & 0.689 & 0.722 & 0.575 & 53.5 & 73.4 & 0.85 \\
IS-LRCN & 1 & 33 & 25 & 0.687 & 0.709 & 0.576 & 52.9 & 72.6 & 1.54 \\
IS-LRCN & 2 & 20 & 12 & 0.690 & 0.724 & 0.570 & 54.4 & 74.0 & 0.93 \\
IS-TeCNO & 0 & 15 & 7 & 0.659 & 0.678 & 0.548 & 50.0 & 68.6 & 0.96 \\
IS-TeCNO & 1 & 23 & 15 & 0.658 & 0.714 & 0.539 & 51.0 & 68.3 & 1.46 \\
IS-TeCNO & 2 & 23 & 15 & 0.672 & 0.715 & 0.548 & 49.8 & 71.1 & 1.46 \\
MS-TCN++ (offline) & 0 & 22 & 14 & 0.658 & 0.712 & 0.548 & 54.6 & 74.5 & 1.43 \\
MS-TCN++ (offline) & 1 & 19 & 11 & 0.659 & 0.709 & 0.543 & 52.6 & 73.8 & 1.20 \\
MS-TCN++ (offline) & 2 & 19 & 11 & 0.654 & 0.710 & 0.549 & 49.5 & 68.5 & 1.23 \\
Transformer (B0) & 0 & 14 & 6 & 0.518 & 0.561 & 0.393 & 28.8 & 55.4 & 3.35 \\
Transformer (B0) & 1 & 17 & 9 & 0.512 & 0.556 & 0.388 & 24.7 & 57.9 & 8.00 \\
Transformer (B0) & 2 & 15 & 7 & 0.513 & 0.598 & 0.403 & 27.2 & 49.0 & 4.47 \\
Transformer (hybrid) & 0 & 18 & 10 & 0.529 & 0.600 & 0.429 & 30.0 & 58.1 & 3.28 \\
Transformer (hybrid) & 1 & 19 & 11 & 0.533 & 0.636 & 0.425 & 33.6 & 57.2 & 3.49 \\
Transformer (hybrid) & 2 & 17 & 9 & 0.537 & 0.595 & 0.420 & 29.3 & 50.1 & 3.13 \\
\bottomrule\end{tabular}

\par\smallskip\begin{minipage}{\textwidth}\footnotesize Epochs are one-based. Stop is the last completed epoch; Select is the first epoch attaining the maximum validation score. State macro-F1 (test) and reason AP use the 0--1 scale; segmental F1@50 and edit use 0--100. Minutes sum the recorded training-plus-validation epoch durations and exclude feature extraction, initialization, and final evaluation. Each row is one trained model; probability ensembles are reported separately.\end{minipage}

\end{table}

\begin{figure}[!htbp]\centering\includegraphics[width=\textwidth]{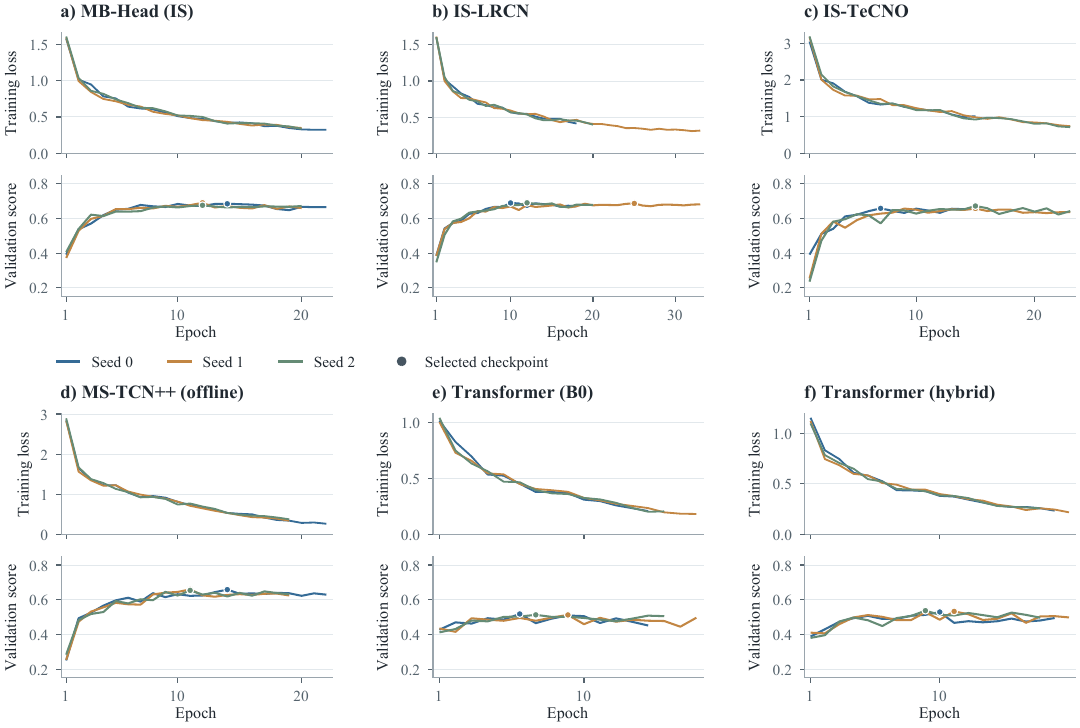}
\caption{\textbf{Extended temporal-model learning trajectories.} Panels show MB-Head with IntervalSup, the additional hybrid supervision controls, offline MS-TCN++, the EfficientNet-B0 Transformer, and the hybrid Transformer. The B0 Transformer uses the 30-epoch/$10^{-3}$ schedule; the other panels use the hybrid 40-epoch/$5\times10^{-4}$ recipe. Dots mark validation-selected checkpoints. Full per-seed test results appear in Table~S11.}
\label{fig:s10}
\end{figure}

\subsection{Self-training with additional unlabelled data}
Self-training adds the same 222 unlabelled withdrawal crops as exploratory pretraining (19.7489~h in total, Section~S3.9) to the 60 physician-labelled training procedures. For each architecture, the teacher averages the probabilities of its three fitted seeds. Students consume one labelled and one pseudo-labelled minibatch per iteration. Each stream uses batch size 32 and 2,000 configured windows per epoch, producing 62 paired minibatch iterations. The labelled branch uses IntervalSup; the unlabelled branch adds soft state cross-entropy, reason binary cross-entropy, and a temporal-variation term of weight 0.1. The pseudo-label confidence weight is the squared maximum teacher state probability, and the unlabelled-loss coefficient is one. AdamW, the peak learning rate, weight decay, and schedule match the hybrid recipe; early-stopping patience is ten. Tables~S9 and S12 distinguish probability ensembles from individual students.

The additional unlabelled data did not produce consistent improvements across the evaluated temporal architectures and endpoints. Under the investigated pseudo-labelling protocol, increasing training-data volume alone was therefore insufficient to establish a uniformly stronger inspection-assessment model.

\begin{table}[!htbp]\centering\footnotesize
\caption{Self-trained students: per-seed fitting and held-out results.}
\label{tab:s20}
\begin{tabular}{@{}lrr rrrrrrr@{}}\toprule
Model & Seed & Stop & Select & Val. score $\uparrow$ & State macro-F1 (test) $\uparrow$ & Reason AP $\uparrow$ & Seg. F1 $\uparrow$ & Edit $\uparrow$ & Minutes \\ \midrule
IS-LRCN + self-training & 0 & 37 & 27 & 0.684 & 0.728 & 0.572 & 53.5 & 77.2 & 2.70 \\
IS-LRCN + self-training & 1 & 28 & 18 & 0.694 & 0.714 & 0.581 & 54.3 & 75.3 & 2.06 \\
IS-LRCN + self-training & 2 & 20 & 10 & 0.695 & 0.720 & 0.587 & 54.0 & 74.9 & 1.47 \\
IS-TeCNO + self-training & 0 & 24 & 14 & 0.667 & 0.713 & 0.566 & 52.8 & 68.9 & 1.94 \\
IS-TeCNO + self-training & 1 & 21 & 11 & 0.675 & 0.720 & 0.559 & 54.0 & 71.7 & 1.71 \\
IS-TeCNO + self-training & 2 & 31 & 21 & 0.681 & 0.706 & 0.562 & 50.3 & 68.8 & 2.51 \\
IS-MB + self-training & 0 & 18 & 8 & 0.685 & 0.718 & 0.582 & 52.8 & 74.1 & 3.96 \\
IS-MB + self-training & 1 & 28 & 18 & 0.682 & 0.717 & 0.571 & 56.3 & 75.7 & 6.20 \\
IS-MB + self-training & 2 & 21 & 11 & 0.686 & 0.708 & 0.570 & 54.4 & 71.5 & 4.65 \\
IntervalSup-GRU + self-training & 0 & 24 & 14 & 0.691 & 0.712 & 0.587 & 55.2 & 74.8 & 1.21 \\
IntervalSup-GRU + self-training & 1 & 21 & 11 & 0.688 & 0.719 & 0.595 & 54.8 & 71.9 & 1.06 \\
IntervalSup-GRU + self-training & 2 & 20 & 10 & 0.691 & 0.722 & 0.596 & 54.6 & 75.8 & 1.24 \\
\bottomrule\end{tabular}

\par\smallskip\begin{minipage}{\textwidth}\footnotesize Epochs are one-based. Stop is the last completed epoch; Select is the first epoch attaining the maximum validation score. State macro-F1 (test) and reason AP use the 0--1 scale; segmental F1@50 and edit use 0--100. Minutes sum the recorded training-plus-validation epoch durations and exclude feature extraction, initialization, and final evaluation. Each row is one trained model; probability ensembles are reported separately.\end{minipage}

\end{table}

\begin{figure}[!htbp]\centering\includegraphics[width=\textwidth]{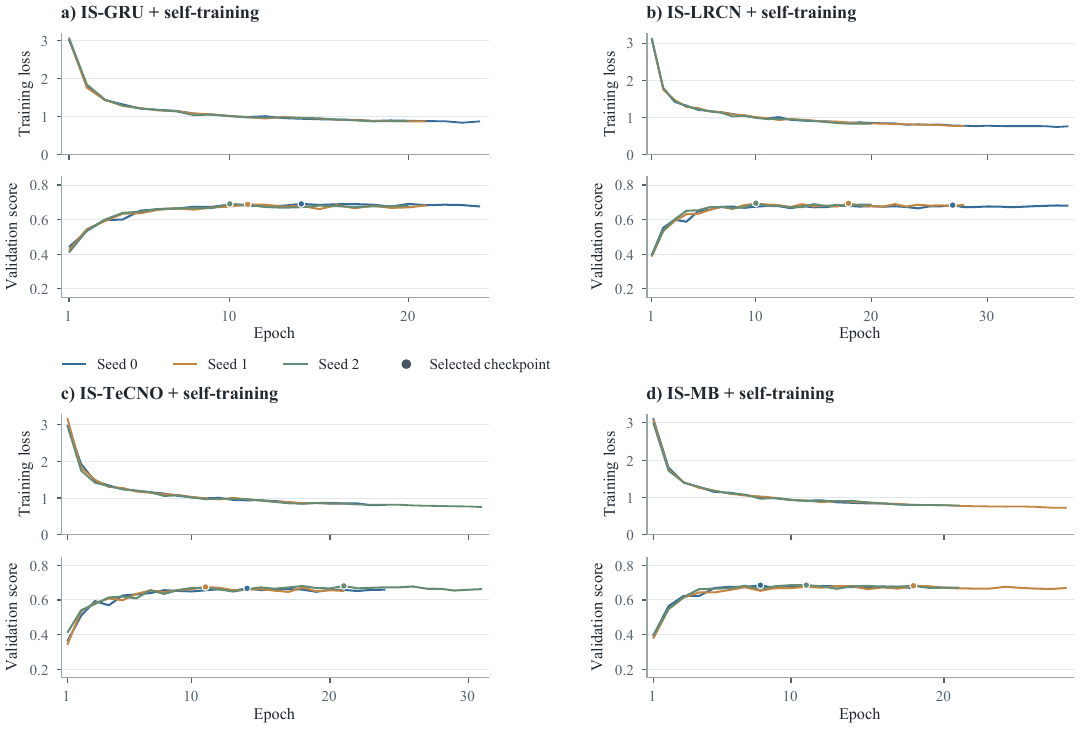}
\caption{\textbf{Self-training learning trajectories.} Four temporal architectures use the same additional unlabelled cohort and paired labelled/pseudo-labelled batches. Training loss includes both branches. Validation and checkpoint selection use the 12 physician-labelled validation procedures. Colors denote seeds; dots identify selected checkpoints.}
\label{fig:s11}
\end{figure}

\subsection{Jointly trained image and clip controls}
The nine end-to-end comparisons in Table~S10 use the saved full-budget runs, each with seed zero. Image backbones and TSM initialize from ImageNet weights; R(2+1)D, Video Swin, MViTv2, TimeSformer, and VideoMAE initialize from their Kinetics-pretrained checkpoints. Inputs use cached 224$\times$224 frames at 5 Hz, model-specific pretrained normalization, and a shared horizontal flip across training frames with probability 0.5. Frames or clips are sampled by procedure length with transition-targeted sampling fraction 0.5. Image and TSM models receive dense supervision on their sampled windows; clip-native models supervise the last frame.

All nine runs use AdamW with peak learning rate $10^{-4}$, weight decay 0.05, a one-cycle schedule with 10\% warm-up, mixed precision, gradient-norm clipping at 5, and patience three. Table~S13 specifies the model-dependent window, batch, budget, observed stopping point, and selected checkpoint. During fitting, validation evaluates every eighth 5-Hz step and holds each probability forward onto the complete label grid. Final image evaluation uses a fresh prediction at every step; final clip evaluation uses every second step. Thus the final image and clip update rates are 5 and 2.5 Hz, respectively, while all metrics are computed on the aligned 5-Hz label grid. Recorded fitting-time validation scores and final validation scores refer to these stated inference strides.

The learning curves show convergence under each pretraining and fitting protocol. The shared-feature contrasts and matched-supervision pairs provide the controlled temporal-head and supervision comparisons. The differences between continuous-video and selected-clip rankings indicate that isolated visual recognition and long-duration temporal consistency represent distinct evaluation objectives. These exploratory comparisons are therefore interpreted within their respective training budgets and update protocols.

\begin{table}[!htbp]\centering\footnotesize
\caption{End-to-end model budgets and checkpoint records (seed zero).}
\label{tab:s21}
\begin{tabular}{@{}lrrrrrrrrrr@{}}\toprule
Model & Window & Batch & Samples & Iter./ep. & Cap & Stop & Select & Val. score $\uparrow$ & State macro-F1 (test) $\uparrow$ & Minutes \\ \midrule
EfficientNet-B0 & 1 & 64 & 8000 & 125 & 20 & 6 & 3 & 0.406 & 0.519 & 2.6 \\
ResNet-50 & 1 & 64 & 8000 & 125 & 20 & 13 & 10 & 0.398 & 0.492 & 6.3 \\
ConvNeXt-T & 1 & 48 & 8000 & 166 & 20 & 6 & 3 & 0.412 & 0.515 & 3.7 \\
TSM-R50 & 8 & 6 & 4000 & 666 & 8 & 8 & 7 & 0.413 & 0.547 & 25.6 \\
R(2+1)D-18 & 16 & 8 & 4000 & 500 & 8 & 8 & 8 & 0.510 & 0.623 & 381.8 \\
Video Swin-T & 16 & 6 & 4000 & 666 & 8 & 4 & 1 & 0.324 & 0.400 & 23.2 \\
MViTv2-S & 16 & 4 & 4000 & 1000 & 8 & 8 & 8 & 0.568 & 0.665 & 69.3 \\
TimeSformer & 8 & 4 & 4000 & 1000 & 8 & 8 & 8 & 0.469 & 0.589 & 64.8 \\
VideoMAE-B & 16 & 4 & 4000 & 1000 & 8 & 8 & 7 & 0.488 & 0.567 & 46.2 \\
\bottomrule\end{tabular}

\par\smallskip\begin{minipage}{\textwidth}\footnotesize Window counts 5-Hz frames. Samples is the configured number of sampled windows per epoch; Iter./ep. applies incomplete-batch dropping. Cap, Stop, and Select are epoch counts. The validation score is measured at stride eight during fitting. Minutes include epoch training and validation; complete test endpoints are in Table~S10.\end{minipage}

\end{table}

\begin{figure}[!htbp]\centering\includegraphics[width=\textwidth,height=.84\textheight,keepaspectratio]{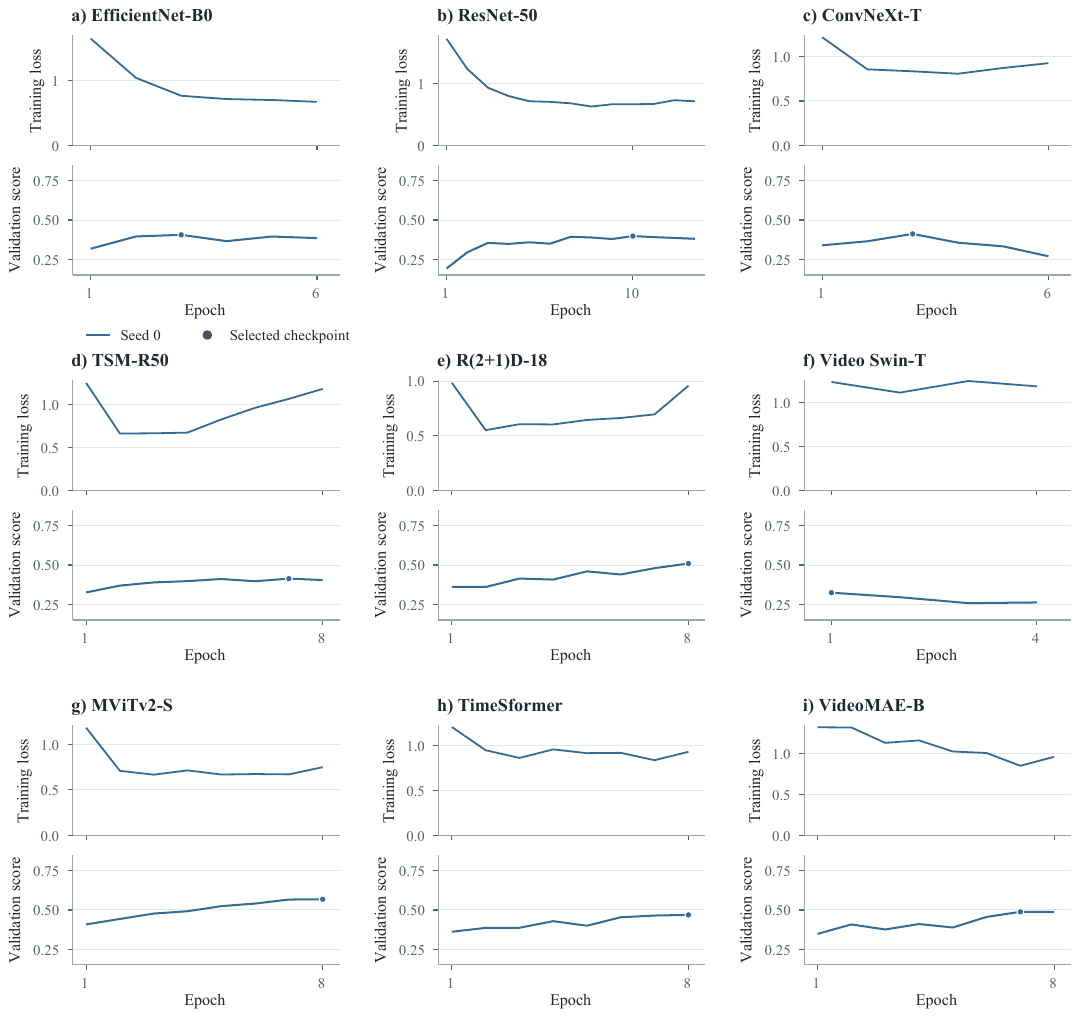}
\caption{\textbf{End-to-end learning trajectories under the recorded budgets.} Each panel pair shows training loss and the fitting-time validation score for one model. All runs use seed zero. Dots mark the selected checkpoints. Validation uses stride eight, with probabilities held forward onto the 5-Hz grid; final test strides were one step for images and two for clips.}
\label{fig:s12}
\end{figure}

\subsection{Encoder screen, ablations, and cross-validation}
The frozen encoder screen trains one Frame model with plain supervision and one MB-Head with IntervalSup for each of nine encoders. Each configuration uses seed zero, batch size 32, 128-step windows, 2,000 configured windows per epoch, a 30-epoch ceiling, peak learning rate $10^{-3}$, weight decay 0.01, and patience eight. The comparison within an encoder includes both the temporal architecture and its stated supervision. Table~S14 supplies the selected epoch and test result for every screened model; Fig.~S8 shows all validation trajectories.

\begin{table}[!htbp]\centering\footnotesize
\caption{Training and results for every frozen encoder-screen configuration.}
\label{tab:s22}
\begin{tabular}{@{}llrrrrrrr@{}}\toprule
Encoder & Head & Dim. & Stop & Select & Val. score $\uparrow$ & State macro-F1 (test) $\uparrow$ & Reason AP $\uparrow$ & Minutes \\ \midrule
ResNet-18 & Frame & 512 & 22 & 14 & 0.481 & 0.576 & 0.378 & 0.26 \\
ResNet-18 & MB-Head (IS) & 512 & 19 & 11 & 0.637 & 0.692 & 0.530 & 1.93 \\
ResNet-50 & Frame & 2048 & 20 & 12 & 0.497 & 0.583 & 0.383 & 0.82 \\
ResNet-50 & MB-Head (IS) & 2048 & 19 & 11 & 0.676 & 0.694 & 0.541 & 2.46 \\
EfficientNet-B0 & Frame & 1280 & 19 & 11 & 0.507 & 0.587 & 0.385 & 0.33 \\
EfficientNet-B0 & MB-Head (IS) & 1280 & 22 & 14 & 0.674 & 0.711 & 0.553 & 1.70 \\
MobileNetV3-L & Frame & 1280 & 18 & 10 & 0.501 & 0.580 & 0.391 & 0.31 \\
MobileNetV3-L & MB-Head (IS) & 1280 & 15 & 7 & 0.661 & 0.680 & 0.558 & 1.14 \\
ConvNeXt-T & Frame & 768 & 19 & 11 & 0.500 & 0.593 & 0.399 & 0.51 \\
ConvNeXt-T & MB-Head (IS) & 768 & 18 & 10 & 0.664 & 0.704 & 0.542 & 2.05 \\
DINO-S/16 & Frame & 384 & 21 & 13 & 0.526 & 0.595 & 0.404 & 0.23 \\
DINO-S/16 & MB-Head (IS) & 384 & 18 & 10 & 0.662 & 0.695 & 0.554 & 1.37 \\
DINOv2-S/14 & Frame & 384 & 21 & 13 & 0.523 & 0.599 & 0.398 & 0.39 \\
DINOv2-S/14 & MB-Head (IS) & 384 & 18 & 10 & 0.673 & 0.713 & 0.541 & 1.82 \\
DINOv2-B/14 & Frame & 768 & 28 & 20 & 0.525 & 0.600 & 0.410 & 0.44 \\
DINOv2-B/14 & MB-Head (IS) & 768 & 21 & 13 & 0.683 & 0.715 & 0.567 & 2.14 \\
CLIP-B/16 & Frame & 768 & 30 & 29 & 0.497 & 0.592 & 0.397 & 6.52 \\
CLIP-B/16 & MB-Head (IS) & 768 & 22 & 14 & 0.662 & 0.689 & 0.522 & 2.59 \\
\bottomrule\end{tabular}

\end{table}

\begin{figure}[!htbp]\centering\includegraphics[width=\textwidth,height=.86\textheight,keepaspectratio]{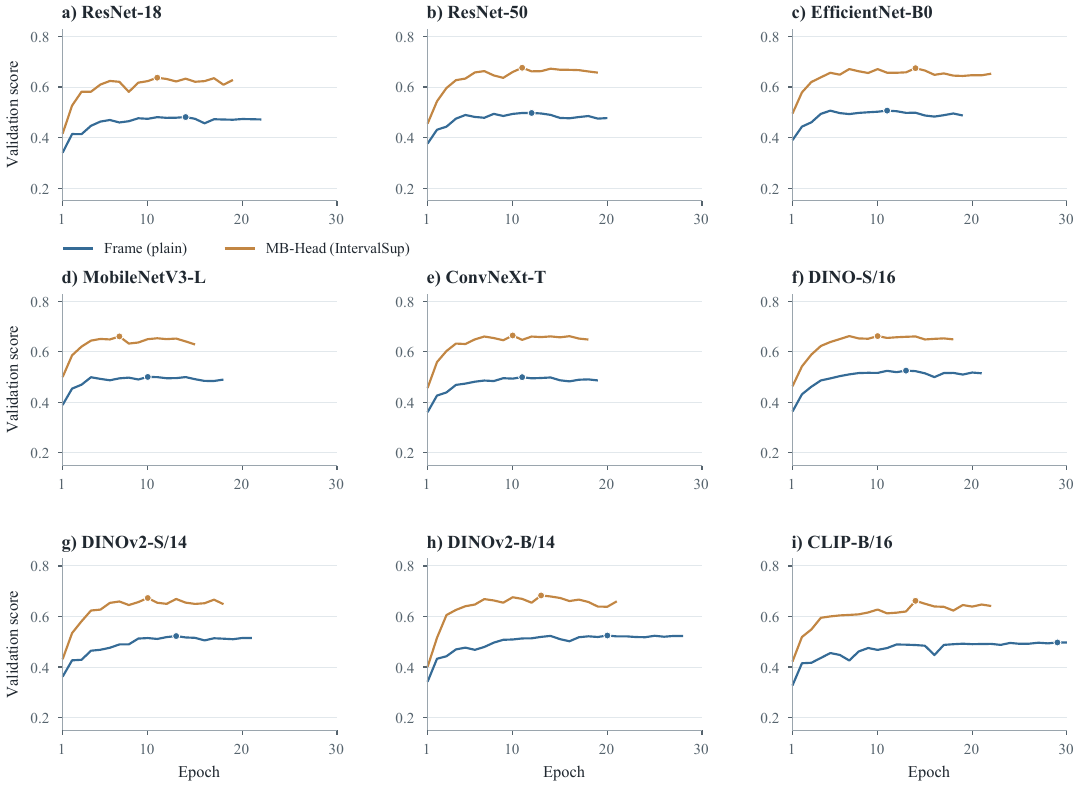}
\caption{\textbf{Encoder-screen validation trajectories.} Each encoder has a Frame/plain curve and an MB-Head/IntervalSup curve. These single-seed runs use the same screen budget. Dots identify the selected epochs. The screen contrasts the complete head-and-supervision configurations at each frozen representation.}
\label{fig:s13}
\end{figure}

\subsection{Five-fold patient-level cross-validation}

Five folds covered all 96 development procedures. This experiment used frozen EfficientNet-B0 features and one seed per fold, providing a split-sensitivity test for temporal context. Frame achieved State macro-F1 $0.585\pm0.020$, segmental F1@50 $30.27\pm4.57$, edit $37.10\pm4.47$, and reason mAP $0.406\pm0.026$. MB-Head achieved $0.698\pm0.024$, $52.65\pm1.65$, $71.95\pm3.32$, and $0.583\pm0.028$. TeCNO achieved $0.683\pm0.011$, $47.04\pm1.49$, $66.74\pm2.46$, and $0.539\pm0.038$ \citep{czempiel2020tecno}.

Five-fold cross-validation uses EfficientNet-B0 features and one seed per fold for Frame, TeCNO, and MB-Head. The five test folds cover all 96 development procedures. The next fold supplies validation, and the other three supply training. The 30-epoch, $10^{-3}$, batch-32 recipe is shared within this experiment. Table~S15 reports each fold separately, so variation in split composition and checkpoint selection remains visible.

The five-fold experiment evaluates split sensitivity for the specified EfficientNet-B0-based temporal configurations. It does not constitute cross-validation of the complete IntervalSup-PB framework.

\begin{table}[!htbp]\centering\footnotesize
\caption{Patient-disjoint cross-validation: every model and fold.}
\label{tab:s25}
\begin{tabular}{@{}lr l rrrrrrr@{}}\toprule
Model & Fold & Train/val/test & Stop & Select & Val. score $\uparrow$ & State macro-F1 (test) $\uparrow$ & Reason AP $\uparrow$ & Seg. F1 $\uparrow$ & Edit $\uparrow$ \\ \midrule
Frame & 1 & 57/19/20 & 17 & 9 & 0.473 & 0.575 & 0.443 & 30.0 & 35.4 \\
Frame & 2 & 58/19/19 & 21 & 13 & 0.480 & 0.583 & 0.383 & 26.7 & 34.3 \\
Frame & 3 & 58/19/19 & 17 & 9 & 0.494 & 0.601 & 0.381 & 30.9 & 38.2 \\
Frame & 4 & 58/19/19 & 15 & 7 & 0.509 & 0.556 & 0.415 & 26.2 & 33.2 \\
Frame & 5 & 57/20/19 & 16 & 8 & 0.521 & 0.607 & 0.409 & 37.6 & 44.4 \\
TeCNO & 1 & 57/19/20 & 15 & 7 & 0.590 & 0.673 & 0.564 & 48.7 & 65.4 \\
TeCNO & 2 & 58/19/19 & 17 & 9 & 0.591 & 0.684 & 0.489 & 44.7 & 63.8 \\
TeCNO & 3 & 58/19/19 & 17 & 9 & 0.618 & 0.682 & 0.509 & 46.8 & 66.4 \\
TeCNO & 4 & 58/19/19 & 16 & 8 & 0.628 & 0.675 & 0.562 & 47.4 & 70.2 \\
TeCNO & 5 & 57/20/19 & 20 & 12 & 0.631 & 0.701 & 0.573 & 47.6 & 68.0 \\
MB-Head (IS) & 1 & 57/19/20 & 15 & 7 & 0.623 & 0.677 & 0.615 & 52.8 & 70.0 \\
MB-Head (IS) & 2 & 58/19/19 & 16 & 8 & 0.625 & 0.694 & 0.562 & 52.0 & 71.9 \\
MB-Head (IS) & 3 & 58/19/19 & 14 & 6 & 0.653 & 0.697 & 0.551 & 51.6 & 70.0 \\
MB-Head (IS) & 4 & 58/19/19 & 13 & 5 & 0.661 & 0.683 & 0.579 & 51.4 & 70.1 \\
MB-Head (IS) & 5 & 57/20/19 & 20 & 12 & 0.655 & 0.739 & 0.609 & 55.4 & 77.7 \\
\bottomrule\end{tabular}

\end{table}

\begin{figure}[!htbp]\centering\includegraphics[width=\textwidth]{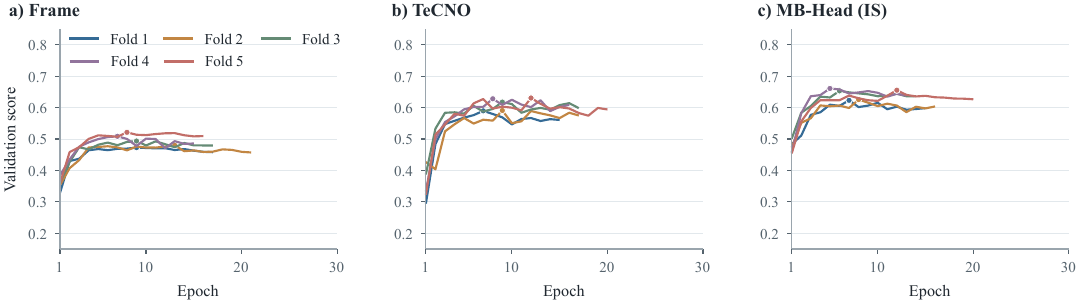}
\caption{\textbf{Cross-validation learning trajectories.} Curves represent the five patient-level folds, each trained with seed zero. Dots mark the checkpoint selected by the validation fold. The three models share EfficientNet-B0 features and the same fitting recipe. Fold-specific results and sample counts appear in Table~S15.}
\label{fig:s15}
\end{figure}

\FloatBarrier
\section{Supervision and Decoder Ablation Studies}

\subsection{Matched IntervalSup effects}

The main-text matched supervision table and Table~S16 report the matched supervision comparison with ECE. Segmental F1@50, edit, and reason mAP increase across all four fixed backbones. ECE decreases for GRU, TeCNO, and MB-Head and increases for LRCN. The four comparisons use the same held-out procedures. The matched experiments isolate the effect of the IntervalSup supervision package within each temporal architecture. Improvements in mean-seed scores should be distinguished from statistically supported patient-paired improvements in the corresponding probability ensembles.

\begin{table}[!htbp]
\centering
\caption{Matched plain-versus-IntervalSup comparison. Values are means of three seed-specific patient-macro metrics; parenthetical values are IntervalSup-minus-plain percentage-point changes.}
\label{tab:s7}
\scriptsize
\begin{tabular}{@{}llrrrrr@{}}
\toprule
Trunk & Supervision & State macro-F1 & SegF1@50 & Edit & Reason mAP & ECE \\
\midrule
GRU \citep{cho2014learning} & Plain & 0.712 & 53.0 & 74.6 & 0.562 & 0.077 \\
 & IntervalSup & 0.722 (+1.0) & 56.8 (+3.8) & 76.2 (+1.6) & 0.583 (+2.1) & 0.068 \\
LRCN \citep{donahue2015long} & Plain & 0.708 & 52.8 & 72.5 & 0.561 & 0.074 \\
 & IntervalSup & 0.718 (+1.0) & 53.6 (+0.8) & 73.3 (+0.9) & 0.574 (+1.3) & 0.078 \\
TeCNO \citep{czempiel2020tecno} & Plain & 0.705 & 49.5 & 68.1 & 0.534 & 0.095 \\
 & IntervalSup & 0.702 ($-0.3$) & 50.2 (+0.8) & 69.3 (+1.2) & 0.545 (+1.0) & 0.081 \\
MB-Head & Plain & 0.706 & 53.0 & 72.9 & 0.558 & 0.105 \\
 & IntervalSup & 0.712 (+0.6) & 54.1 (+1.1) & 74.7 (+1.7) & 0.568 (+1.0) & 0.074 \\
\bottomrule
\end{tabular}
\end{table}

\subsection{Component and supervision ablations}

The component study used the multi-branch MB-Head with EfficientNet-B0 features unless another trunk or ``hybrid'' is stated. It examined both temporal architecture and the terms of the reliability-weighted objective (Table~S17). Removing boundary confidence, reason observability weighting, interior TV, or implicit V asymmetry changed different portions of the evaluation profile, showing endpoint-dependent trade-offs; removing a component sometimes improved an endpoint. These component results describe the B0 plus MB-Head configuration. The hybrid-GRU component study is reported in this section and in main Table~7. The plain-supervision control used hard implicit V targets, unit implicit V weight, full reason-negative weight, unit boundary weight, and a zero interior-TV coefficient. Class weights and transition-conditioned sampling were retained. Disabling reason observability weighting also removes reason-boundary weighting in this implementation.

\begin{table}[!htbp]
\centering
\caption{Architecture and supervision component experiments. Component rows use EfficientNet-B0 plus MB-Head; other feature/head combinations are named explicitly. Values summarize three seeds unless a tuning configuration was run once.}
\label{tab:s8}
\footnotesize
\begin{tabular}{@{}lrrrrrr@{}}
\toprule
Configuration & State macro-F1 $\uparrow$ & Reason mAP $\uparrow$ & SegF1@50 $\uparrow$ & Edit $\uparrow$ & Seg./min & ECE $\downarrow$ \\
\midrule
IS-LRCN, EfficientNet-B0 \citep{donahue2015long} & 0.717 & 0.555 & 53.0 & 72.0 & 4.085 & 0.082 \\
IS-MS-TCN++, EfficientNet-B0 \citep{li2020ms} & 0.693 & 0.548 & 51.0 & 74.0 & 3.458 & 0.091 \\
IS-Transformer, EfficientNet-B0 \citep{vaswani2017attention} & 0.575 & 0.404 & 28.8 & 53.6 & 5.132 & 0.088 \\
IS-Frame, EfficientNet-B0 & 0.594 & 0.396 & 31.4 & 35.8 & 9.962 & 0.083 \\
MB-Head full, EfficientNet-B0 & 0.700 & 0.556 & 51.8 & 75.4 & 3.479 & 0.082 \\
MB: convolution disabled & 0.697 & 0.559 & 53.2 & 74.4 & 3.782 & 0.089 \\
MB: GRU disabled & 0.690 & 0.541 & 50.5 & 69.2 & 4.433 & 0.090 \\
MB: exponential memory disabled & 0.702 & 0.555 & 52.5 & 73.9 & 3.677 & 0.084 \\
MB: independent state/reason heads & 0.704 & 0.557 & 52.0 & 74.8 & 3.513 & 0.081 \\
MB offline variant & 0.698 & 0.557 & 53.6 & 75.2 & 3.367 & 0.081 \\
\midrule
IntervalSup: unit boundary weight & 0.693 & 0.550 & 51.2 & 73.3 & 3.724 & 0.076 \\
IntervalSup: unit class weights & 0.695 & 0.550 & 51.8 & 72.6 & 3.468 & 0.081 \\
IntervalSup: uniform reason weights & 0.697 & 0.540 & 51.4 & 74.1 & 3.747 & 0.093 \\
IntervalSup: uniform window sampling & 0.700 & 0.552 & 51.4 & 74.2 & 3.671 & 0.093 \\
IntervalSup: TV coefficient 0 & 0.689 & 0.554 & 51.3 & 72.8 & 3.922 & 0.085 \\
IntervalSup: hard implicit V target, weight 1 & 0.699 & 0.552 & 52.6 & 72.8 & 3.314 & 0.102 \\
Plain supervision & 0.701 & 0.537 & 52.5 & 70.5 & 4.047 & 0.081 \\
IntervalSup-GRU, hybrid features & 0.722 & 0.583 & 56.8 & 76.2 & 3.679 & 0.068 \\
IntervalSup-GRU, EfficientNet-B0 & 0.688 & 0.554 & 51.5 & 76.0 & 3.402 & 0.093 \\
\bottomrule
\end{tabular}
\end{table}

Masked temporal feature modelling, explicit event-timing losses, and their combination produced State macro-F1 0.714, 0.709, and 0.704, compared with 0.722 for IntervalSup-GRU; segmental F1@50 values were 55.2, 55.2, and 56.0, compared with 56.8. Self-training changed the primary ensemble from State macro-F1 0.728, segmental F1 58.1, edit 76.7, and reason mAP 0.594 to 0.721, 55.0, 74.4, and 0.600. This profile favored the simpler primary objective and physician-labelled data.

\subsection{Feature-matched component runs}

The EfficientNet-B0 component and supervision studies share the 30-epoch recipe above and seeds 0, 1, and 2. The uniform-window-sampling ablation sets the transition-targeted fraction to zero. Each remaining component change follows its saved model or supervision arguments. Table~S18 records stopping and selected epochs. Table~S19 separates trunk comparisons on EfficientNet-B0 features from auxiliary objectives on the hybrid representation. The exponential moving average (EMA) branches form the exponential memory. Standard deviations describe seed variability; they are separate from patient-bootstrap uncertainty.

\begin{table}[!htbp]\centering\footnotesize
\caption{EfficientNet-B0 plus MB-Head component and supervision results.}
\label{tab:s23}
\begin{tabular}{@{}l ll r l rrr@{}}\toprule
Configuration & Stop (0/1/2) & Select (0/1/2) & Val. & State macro-F1 (test), mean $\pm$ SD & Reason AP $\uparrow$ & Seg. F1 $\uparrow$ & Edit $\uparrow$ \\ \midrule
MB-Head full & 22/17/20 & 14/9/12 & 0.666 & 0.700 $\pm$ 0.011 & 0.556 & 51.8 & 75.4 \\
Convolution disabled & 15/18/20 & 7/10/12 & 0.677 & 0.697 $\pm$ 0.008 & 0.559 & 53.2 & 74.4 \\
GRU disabled & 22/19/20 & 14/11/12 & 0.666 & 0.690 $\pm$ 0.009 & 0.541 & 50.5 & 69.2 \\
EMA disabled & 15/19/19 & 7/11/11 & 0.664 & 0.702 $\pm$ 0.015 & 0.555 & 52.5 & 73.9 \\
Independent heads & 18/19/19 & 10/11/11 & 0.667 & 0.704 $\pm$ 0.013 & 0.557 & 52.0 & 74.8 \\
Offline convolution & 15/17/28 & 7/9/20 & 0.673 & 0.698 $\pm$ 0.004 & 0.557 & 53.6 & 75.2 \\
Unit boundary weights & 19/17/19 & 11/9/11 & 0.672 & 0.693 $\pm$ 0.023 & 0.550 & 51.2 & 73.3 \\
Unit class weights & 19/15/21 & 11/7/13 & 0.669 & 0.695 $\pm$ 0.007 & 0.550 & 51.8 & 72.6 \\
Uniform reason weights & 22/21/20 & 14/13/12 & 0.660 & 0.697 $\pm$ 0.008 & 0.540 & 51.4 & 74.1 \\
Uniform window sampling & 27/22/19 & 19/14/11 & 0.667 & 0.700 $\pm$ 0.003 & 0.552 & 51.4 & 74.2 \\
TV coefficient 0 & 15/17/21 & 7/9/13 & 0.668 & 0.689 $\pm$ 0.012 & 0.554 & 51.3 & 72.8 \\
Hard implicit V, weight 1 & 18/19/20 & 10/11/12 & 0.665 & 0.699 $\pm$ 0.010 & 0.552 & 52.6 & 72.8 \\
Plain supervision & 13/22/14 & 5/14/6 & 0.655 & 0.701 $\pm$ 0.011 & 0.537 & 52.5 & 70.5 \\
\bottomrule\end{tabular}

\par\smallskip\begin{minipage}{\textwidth}\footnotesize Stop and Select list one-based epoch counts in seed order 0/1/2. Val. is the mean selected validation score. Test results average seed-specific patient-macro estimates. The full per-seed metrics and elapsed epoch time are supplied in the run map.\end{minipage}

\end{table}

\begin{table}[!htbp]\centering\footnotesize
\caption{IntervalSup temporal models and auxiliary objectives by visual representation.}
\label{tab:s24}
\renewcommand{\arraystretch}{1.13}
\begin{tabular*}{\linewidth}{@{\extracolsep{\fill}}lrrrr@{}}\toprule
Configuration & State macro-F1 $\uparrow$ & Reason mAP $\uparrow$ & SegF1@50 $\uparrow$ & Edit $\uparrow$ \\ \midrule
\multicolumn{5}{@{}l}{\textbf{A. EfficientNet-B0 features}}\\
IS-Frame & 0.594 & 0.396 & 31.4 & 35.8 \\
IS-LRCN & 0.717 & 0.555 & 53.0 & 72.0 \\
IS-MS-TCN++ & 0.693 & 0.548 & 51.0 & 74.0 \\
IS-Transformer & 0.575 & 0.404 & 28.8 & 53.6 \\
IntervalSup-GRU & 0.688 & 0.554 & 51.5 & 76.0 \\ \midrule
\multicolumn{5}{@{}l}{\textbf{B. Hybrid features}}\\
+ MTFM & 0.714 & 0.572 & 55.2 & 74.7 \\
+ Timing & 0.709 & 0.572 & 55.2 & 72.7 \\
+ Both & 0.704 & 0.581 & 56.0 & 74.4 \\
\textbf{IntervalSup-GRU} & \textbf{0.722} & \textbf{0.583} & \textbf{56.8} & \textbf{76.2} \\
\bottomrule\end{tabular*}
\par\smallskip\begin{minipage}{\linewidth}\footnotesize
Values average three independently evaluated seeds. IS denotes IntervalSup. Panel B combines EfficientNet-B0 and DINOv2-S/14 features. Each plus sign adds masked temporal feature modelling (MTFM), timing supervision or both to the hybrid IntervalSup-GRU in the last row. Compare auxiliary objectives within panel B.
\end{minipage}
\end{table}

\begin{figure}[!htbp]\centering\includegraphics[width=\textwidth,height=.83\textheight,keepaspectratio]{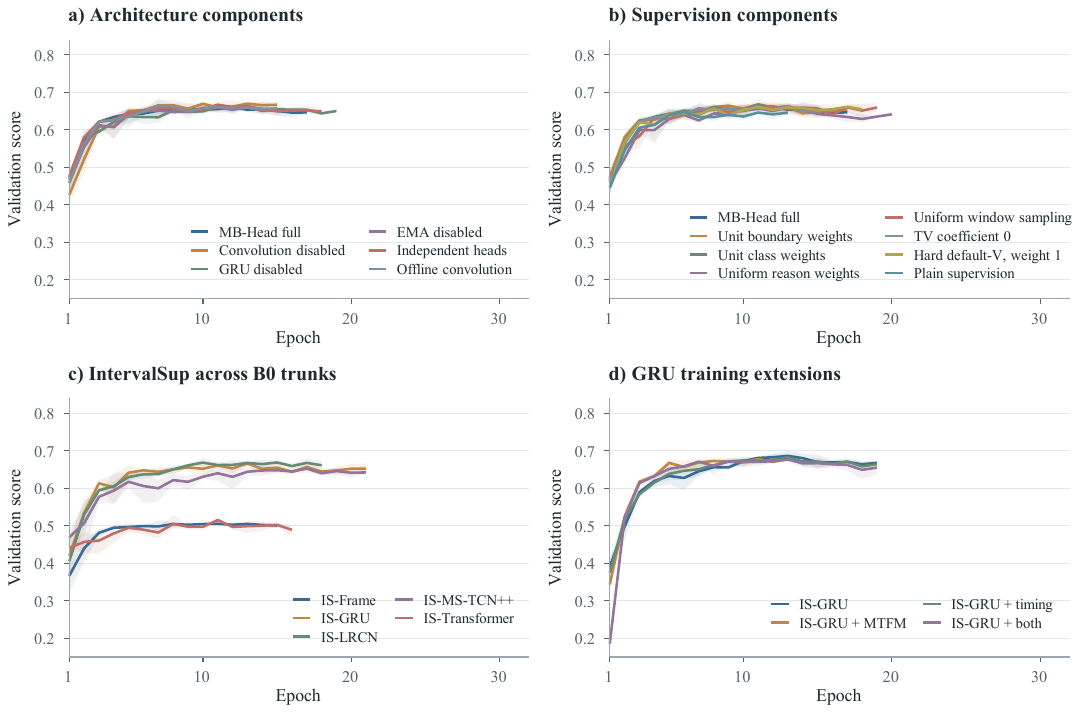}
\caption{\textbf{Validation trajectories across component studies.} (a) MB-Head architecture components. (b) Supervision terms on MB-Head. (c) IntervalSup across EfficientNet-B0 trunks. (d) Additional objectives on the hybrid GRU. Lines show the three-seed mean and shaded bands the full seed range. Each mean curve includes only epochs observed for all three seeds, avoiding changes in seed composition along a curve. Table~S19 groups test scores by representation. MTFM includes additional unlabelled pretraining, as documented below.}
\label{fig:s14}
\end{figure}

\subsection{Controlled component protocol}
The controlled component study uses the primary 1,664-dimensional EfficientNet-B0 plus DINOv2 representation, input dropout 0.2, a 256-dimensional projection, a two-layer causal GRU of width 256, and separate state/reason heads. The image encoders remain frozen. All eight conditions share the existing 60/12/24 patient split, 128-step training windows, 2,000 configured windows per epoch, batch size 32, peak learning rate $5\times10^{-4}$, AdamW weight decay 0.01, the one-cycle schedule, a 40-epoch ceiling, and patience eight. Each condition uses seeds 0, 1, and 2. Validation selection remains the first strict maximum of the equally weighted State macro-F1 and reason mAP. Class weights $(1,2,1.5)$, transition sampling probability 0.5, and the two-sample test decoder remain fixed.

Table~S20 defines each intervention. Endpoint reliability is isolated by setting the minimum boundary weight to one while retaining $\tau=1$ s for interior consistency. Reason observability is isolated by setting the outside-interval reason weight to one while keeping reason endpoint weighting active. The implicit V weight and target interventions are evaluated separately and jointly. Every condition uses the same three training seeds.

\begin{table}[!htbp]\centering\footnotesize
\caption{Prespecified interventions in the primary hybrid-GRU component study.}
\label{tab:s26}
\begin{tabular}{@{}p{4.1cm}p{5.1cm}p{6.4cm}@{}}\toprule
Condition & Changed setting & Other relevant settings \\ \midrule
Full IntervalSup & Original objective & $\tau=1$ s; $w_{\min}=0.2$; implicit V weight 0.5 and target $(0.90,0.05,0.05)$; outside reason weight 0.1; TV coefficient 0.1 \\
Unit endpoint weights & $w_{\min}=1$ & $\tau=1$ s and the TV eligibility band retained \\
Implicit V weight 1 & Implicit V weight 1 & Soft target retained \\
Hard implicit V target & Target $(1,0,0)$ & Implicit V weight 0.5 retained \\
Hard implicit V, weight 1 & Target $(1,0,0)$ and implicit V weight 1 & Remaining reliability mechanisms retained \\
Uniform reason observability & Inside and outside reason weights both 1 & Reason endpoint weighting retained \\
Interior-consistency coefficient 0 & TV coefficient 0 & State and reason supervision retained \\
Plain supervision & Unit endpoint/implicit V/reason weights; hard implicit V target; TV coefficient 0 & Class weights, sampler, architecture and optimizer retained \\
\bottomrule\end{tabular}\end{table}

\subsection{Complete runs and component contrasts}
The study comprises 24 runs and 512 training epochs on the RTX 3060. Table~S21 gives every selected checkpoint and test result. Figure~S11 shows every observed training trajectory, including its actual stopping point. The main-text component table reports mean and sample SD across the same three seeds. 

\begin{table}[!htbp]\centering\footnotesize\renewcommand{\arraystretch}{1.00}
\caption{All primary hybrid-GRU component runs. Stop and Select are one-based epoch counts.}
\label{tab:s27}
\begin{tabular}{@{}lrrrrrrrrr@{}}\toprule
Condition & Seed & Stop & Select & Val. & State macro-F1 $\uparrow$ & SegF1 $\uparrow$ & Edit $\uparrow$ & Reason AP $\uparrow$ & Min. \\ \midrule
Full IntervalSup & 0 & 21 & 13 & 0.700 & 0.714 & 56.8 & 77.8 & 0.584 & 0.54 \\
Full IntervalSup & 1 & 19 & 11 & 0.685 & 0.722 & 56.8 & 74.3 & 0.583 & 0.49 \\
Full IntervalSup & 2 & 20 & 12 & 0.682 & 0.729 & 56.8 & 76.7 & 0.581 & 0.51 \\
Unit endpoint weights & 0 & 22 & 14 & 0.694 & 0.711 & 54.4 & 68.7 & 0.578 & 0.55 \\
Unit endpoint weights & 1 & 21 & 13 & 0.683 & 0.713 & 55.6 & 77.7 & 0.588 & 0.54 \\
Unit endpoint weights & 2 & 20 & 12 & 0.700 & 0.710 & 52.6 & 66.7 & 0.584 & 0.52 \\
Implicit V weight 1 & 0 & 22 & 14 & 0.699 & 0.710 & 55.9 & 76.6 & 0.588 & 0.56 \\
Implicit V weight 1 & 1 & 19 & 11 & 0.685 & 0.725 & 55.4 & 74.8 & 0.590 & 0.49 \\
Implicit V weight 1 & 2 & 23 & 15 & 0.680 & 0.703 & 51.2 & 70.0 & 0.572 & 0.60 \\
Hard implicit V target & 0 & 21 & 13 & 0.685 & 0.716 & 55.4 & 76.5 & 0.577 & 0.54 \\
Hard implicit V target & 1 & 21 & 13 & 0.687 & 0.720 & 54.6 & 75.1 & 0.584 & 0.54 \\
Hard implicit V target & 2 & 20 & 12 & 0.687 & 0.727 & 54.1 & 76.1 & 0.563 & 0.52 \\
Hard implicit V, weight 1 & 0 & 18 & 10 & 0.686 & 0.718 & 54.5 & 76.7 & 0.571 & 0.46 \\
Hard implicit V, weight 1 & 1 & 21 & 13 & 0.687 & 0.712 & 52.7 & 72.6 & 0.590 & 0.54 \\
Hard implicit V, weight 1 & 2 & 27 & 19 & 0.684 & 0.689 & 48.7 & 71.4 & 0.569 & 0.71 \\
Uniform reason observability & 0 & 26 & 18 & 0.673 & 0.718 & 56.7 & 76.7 & 0.552 & 0.67 \\
Uniform reason observability & 1 & 29 & 21 & 0.666 & 0.696 & 53.1 & 74.5 & 0.549 & 0.75 \\
Uniform reason observability & 2 & 18 & 10 & 0.647 & 0.708 & 52.1 & 75.9 & 0.516 & 0.48 \\
Interior-consistency coefficient 0 & 0 & 21 & 13 & 0.704 & 0.713 & 56.3 & 77.6 & 0.585 & 0.54 \\
Interior-consistency coefficient 0 & 1 & 19 & 11 & 0.684 & 0.719 & 57.1 & 73.7 & 0.582 & 0.49 \\
Interior-consistency coefficient 0 & 2 & 20 & 12 & 0.684 & 0.729 & 56.3 & 76.2 & 0.579 & 0.52 \\
Plain supervision & 0 & 22 & 14 & 0.690 & 0.708 & 51.5 & 70.7 & 0.565 & 0.56 \\
Plain supervision & 1 & 19 & 11 & 0.659 & 0.718 & 54.6 & 77.2 & 0.569 & 0.48 \\
Plain supervision & 2 & 23 & 15 & 0.669 & 0.709 & 52.8 & 75.9 & 0.551 & 0.59 \\
\bottomrule\end{tabular}
\par\smallskip\begin{minipage}{\textwidth}\footnotesize Val. is the equally weighted validation State macro-F1 and reason mAP. State macro-F1 and reason AP use 0--1; segmental F1@50 and edit use 0--100. Minutes sum recorded training-plus-validation epoch durations and exclude initialization, frozen-feature extraction and final test inference.\end{minipage}
\end{table}

\begin{figure}[!htbp]\centering\includegraphics[width=\textwidth,height=.84\textheight,keepaspectratio]{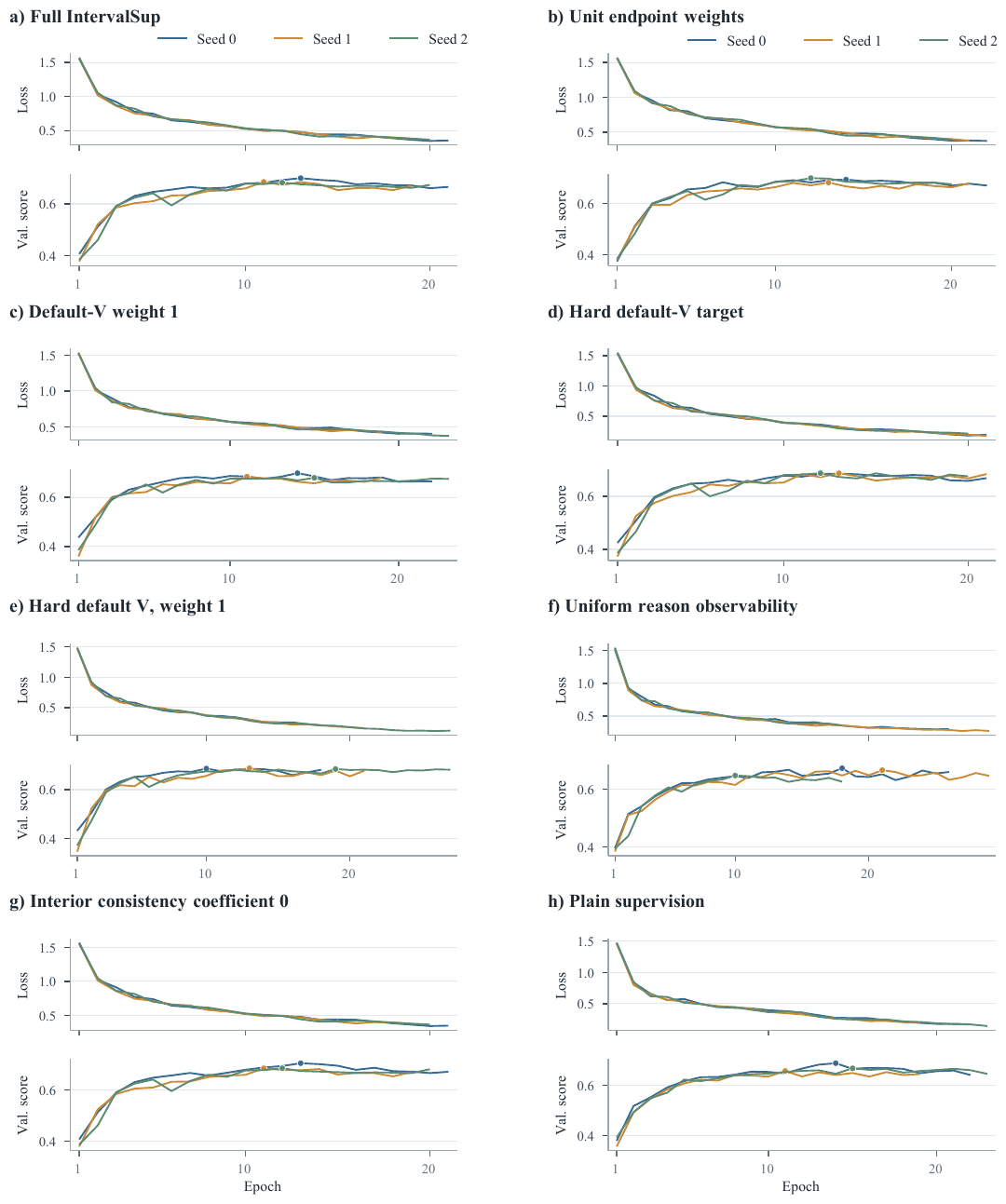}
\caption{\textbf{Learning trajectories for the primary-architecture component study.} Eight conditions use the same hybrid-feature GRU and seeds 0--2. Each condition has a training-loss panel and a validation-selection panel. Dots identify the selected checkpoints. Trajectories end at their observed stopping epochs. Loss scales reflect the altered objectives. All 24 runs, including full and plain controls, are shown.}
\label{fig:s20}
\end{figure}

Table~S22 uses a paired patient analysis for component contrasts. For each condition, per-patient endpoints are first averaged over the three matched trained seeds. Full-minus-variant differences are then resampled with 10,000 paired draws of the 24 patients, preserving the pairing and within-procedure dependence. These secondary descriptive intervals condition on the trained seed set and use unadjusted 95\% coverage for each contrast. They describe the mean-seed estimand. Main Fig.~4a reports the system-level contrasts from frozen probability ensembles.

\begin{table}[!htbp]\centering\footnotesize\renewcommand{\arraystretch}{1.00}
\caption{Full IntervalSup minus each primary-GRU intervention: percentage-point differences with descriptive paired patient-bootstrap 95\% confidence intervals.}
\label{tab:s28}
\begin{tabular}{@{}p{4.0cm}rrrr@{}}\toprule
Intervention & State macro-F1 & SegF1@50 & Edit & Reason mAP \\ \midrule
Unit endpoint weights & $+1.04$ (0.19, 1.92) & $+2.57$ (0.66, 4.74) & $+5.22$ (3.08, 7.22) & $-0.09$ (-0.97, 0.76) \\
Implicit V weight 1 & $+0.91$ (0.11, 1.70) & $+2.61$ (0.10, 5.38) & $+2.43$ (-1.11, 6.17) & $-0.06$ (-1.11, 0.97) \\
Hard implicit V target & $+0.07$ (-0.84, 0.76) & $+2.09$ (0.61, 3.62) & $+0.36$ (-2.01, 2.63) & $+0.82$ (-0.18, 1.83) \\
Hard implicit V, weight 1 & $+1.53$ (0.59, 2.49) & $+4.82$ (2.10, 7.69) & $+2.65$ (-0.47, 5.87) & $+0.60$ (-0.55, 1.80) \\
Uniform reason observability & $+1.42$ (0.37, 2.52) & $+2.81$ (0.72, 4.96) & $+0.52$ (-1.98, 3.00) & $+4.37$ (2.24, 6.49) \\
Interior-consistency coefficient 0 & $+0.14$ (-0.07, 0.37) & $+0.22$ (-0.64, 1.01) & $+0.42$ (-0.19, 1.07) & $+0.08$ (-0.12, 0.26) \\
Plain supervision & $+1.00$ (0.06, 1.77) & $+3.79$ (1.77, 5.82) & $+1.64$ (-1.08, 4.07) & $+2.11$ (0.43, 3.88) \\
\bottomrule\end{tabular}
\par\smallskip\begin{minipage}{\textwidth}\footnotesize Positive differences favour the full objective. Confidence intervals condition on three trained seeds and are descriptive across the component family. Each condition uses three matched seeds.\end{minipage}
\end{table}

The component experiments indicate that the supervision mechanisms contribute differently to temporal segmentation and reason attribution. Implicit-state asymmetry and boundary weighting primarily affect temporal-state learning, whereas asymmetric reason observability has a stronger influence on reason ranking. Interior consistency provides a smaller marginal contribution in the evaluated recurrent architecture. These results motivate the differentiated supervision design.

\subsection{Decoder controls with identical fused predictions}

The decoder ablations isolate temporal refinement by holding the fused state and reason probabilities fixed across all configurations. Table~\ref{tab:full-decoder-ablation} compares persistence decoding, probability-based proposals, prototype-based proposals, appearance-only and temporal-change-only retrieval, feedback, and hard cumulative-time constraints.

The matched comparisons distinguish three questions: whether prototype evidence supports additional transient event recovery, whether feedback affects the acceptance of state revisions, and whether an explicit bound controls cumulative inspection-time deviation. Removing the hard bound increased the observed maximum deviation, while the incremental effects of prototype evidence and feedback were comparatively modest.

No single decoder achieved the best point estimate across every endpoint. The appearance-only configuration achieved the lowest valid-time estimation error, whereas the change-only configuration achieved the highest segmental F1. The final IntervalSup-PB decoder is evaluated as a combined operating point that explicitly constrains cumulative deviation while supporting short-event refinement.

Tables~S26--S28 report the paired uncertainty estimates. None of the 70 decoded-endpoint contrasts remained significant after Holm correction. The deterministic cumulative bound is evaluated separately from statistical comparisons against physician-derived references.

\begin{table}[!htbp]\centering\footnotesize
\setlength{\tabcolsep}{3.2pt}
\caption{Complete decoder ablation on the 24 fixed withdrawals with identical fused probabilities.}
\label{tab:full-decoder-ablation}
\begin{tabular}{@{}lrrrrrrrr@{}}\toprule
Model & SegF1@50 $\uparrow$ & Edit $\uparrow$ & Event prec. $\uparrow$ & Short rec. $\uparrow$ & Joint 1 s $\uparrow$ & FP/min $\downarrow$ & Time MAE (s) $\downarrow$ & Max drift (s) $\downarrow$ \\ \midrule
Fusion + reference decoder & 61.29 & 77.70 & 0.598 & 74/134 & 0.466 & 1.369 & 10.33 & 0.000$^\dagger$ \\
Fusion + two-sample hold & 59.11 & 75.54 & 0.563 & 75/134 & 0.460 & 1.632 & 10.75 & 3.000 \\
Probability proposal & 59.70 & 77.51 & \textbf{0.616} & 76/134 & 0.454 & \textbf{1.296} & 10.79 & 10.000 \\
Probability + bound & 59.81 & 78.31 & 0.611 & 75/134 & 0.454 & 1.332 & 10.37 & \textbf{1.800} \\
Probability (event-rate matched) & 60.58 & \textbf{78.40} & 0.611 & 77/134 & 0.460 & 1.332 & 10.39 & \textbf{1.800} \\
Prototypes, no time constraint & 61.17 & 77.52 & 0.610 & \textbf{79/134} & 0.472 & 1.360 & 10.30 & 3.000 \\
Prototypes without feedback & 60.90 & 77.76 & 0.607 & 78/134 & 0.472 & 1.378 & 10.37 & \textbf{1.800} \\
PB without the hard bound & 61.31 & 77.96 & 0.611 & \textbf{79/134} & \textbf{0.478} & 1.360 & 10.25 & 3.000 \\
Appearance-only prototype & 61.28 & 77.55 & 0.600 & 74/134 & 0.466 & 1.351 & \textbf{10.13} & \textbf{1.800} \\
Change-only prototype & \textbf{61.45} & 76.95 & 0.596 & 78/134 & 0.475 & 1.423 & 10.46 & \textbf{1.800} \\
IntervalSup-PB (Ours) & 61.13 & 77.76 & 0.607 & 78/134 & 0.475 & 1.378 & 10.34 & \textbf{1.800} \\
\bottomrule\end{tabular}
\par\smallskip\begin{minipage}{\textwidth}\footnotesize Short recall is expressed as matched/reference events. All ten comparators and seven paired endpoint contrasts are included in the Holm family. FP/min is the rate of unmatched D/E detections per minute. Max drift is the largest prefix deviation from the duration-aware reference decoder across cases. $^\dagger$The duration-aware reference decoder has zero drift by definition. Bold identifies the best observed score; for drift, comparisons are among the alternative decoders. The 70 paired tests exclude the deterministic drift bound.\end{minipage}
\end{table}

\FloatBarrier
\subsection{Individual experts and context-adaptive fusion}

We evaluated the prediction stage with a common two-sample hold, before the duration-aware reference, prototype refinement and separate evaluation temperature. For each expert omission (Table~\ref{tab:extra23A}), we removed its state and reason inputs, renormalized the mixture over four experts and recomputed probability means, dispersions and lagged differences. We kept the auxiliary visual cues fixed and disabled the dense-branch reason correction when omitting that expert. We refitted only the fusion head from out-of-fold predictions, using the same three seed-specific 48/12 splits within the 60 training procedures and the schedule in Section~S3.3. The clinical validation and test patients were excluded from these fits.

\begingroup
\renewcommand{\thetable}{S23A}
\providecommand{\theHtable}{}
\renewcommand{\theHtable}{extra23A}
\begin{table}[!htbp]\centering\footnotesize
\caption{Contribution of individual prediction experts on the 24 fixed test withdrawals.}
\label{tab:extra23A}
\setlength{\tabcolsep}{3.1pt}\renewcommand{\arraystretch}{1.15}
\begin{tabular*}{\linewidth}{@{\extracolsep{\fill}}lrrrrrr@{}}\toprule
Configuration & State macro-F1 $\uparrow$ & SegF1@50 $\uparrow$ & Reason mAP $\uparrow$ & Short recall $\uparrow$ & ECE $\downarrow$ & MAE (s) $\downarrow$ \\ \midrule
Without plain GRU & \textbf{0.748} & \textbf{59.41} & \textbf{0.623} & 78/134 & 0.059 & \textbf{10.18} \\
Without IntervalSup-GRU & 0.744 & 58.68 & \textbf{0.623} & 74/134 & \textbf{0.050} & 11.27 \\
Without motion expert & \textbf{0.748} & 58.09 & 0.620 & 75/134 & 0.055 & 10.95 \\
Without EndoVLM expert & 0.741 & 57.68 & 0.616 & \textbf{82/134} & 0.065 & 10.98 \\
Without dense short-event expert & 0.745 & 59.09 & 0.617 & 75/134 & 0.064 & 11.44 \\
\midrule \textbf{Full five-expert model} & 0.746 & 59.11 & \textbf{0.623} & 75/134 & 0.059 & 10.75 \\
\bottomrule\end{tabular*}
\par\smallskip\begin{minipage}{\linewidth}\footnotesize
Each row uses the full fusion objective and two-sample persistence. Short recall gives the number of matched short D/E events out of 134. MAE measures inspection-valid time. Bold values mark the best displayed scores, including ties.
\end{minipage}
\end{table}
\addtocounter{table}{-1}
\endgroup

The uniform controls average state probabilities or normalize the geometric mean of state probabilities. Both average reason probabilities. Static fusion learns shared expert weights, class offsets and a temperature. Static fusion and the probability-only ContextPool use the first four terms of Eq.~(S9). Complete ContextPool adds time, short-event and false-transition objectives. We averaged predictions across three frozen fits for each learned fusion rule.

\begingroup
\renewcommand{\thetable}{S23B}
\providecommand{\theHtable}{}
\renewcommand{\theHtable}{extra23B}
\begin{table}[!htbp]\centering\footnotesize
\caption{Effect of context-adaptive fusion under a common two-sample hold.}
\label{tab:extra23B}
\setlength{\tabcolsep}{3.1pt}\renewcommand{\arraystretch}{1.15}
\begin{tabular*}{\linewidth}{@{\extracolsep{\fill}}lrrrr@{}}\toprule
Fusion & SegF1@50 $\uparrow$ & Near-endpoint NLL $\downarrow$ & Short events $\uparrow$ & Valid-time MAE (s) $\downarrow$ \\ \midrule
\multicolumn{5}{@{}l}{\textbf{A. Clinical validation (12 withdrawals)}} \\
Uniform probability mean & 65.51 & 0.735 & 47/68 & 12.48 \\
Uniform log-probability mean & \textbf{65.79} & 0.753 & 47/68 & 12.00 \\
Learned static fusion & 62.22 & 0.740 & 46/68 & 11.87 \\
ContextPool, probability objectives & 62.33 & 0.719 & 44/68 & \textbf{11.27} \\
\textbf{Complete ContextPool} & 63.31 & \textbf{0.717} & \textbf{48/68} & 11.80 \\
\midrule \multicolumn{5}{@{}l}{\textbf{B. Fixed test (24 withdrawals)}} \\
Uniform probability mean & 58.25 & 0.732 & 71/134 & 11.68 \\
Uniform log-probability mean & 58.18 & 0.753 & 70/134 & 11.04 \\
Learned static fusion & 58.04 & 0.742 & 69/134 & 11.12 \\
ContextPool, probability objectives & 58.28 & 0.724 & 72/134 & 10.93 \\
\textbf{Complete ContextPool} & \textbf{59.11} & \textbf{0.719} & \textbf{75/134} & \textbf{10.75} \\
\bottomrule\end{tabular*}
\par\smallskip\begin{minipage}{\linewidth}\footnotesize
All rows use the same five experts. NLL is evaluated within 1~s of annotated endpoints before the separate evaluation temperature. The denominators count reference events of at most 2~s. Bold values mark the best scores within each partition.
\end{minipage}
\end{table}
\addtocounter{table}{-1}
\endgroup

On the test set, omitting the plain GRU lowered MAE to 10.18~s. Omitting the EndoVLM expert recovered 82 short events but reduced SegF1@50 to 57.68. No expert omission yielded a Holm-significant contrast. Among fusion rules retaining all experts, complete ContextPool had the best test point estimates on all four endpoints. Validation rankings differed (Table~\ref{tab:extra23B}). After Holm adjustment, only near-endpoint NLL versus uniform log-probability averaging and learned static fusion differed significantly (both adjusted $p<0.001$).

\begingroup
\renewcommand{\thetable}{S23C}
\providecommand{\theHtable}{}
\renewcommand{\theHtable}{extra23C}
\begin{table}[!htbp]\centering\small
\caption{Sensitivity of probability-based comparisons to evaluation calibration. Entries are patient-mean near-endpoint NLL on the same 24 test procedures. Lower is better. Bold marks the minimum within each column.}
\label{tab:extra23C}
\setlength{\tabcolsep}{3pt}
\begin{tabular*}{\linewidth}{@{\extracolsep{\fill}}lrrr@{}}
\toprule
Model & \makecell[r]{No additional\\calibration} & \makecell[r]{Nested calibration\\48 fit, 12 select} & \makecell[r]{Clinical validation fit\\12 procedures} \\
\midrule
Plain GRU & 0.866 & 0.742 & 0.746 \\
IntervalSup-GRU & 0.778 & 0.742 & 0.762 \\
Complete ContextPool & \textbf{0.719} & \textbf{0.716} & \textbf{0.729} \\
\bottomrule
\end{tabular*}
\par\smallskip\begin{minipage}{\linewidth}\footnotesize
The original system comparison uses the uncalibrated GRUs and the nested calibration for ContextPool. Each calibrated column fits a separate coefficient vector per model with the same five-expert disagreement cue. Only the last column uses the separate clinical validation set for fitting. All analyses use frozen upstream predictions.
\end{minipage}
\end{table}
\addtocounter{table}{-1}
\endgroup

\paragraph{Sensitivity to the calibration protocol}
For Table~\ref{tab:extra23C}, we applied the fitting and selection rule in Section~S3.3 separately to each predictor. Each GRU contributes its own posterior change and predicted-state indicator. Both GRU calibrators also receive the cross-expert dispersion available to ContextPool. As a check without this additional input, setting dispersion to zero during nested fitting and evaluation gave near-endpoint NLLs of 0.750 and 0.734 for plain GRU and IntervalSup-GRU, respectively.

For a separate sensitivity analysis, we fitted each temperature model on all 12 clinical validation procedures, setting $w_{it}=1/(12n_i)$ and fixing $\lambda=1.1$, the middle penalty in the original grid. We used the full fitted vector without a further selection step. This refit reduced overall ContextPool ECE from 0.059 to 0.048 but increased near-endpoint NLL from 0.719 to 0.729. The nested protocol reduced both errors (Fig.~\ref{fig:calibration}). These comparisons are descriptive. The adjusted probabilities in Tables~S24--S25 refer only to the original system comparisons.

\FloatBarrier
\section{Statistical Analysis and Diagnostic Experiments}

\subsection{Evaluation endpoints}

State macro-F1 is the unweighted mean of raw-argmax V/D/E class F1, including zero for an absent class. Reason mAP first averages average precision (AP) values with both positive and negative reference steps within each patient and then averages patients. Pooled step-level AP additionally includes negative-only patients. Expected calibration error (ECE) uses 15 confidence bins \citep{guo2017calibration}. Segmental F1 matches same-state segments one-to-one at the stated intersection-over-union (IoU) threshold. SegF1@50 denotes segmental F1 at an IoU of 0.50. Edit is normalized Levenshtein similarity between collapsed state sequences \citep{farha2019ms,li2020ms}. Non-inspection-valid events use maximum-cardinality, same-class, one-to-one matching at IoU $\geq0.30$, with total IoU breaking ties. Each predicted and reference episode contributes to at most one match. Event precision is matched/predicted events; recall is matched/reference events. Fragmentation is the number of predicted D/E segments per minute. Ensemble comparisons compute each patient metric after averaging probabilities. Mean-seed scores average metrics instead.

Patient-level confidence intervals (CIs) and paired model contrasts were estimated using the resampling procedures specified for each analysis. The associated multiple-comparison families and Holm adjustment procedures are defined in Section~S7.3.

\subsection{Clinical record processing}
The clinical team verified the clinical workbook for inclusion. Matching retained 96 development records and excluded four records outside the development split. The matched identifiers were unique, and all listed clinical variables were complete. Counts of adenoma presence were converted to binary detection using a value greater than zero; this affected one non-binary entry. Boston Bowel Preparation Scale (BBPS) totals agreed with the segment sums. Individual clinical records and original filenames are excluded from the figure source tables.

Table~\ref{tab:thresholds} lists the operating points from the frozen IntervalSup-GRU configuration. For each reason, we computed its positive-step prevalence $\pi_j$ in the 60 training procedures and took the $1-\max(\pi_j,10^{-4})$ quantile of its pooled validation scores across the 12 clinical validation procedures. The clinical burden analysis used the frozen OCCLUSION and LENDIRTY thresholds within decoded D. Average precision uses continuous scores.

\begingroup
\renewcommand{\thetable}{S23D}
\providecommand{\theHtable}{}
\renewcommand{\theHtable}{extra23D}
\begin{table}[!htbp]\centering\small
\caption{Frozen thresholds for reason-specific binary outputs. A reason is positive when its probability exceeds the corresponding threshold.}
\label{tab:thresholds}
\begin{tabular*}{.89\linewidth}{@{\extracolsep{\fill}}lrlr@{}}
\toprule
Reason & Threshold & Reason & Threshold\\
\midrule
BLUR & 0.1536 & REFLECTION & 0.0673\\
LENDIRTY & 0.0195 & INSTRUMENT & 0.2969\\
OCCLUSION & 0.5244 & SUCTION & 0.4062\\
REDOUT & 0.3320 & IRRIGATION & 0.3044\\
\bottomrule
\end{tabular*}
\end{table}
\addtocounter{table}{-1}
\endgroup

\subsection{Paired uncertainty and multiplicity}

The additional fixed-prediction analyses are post hoc. Paired patient draws retain all events of a sampled procedure. Both endpoints are scored on the same reference events matched by both systems for conditional mean absolute errors. Joint recovery includes all reference events in the denominator. Near-endpoint NLL and Brier score use renormalized archived posteriors. ECE estimates may vary with storage roundoff near bin boundaries.

The clinical audit uses crop metadata and the final interval remainder for time conservation and averages tied ranks for Spearman correlations. Occlusion and lens-soiling flags apply within decoded D using the frozen validation thresholds. Their union avoids double-counting. Linked clinical rows and raw point coordinates remain on the study workstation.

For each original model contrast, we constructed pointwise 95\% confidence intervals from 10,000 paired patient resamples. We calculated two-sided permutation probabilities using 10,000 within-patient model-label swaps and the plus-one Monte Carlo convention. We report both raw and Holm-adjusted probabilities. The adjustment applies to the probabilities only.

We applied the Holm procedure \citep{holm1979simple} separately to the five original families. Within each family, we ordered the raw probabilities from smallest to largest. At each rank we multiplied the raw probability by the number of remaining hypotheses, including the current one. We then took the running maximum and capped the result at one. The original family contains 120 contrasts across six candidates, two GRU comparators and ten endpoints. Table~S24 reports the 20 contrasts for IntervalSup-PB against the two GRU comparators. The adjustment for these 20 contrasts accounts for all 120 tests in the family.

The two foundation controls form a 20-contrast family. The ten same-fusion decoder controls form a 70-contrast family on decoded endpoints. Window-error contrasts and clinical rank correlations form separate families of three and nine. The landmark-pilot sensitivity analysis is descriptive.

Two post-hoc families use the same 24 patients. The fusion family covers five expert omissions across six endpoints and four fusion alternatives across four endpoints (46 contrasts). The perturbation family compares the two frozen systems on four endpoints under nine conditions (36 contrasts). We used 10,000 paired patient-bootstrap draws for pointwise intervals, 100,000 paired patient-level sign flips for two-sided tests with a plus-one correction, and separate Holm adjustment within each new family. The short-recall denominator sums reference events across resampled procedures. These additions leave the original adjustments unchanged.

\begin{table}[!htbp]\centering\footnotesize
\caption{Original and foundation-model comparisons, rows 1--24. Differences are calculated as IntervalSup-PB minus the comparator in the units of the main table.}
\setlength{\tabcolsep}{4pt}\begin{tabular}{@{}llrrr@{}}\toprule
Comparator & Metric & Difference [95\% CI] & Raw $p$ & Holm $p$ \\ \midrule
IntervalSup-GRU & State macro-F1 & +0.018 [-0.000, +0.039] & 0.0992 & 1.0000 \\
IntervalSup-GRU & SegF1@50 & +3.017 [-0.383, +6.547] & 0.1111 & 1.0000 \\
IntervalSup-GRU & Edit & +1.051 [-2.110, +4.310] & 0.5417 & 1.0000 \\
IntervalSup-GRU & Reason mAP & +0.029 [+0.011, +0.048] & 0.0054 & 0.5129 \\
IntervalSup-GRU & Event prec. & +0.032 [-0.009, +0.076] & 0.1583 & 1.0000 \\
IntervalSup-GRU & Short rec. & +0.030 [-0.037, +0.101] & 0.5322 & 1.0000 \\
IntervalSup-GRU & Joint 1 s & +0.025 [-0.018, +0.068] & 0.3805 & 1.0000 \\
IntervalSup-GRU & Endpoint NLL & -0.062 [-0.090, -0.035] & 0.0004 & 0.0456 \\
IntervalSup-GRU & ECE & -0.013 [-0.023, -0.003] & 0.0183 & 1.0000 \\
IntervalSup-GRU & Time MAE (s) & -2.667 [-5.867, +0.100] & 0.1052 & 1.0000 \\
Plain GRU & State macro-F1 & +0.023 [+0.002, +0.046] & 0.0527 & 1.0000 \\
Plain GRU & SegF1@50 & +5.361 [+1.871, +9.057] & 0.0101 & 0.8988 \\
Plain GRU & Edit & +1.509 [-2.514, +5.208] & 0.4620 & 1.0000 \\
Plain GRU & Reason mAP & +0.046 [+0.024, +0.070] & 0.0005 & 0.0540 \\
Plain GRU & Event prec. & +0.081 [+0.038, +0.123] & 0.0009 & 0.0918 \\
Plain GRU & Short rec. & +0.090 [+0.016, +0.175] & 0.0482 & 1.0000 \\
Plain GRU & Joint 1 s & +0.062 [+0.017, +0.106] & 0.0245 & 1.0000 \\
Plain GRU & Endpoint NLL & -0.150 [-0.188, -0.113] & 0.0001 & 0.0120 \\
Plain GRU & ECE & -0.009 [-0.023, +0.005] & 0.2157 & 1.0000 \\
Plain GRU & Time MAE (s) & -5.167 [-9.459, -1.450] & 0.0193 & 1.0000 \\
V-JEPA 2 & State macro-F1 & +0.020 [+0.006, +0.034] & 0.0097 & 0.0970 \\
V-JEPA 2 & SegF1@50 & +4.248 [+1.344, +7.268] & 0.0105 & 0.0970 \\
V-JEPA 2 & Edit & +3.722 [+0.811, +6.830] & 0.0191 & 0.1146 \\
V-JEPA 2 & Reason mAP & +0.040 [+0.020, +0.061] & 0.0009 & 0.0135 \\
\bottomrule\end{tabular}\end{table}

\begin{table}[!htbp]\centering\footnotesize
\caption{Original and foundation-model comparisons, rows 25--40. Differences are calculated as IntervalSup-PB minus the comparator in the units of the main table.}
\setlength{\tabcolsep}{4pt}\begin{tabular}{@{}llrrr@{}}\toprule
Comparator & Metric & Difference [95\% CI] & Raw $p$ & Holm $p$ \\ \midrule
V-JEPA 2 & Event prec. & +0.078 [+0.022, +0.131] & 0.0106 & 0.0970 \\
V-JEPA 2 & Short rec. & +0.007 [-0.053, +0.069] & 1.0000 & 1.0000 \\
V-JEPA 2 & Joint 1 s & +0.025 [-0.003, +0.053] & 0.1562 & 0.6644 \\
V-JEPA 2 & Endpoint NLL & -0.055 [-0.095, -0.021] & 0.0032 & 0.0416 \\
V-JEPA 2 & ECE & -0.016 [-0.026, -0.007] & 0.0039 & 0.0429 \\
V-JEPA 2 & Time MAE (s) & -2.767 [-6.317, +0.475] & 0.1329 & 0.6644 \\
LemonFM & State macro-F1 & +0.031 [+0.012, +0.049] & 0.0035 & 0.0420 \\
LemonFM & SegF1@50 & +7.053 [+4.210, +9.760] & 0.0001 & 0.0020 \\
LemonFM & Edit & +6.539 [+3.204, +9.693] & 0.0012 & 0.0168 \\
LemonFM & Reason mAP & +0.042 [+0.022, +0.060] & 0.0007 & 0.0112 \\
LemonFM & Event prec. & +0.114 [+0.077, +0.149] & 0.0003 & 0.0054 \\
LemonFM & Short rec. & +0.052 [-0.026, +0.137] & 0.2989 & 0.8009 \\
LemonFM & Joint 1 s & +0.062 [+0.021, +0.103] & 0.0120 & 0.0970 \\
LemonFM & Endpoint NLL & -0.110 [-0.146, -0.076] & 0.0001 & 0.0020 \\
LemonFM & ECE & -0.021 [-0.031, -0.011] & 0.0006 & 0.0102 \\
LemonFM & Time MAE (s) & -3.808 [-10.559, +1.225] & 0.2670 & 0.8009 \\
\bottomrule\end{tabular}\end{table}

\subsection{Paired decoder comparisons}
Tables~S26--S28 provide the complete patient-paired comparisons between IntervalSup-PB and the ten matched decoder controls. These analyses quantify uncertainty in the incremental effects of prototype retrieval, probability-based proposals, feedback, and cumulative-time constraints. All decoder comparisons use identical fused probabilities.

\begin{table}[!htbp]\centering\footnotesize
\caption{Decoder ablations, rows 1--24. Differences are calculated as IntervalSup-PB minus the comparator. Event metrics are fractions, with segmental F1 and edit on the 0--100 scale.}
\setlength{\tabcolsep}{4pt}\begin{tabular}{@{}llrrr@{}}\toprule
Comparator & Metric & Difference [95\% CI] & Raw $p$ & Holm $p$ \\ \midrule
Fusion + reference decoder & SegF1@50 & -0.163 [-1.597, +1.126] & 0.8252 & 1.0000 \\
Fusion + reference decoder & Edit & +0.062 [-1.173, +1.418] & 0.9246 & 1.0000 \\
Fusion + reference decoder & Event prec. & +0.009 [-0.008, +0.032] & 0.4482 & 1.0000 \\
Fusion + reference decoder & Short rec. & +0.030 [+0.000, +0.068] & 0.2446 & 1.0000 \\
Fusion + reference decoder & Joint 1 s & +0.009 [+0.000, +0.021] & 0.2446 & 1.0000 \\
Fusion + reference decoder & Time MAE (s) & +0.017 [-0.508, +0.542] & 0.9747 & 1.0000 \\
Fusion + reference decoder & FP/min & +0.009 [-0.077, +0.078] & 1.0000 & 1.0000 \\
Fusion + two-sample hold & SegF1@50 & +2.023 [+0.609, +3.521] & 0.0118 & 0.8259 \\
Fusion + two-sample hold & Edit & +2.223 [+0.408, +4.280] & 0.0375 & 1.0000 \\
Fusion + two-sample hold & Event prec. & +0.044 [+0.006, +0.081] & 0.0310 & 1.0000 \\
Fusion + two-sample hold & Short rec. & +0.022 [-0.038, +0.087] & 0.6423 & 1.0000 \\
Fusion + two-sample hold & Joint 1 s & +0.015 [-0.003, +0.036] & 0.2359 & 1.0000 \\
Fusion + two-sample hold & Time MAE (s) & -0.408 [-1.308, +0.483] & 0.4088 & 1.0000 \\
Fusion + two-sample hold & FP/min & -0.254 [-0.429, -0.072] & 0.0181 & 1.0000 \\
Probability proposal & SegF1@50 & +1.430 [-0.145, +3.156] & 0.1180 & 1.0000 \\
Probability proposal & Edit & +0.247 [-1.465, +1.968] & 0.7784 & 1.0000 \\
Probability proposal & Event prec. & -0.009 [-0.027, +0.007] & 0.3285 & 1.0000 \\
Probability proposal & Short rec. & +0.015 [-0.021, +0.051] & 0.6904 & 1.0000 \\
Probability proposal & Joint 1 s & +0.022 [+0.000, +0.048] & 0.1263 & 1.0000 \\
Probability proposal & Time MAE (s) & -0.450 [-1.533, +0.750] & 0.4693 & 1.0000 \\
Probability proposal & FP/min & +0.082 [+0.009, +0.156] & 0.0988 & 1.0000 \\
Probability + bound & SegF1@50 & +1.324 [-0.347, +3.076] & 0.1654 & 1.0000 \\
Probability + bound & Edit & -0.556 [-2.025, +0.951] & 0.4827 & 1.0000 \\
Probability + bound & Event prec. & -0.004 [-0.019, +0.010] & 0.6411 & 1.0000 \\
\bottomrule\end{tabular}\end{table}
\begin{table}[!htbp]\centering\footnotesize
\caption{Decoder ablations, rows 25--48. Differences are calculated as IntervalSup-PB minus the comparator. Event metrics are fractions, with segmental F1 and edit on the 0--100 scale.}
\setlength{\tabcolsep}{4pt}\begin{tabular}{@{}llrrr@{}}\toprule
Comparator & Metric & Difference [95\% CI] & Raw $p$ & Holm $p$ \\ \midrule
Probability + bound & Short rec. & +0.022 [-0.008, +0.056] & 0.3701 & 1.0000 \\
Probability + bound & Joint 1 s & +0.022 [+0.003, +0.045] & 0.0927 & 1.0000 \\
Probability + bound & Time MAE (s) & -0.025 [-0.408, +0.350] & 0.9316 & 1.0000 \\
Probability + bound & FP/min & +0.045 [-0.017, +0.104] & 0.2802 & 1.0000 \\
Probability (event-rate matched) & SegF1@50 & +0.547 [-0.941, +1.867] & 0.4841 & 1.0000 \\
Probability (event-rate matched) & Edit & -0.639 [-1.794, +0.468] & 0.3164 & 1.0000 \\
Probability (event-rate matched) & Event prec. & -0.003 [-0.013, +0.006] & 0.5357 & 1.0000 \\
Probability (event-rate matched) & Short rec. & +0.007 [-0.017, +0.035] & 1.0000 & 1.0000 \\
Probability (event-rate matched) & Joint 1 s & +0.015 [+0.000, +0.035] & 0.1887 & 1.0000 \\
Probability (event-rate matched) & Time MAE (s) & -0.050 [-0.417, +0.300] & 0.8203 & 1.0000 \\
Probability (event-rate matched) & FP/min & +0.045 [-0.009, +0.097] & 0.2387 & 1.0000 \\
Prototypes, no time constraint & SegF1@50 & -0.040 [-0.625, +0.735] & 1.0000 & 1.0000 \\
Prototypes, no time constraint & Edit & +0.235 [-0.611, +1.316] & 1.0000 & 1.0000 \\
Prototypes, no time constraint & Event prec. & -0.003 [-0.009, +0.001] & 0.4882 & 1.0000 \\
Prototypes, no time constraint & Short rec. & -0.007 [-0.026, +0.000] & 1.0000 & 1.0000 \\
Prototypes, no time constraint & Joint 1 s & +0.003 [-0.009, +0.019] & 1.0000 & 1.0000 \\
Prototypes, no time constraint & Time MAE (s) & +0.042 [-0.133, +0.225] & 0.7231 & 1.0000 \\
Prototypes, no time constraint & FP/min & +0.018 [+0.000, +0.043] & 0.4882 & 1.0000 \\
Prototypes without feedback & SegF1@50 & +0.231 [+0.000, +0.694] & 1.0000 & 1.0000 \\
Prototypes without feedback & Edit & +0.000 [+0.000, +0.000] & 1.0000 & 1.0000 \\
Prototypes without feedback & Event prec. & +0.000 [+0.000, +0.000] & 1.0000 & 1.0000 \\
Prototypes without feedback & Short rec. & +0.000 [+0.000, +0.000] & 1.0000 & 1.0000 \\
Prototypes without feedback & Joint 1 s & +0.003 [+0.000, +0.010] & 1.0000 & 1.0000 \\
Prototypes without feedback & Time MAE (s) & -0.025 [-0.050, +0.000] & 0.2514 & 1.0000 \\
\bottomrule\end{tabular}\end{table}

\begin{table}[!htbp]\centering\footnotesize
\caption{Decoder ablations, rows 49--70. Differences are calculated as IntervalSup-PB minus the comparator. Event metrics are fractions, with segmental F1 and edit on the 0--100 scale.}
\setlength{\tabcolsep}{4pt}\begin{tabular}{@{}llrrr@{}}\toprule
Comparator & Metric & Difference [95\% CI] & Raw $p$ & Holm $p$ \\ \midrule
Prototypes without feedback & FP/min & +0.000 [+0.000, +0.000] & 1.0000 & 1.0000 \\
PB without the hard bound & SegF1@50 & -0.183 [-0.653, +0.287] & 0.6229 & 1.0000 \\
PB without the hard bound & Edit & -0.204 [-0.611, +0.000] & 1.0000 & 1.0000 \\
PB without the hard bound & Event prec. & -0.004 [-0.009, +0.000] & 0.4882 & 1.0000 \\
PB without the hard bound & Short rec. & -0.007 [-0.026, +0.000] & 1.0000 & 1.0000 \\
PB without the hard bound & Joint 1 s & -0.003 [-0.010, +0.000] & 1.0000 & 1.0000 \\
PB without the hard bound & Time MAE (s) & +0.092 [-0.025, +0.233] & 0.2680 & 1.0000 \\
PB without the hard bound & FP/min & +0.018 [+0.000, +0.043] & 0.4882 & 1.0000 \\
Appearance-only prototype & SegF1@50 & -0.153 [-1.599, +1.297] & 0.8452 & 1.0000 \\
Appearance-only prototype & Edit & +0.210 [-1.056, +1.538] & 0.7524 & 1.0000 \\
Appearance-only prototype & Event prec. & +0.007 [-0.010, +0.030] & 0.5597 & 1.0000 \\
Appearance-only prototype & Short rec. & +0.030 [+0.000, +0.068] & 0.2446 & 1.0000 \\
Appearance-only prototype & Joint 1 s & +0.009 [+0.000, +0.021] & 0.2446 & 1.0000 \\
Appearance-only prototype & Time MAE (s) & +0.217 [-0.242, +0.675] & 0.3908 & 1.0000 \\
Appearance-only prototype & FP/min & +0.027 [-0.061, +0.097] & 0.6781 & 1.0000 \\
Change-only prototype & SegF1@50 & -0.317 [-2.068, +1.454] & 0.7476 & 1.0000 \\
Change-only prototype & Edit & +0.807 [-0.747, +2.525] & 0.3803 & 1.0000 \\
Change-only prototype & Event prec. & +0.011 [-0.005, +0.029] & 0.2192 & 1.0000 \\
Change-only prototype & Short rec. & +0.000 [-0.032, +0.030] & 1.0000 & 1.0000 \\
Change-only prototype & Joint 1 s & +0.000 [-0.018, +0.021] & 1.0000 & 1.0000 \\
Change-only prototype & Time MAE (s) & -0.117 [-0.308, +0.067] & 0.2844 & 1.0000 \\
Change-only prototype & FP/min & -0.045 [-0.120, +0.024] & 0.3411 & 1.0000 \\
\bottomrule\end{tabular}\end{table}

\subsection{Clinical correlations and landmark sensitivity}

Table~S29 reports exploratory associations between inspection-time profiles and the Boston Bowel Preparation Scale. These analyses assess clinical associations rather than diagnostic effectiveness. Table~\ref{tab:landmark-sensitivity} evaluates sensitivity to the inclusion of the ten previously selected landmark-pilot procedures by comparing the full test cohort with the remaining 14 procedures using identical frozen predictions.

\begin{table}[!htbp]\centering\footnotesize
\caption{Spearman correlations with the Boston Bowel Preparation Scale. Confidence intervals are patient-bootstrap intervals.}
\begin{tabular}{@{}llrrr@{}}\toprule
Model & Fraction & $\rho$ [95\% CI] & Raw $p$ & Holm $p$ \\ \midrule
Annotation-derived reference & Valid time & +0.43 [+0.02, +0.72] & 0.0396 & 0.3168 \\
Annotation-derived reference & Occlusion & -0.07 [-0.50, +0.41] & 0.7307 & 1.0000 \\
Annotation-derived reference & Lens soiling & -0.27 [-0.51, -0.11] & 0.2142 & 1.0000 \\
IntervalSup-GRU & Valid time & +0.35 [-0.10, +0.70] & 0.0905 & 0.6334 \\
IntervalSup-GRU & Occlusion & +0.12 [-0.30, +0.53] & 0.5879 & 1.0000 \\
IntervalSup-GRU & Lens soiling & +0.13 [-0.30, +0.53] & 0.5599 & 1.0000 \\
IntervalSup-PB (Ours) & Valid time & +0.24 [-0.23, +0.62] & 0.2594 & 1.0000 \\
IntervalSup-PB (Ours) & Occlusion & +0.13 [-0.30, +0.54] & 0.5396 & 1.0000 \\
IntervalSup-PB (Ours) & Lens soiling & +0.45 [+0.06, +0.79] & 0.0296 & 0.2664 \\
\bottomrule\end{tabular}\end{table}

\begin{table}[!htbp]\centering\footnotesize\setlength{\tabcolsep}{3.1pt}
\caption{Sensitivity to landmark-pilot allocation using frozen predictions. The 14 non-pilot procedures are a subset of the 24-case test set. Short recall pools eligible reference events. The other endpoints average procedures. NLL is negative log likelihood and MAE is mean absolute error.}
\label{tab:landmark-sensitivity}
\begin{tabular}{llrrrrrr}\toprule
Cohort & Model & State macro-F1 $\uparrow$ & SegF1@50 $\uparrow$ & Short recall $\uparrow$ & Event prec. $\uparrow$ & Endpoint NLL $\downarrow$ & Time MAE (s) $\downarrow$ \\\midrule
All 24 & Plain GRU & 0.723 & 55.77 & 66/134 & 0.526 & 0.866 & 15.51\\
 & IntervalSup-GRU & 0.728 & 58.11 & 74/134 & 0.575 & 0.778 & 13.01\\
 & Fusion + reference decoder & 0.746 & 61.29 & 74/134 & 0.598 & 0.716 & 10.33\\
 & IntervalSup-PB & 0.746 & 61.13 & 78/134 & 0.607 & 0.716 & 10.34\\
\midrule
Non-pilot 14 & Plain GRU & 0.740 & 55.72 & 39/75 & 0.520 & 0.846 & 16.94\\
 & IntervalSup-GRU & 0.745 & 57.91 & 46/75 & 0.556 & 0.765 & 14.03\\
 & Fusion + reference decoder & 0.761 & 60.88 & 44/75 & 0.587 & 0.700 & 11.66\\
 & IntervalSup-PB & 0.761 & 61.16 & 47/75 & 0.599 & 0.700 & 11.49\\
\bottomrule\end{tabular}\end{table}

\FloatBarrier
\subsection{Exploratory Annotation-Batch and Endoscopist Subgroup Analysis}

On the five first-batch withdrawals, State macro-F1 was 0.663 for IntervalSup-GRU and 0.657 for IntervalSup-PB. On the 19 checked withdrawals it was 0.745 and 0.769, respectively (Table~\ref{tab:extra30A}). The first batch comprised exactly the five procedures performed by operator~1. These data cannot separate annotation-batch effects from operator effects. The original IntervalSup-GRU screen reported batch reason mAP of 0.505 and 0.618. Recomputing both systems from the matched frozen predictions changed these two GRU estimates by less than 0.0002 before rounding.

\begingroup
\renewcommand{\thetable}{S30A}
\providecommand{\theHtable}{}
\renewcommand{\theHtable}{extra30A}
\begin{table}[!htbp]\centering\footnotesize
\caption{Frozen predictions by annotation batch and endoscopist on the same 24 withdrawals.}
\label{tab:extra30A}
\setlength{\tabcolsep}{3.1pt}\renewcommand{\arraystretch}{1.15}
\begin{tabular*}{\linewidth}{@{\extracolsep{\fill}}lrcccccc@{}}\toprule
& & \multicolumn{2}{c}{State macro-F1 $\uparrow$ (95\% CI)} & \multicolumn{2}{c}{Reason mAP $\uparrow$} & \multicolumn{2}{c}{Edit $\uparrow$}\\
\cmidrule(lr){3-4}\cmidrule(lr){5-6}\cmidrule(lr){7-8}
Group & $n$ & GRU & PB & GRU & PB & GRU & PB \\ \midrule
First batch & 5 & 0.663 (0.535--0.812) & 0.657 (0.526--0.805) & 0.506 & 0.506 & 84.1 & 78.8 \\
Checked batch & 19 & 0.745 (0.712--0.777) & 0.769 (0.740--0.799) & 0.617 & 0.654 & 74.8 & 77.5 \\
\midrule Operator 1 & 5 & 0.663 (0.535--0.812) & 0.657 (0.526--0.805) & 0.506 & 0.506 & 84.1 & 78.8 \\
Operator 2 & 4 & 0.741 (0.667--0.811) & 0.752 (0.691--0.805) & 0.637 & 0.673 & 75.7 & 79.8 \\
Operator 3 & 4 & 0.708 (0.667--0.769) & 0.724 (0.671--0.790) & 0.561 & 0.572 & 72.9 & 75.4 \\
Operator 4 & 6 & 0.769 (0.699--0.837) & 0.784 (0.737--0.828) & 0.719 & 0.741 & 74.9 & 74.6 \\
Operator 5 & 5 & 0.749 (0.724--0.775) & 0.800 (0.754--0.846) & 0.526 & 0.601 & 75.4 & 80.9 \\
\bottomrule\end{tabular*}
\par\smallskip\begin{minipage}{\linewidth}\footnotesize GRU and PB denote IntervalSup-GRU and IntervalSup-PB. Intervals resample patients within each group. The two partitions reuse the same patients.\end{minipage}
\end{table}
\addtocounter{table}{-1}
\endgroup

These subgroup comparisons describe performance heterogeneity. Because the groups contain different procedures and relatively few patients, differences may reflect case mix, annotation practices, and sampling variability.

\subsection{Exploratory Spatial Attribution}

\begin{figure}[!htbp]\centering\includegraphics[width=.89\textwidth,height=.79\textheight,keepaspectratio]{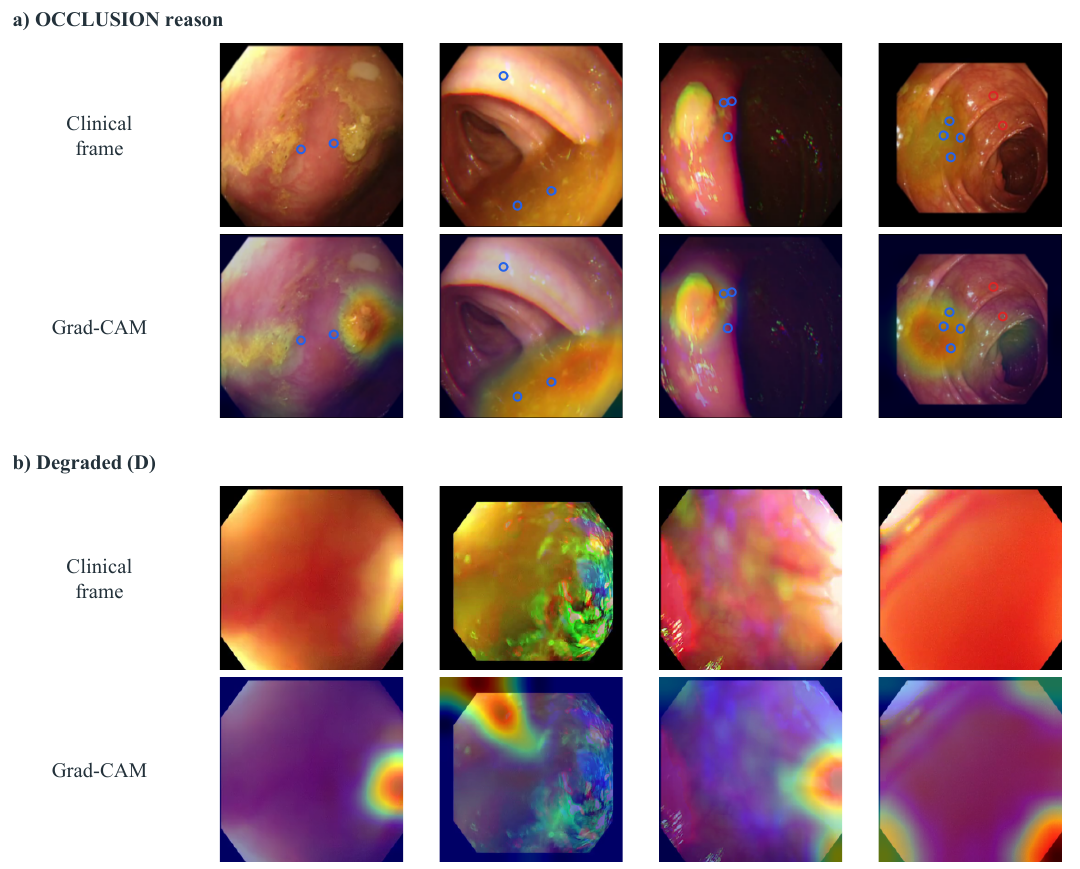}
\caption{\textbf{Exploratory spatial attribution for IntervalSup-GRU.} Representative clinical frames and their corresponding Grad-CAM visualizations for (a) the OCCLUSION reason and (b) the visually degraded (D) state. Blue and red circles indicate physician clicks on residue and clean mucosa, respectively. These examples are qualitative and do not establish localization accuracy.}
\label{fig:spatial-audit}
\end{figure}

Figure~\ref{fig:spatial-audit} presents exploratory spatial attribution examples for IntervalSup-GRU using gradient-weighted class activation mapping (Grad-CAM) \citep{selvaraju2017grad}. Physician-provided spatial clicks identify residue and clean mucosal regions, providing qualitative anatomical and visual context for interpreting model activations.

The visualizations illustrate the spatial regions associated with the OCCLUSION reason and the visually degraded inspection state. These examples provide qualitative insight into model behaviour but do not constitute quantitative validation of spatial localization accuracy. The physician clicks are point annotations rather than dense segmentation masks, and this analysis concerns IntervalSup-GRU. Section~\ref{sec:visual-atlas} illustrates the fused scores and decoder decisions of IntervalSup-PB.

\FloatBarrier
\subsection{Procedure-Level Profiles of the Supervision-Only Comparator}

The procedure-level analysis of IntervalSup-GRU provides a supervision-only reference for the final IntervalSup-PB time-estimation results. Across the 24 test withdrawals, predicted state fractions correlated with their annotation-derived counterparts for V, D, and E, with correlation coefficients of 0.906, 0.838, and 0.931, respectively.

The ten landmark-pilot procedures additionally supported exploratory colon-segment profiling. These analyses characterize the distribution of inspection opportunity and interruptions across procedures and anatomical segments.

\subsection{One-to-one event analysis}
\begin{figure}[!htbp]
\centering\includegraphics[width=\textwidth]{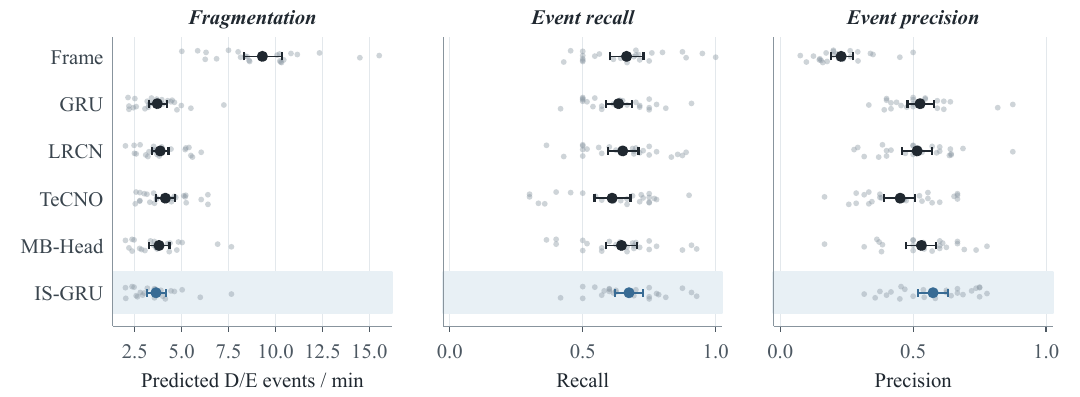}
\caption{\textbf{Whole-cohort event analysis.} Grey points show the 24 test procedures. Large points and horizontal bars show patient means and 95\% bootstrap confidence intervals. The panels report predicted D/E segments per minute, event recall and event precision. Events were matched one to one within state at an intersection over union (IoU) of $\geq 0.30$. Each model averages probabilities from three seeds before causal persistence decoding.}
\label{fig:s7}
\end{figure}

Figure~\ref{fig:s7} summarizes all 24 held-out procedures for the six probability-ensemble models. The matching objective first maximizes the number of same-class pairs at IoU $\geq 0.30$ and then their total IoU. The source CSV contains event counts, matched counts, recall, precision, onset delay, and event rates for each procedure.

Figure~\ref{fig:s7} demonstrates that frame-level discrimination alone is insufficient to characterize continuous inspection monitoring. Frame-independent predictions may generate fragmented events, whereas temporal models provide a more coherent event structure. One-to-one matching prevents fragmented or excessively long predictions from artificially increasing event-recovery scores.

\subsection{Analysis design and numerical reconstruction}

The diagnostic analysis used all six primary models and all 24 held-out procedures, comprising 33,096 aligned 5-Hz prediction steps. The original three seed-specific arrays were cast to float32 and averaged in float32. Probability rows were normalized for negative log-likelihood (NLL), Brier score, and $\ell_1$-variation calculations to account for storage roundoff. Argmax and decoding used the reconstructed mean probabilities.

The distance bins ($\leq1$, $(1,3]$, $>3$ s), duration bins ($\leq2$, $(2,5]$, $>5$ s), and decoder holds (one, two, three, five) were fixed before the diagnostic computation. Checkpoints and the primary two-sample decoder remained fixed. The one-sample condition explicitly uses direct argmax; holds of two, three, and five use the archived causal persistence implementation. Table~\ref{tab:s14} reports decoded State macro-F1 alongside temporal metrics; the main-text shared-feature comparison reports the mean of seed-specific raw-argmax State macro-F1 scores. All metrics in Table~\ref{tab:s14} are patient means. The supplied CSVs retain patient-level observations and 95\% CIs for each endpoint.

\subsection{Interior stability and event duration}

Interior pairs share the same compiled reference state, and both steps lie more than 1 s from every original annotated endpoint. The posterior-variation endpoint is the within-patient mean L1 distance between adjacent state probabilities. The state-change endpoint counts decoded changes divided by eligible pair time in minutes. This denominator measures time inside the evaluated stable regions. Paired confidence intervals resample the same patient identities across models. The IntervalSup-GRU-minus-GRU posterior-variation difference was $-0.00075$ (95\% CI, $-0.00214$ to 0.00066), compared with $-0.01121$ ($-0.01513$ to $-0.00787$) against TeCNO and $-0.17268$ ($-0.18385$ to $-0.16080$) against Frame.

Duration-stratified analysis groups contiguous compiled D/E reference events, yielding 324 events after overlap resolution. These events differ from the 327 originally drawn physician intervals in the test cohort. Same-class one-to-one matching at IoU $\geq0.30$ is performed over the entire procedure before recall is grouped by reference duration. Each bootstrap draw resamples 24 complete patients and recomputes matched/reference event counts. The first two bins contain events from all 24 patients, and the longest bin contains events from 21. Table~\ref{tab:s15} gives counts for all six models.

\subsection{Endpoint-distance strata and state errors}

Endpoint distance is computed against the annotated interval boundaries, including endpoints within overlaps. Raw accuracy, multiclass Brier score, and negative log likelihood are calculated within each patient and distance stratum, then averaged across patients. Main Figure~5 and Table~\ref{tab:s16} describe performance relative to these coarse references. The confusion matrix in main Figure~5 pools all test steps and normalizes each reference-state row. Machine-readable state-specific recall additionally gives patient-macro estimates and eligible-patient counts for all six models. The endpoint-distance analysis identifies transition regions as particularly challenging for all evaluated models. Because the state composition differs across distance strata, these comparisons should be interpreted descriptively.

\begin{figure}[!htbp]\centering\includegraphics[width=.88\textwidth]{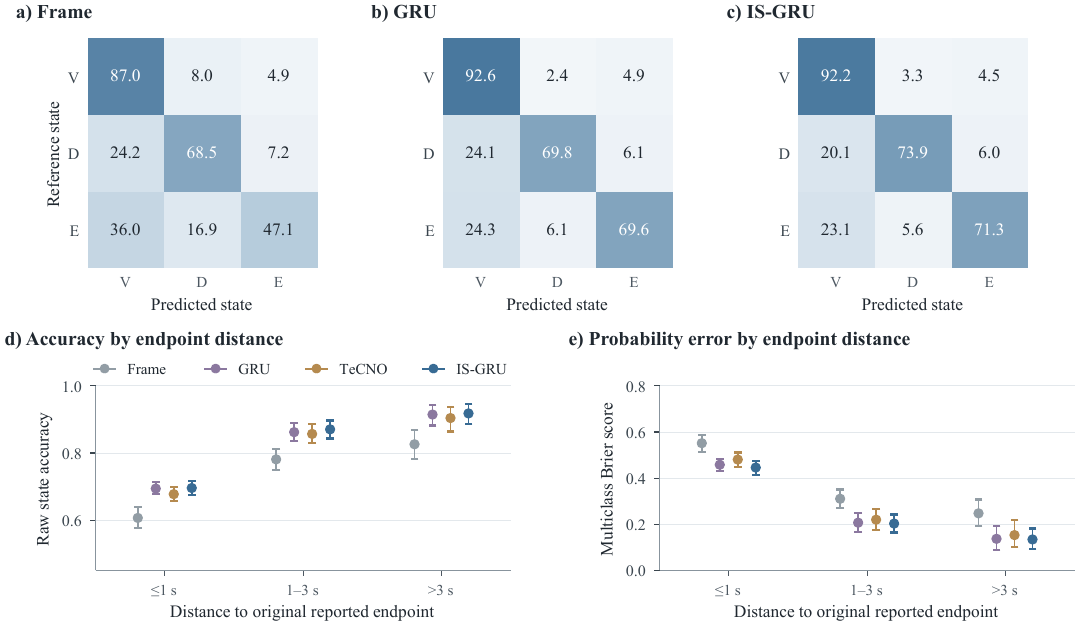}
\caption{\textbf{State confusion and proximity to annotated endpoints.} (a--(c) Each row shows pooled percentages within a reference state, based on 22,671 V steps, 3,322 D steps and 7,103 E steps. (d--(e) Patient-level state accuracy and multiclass Brier score by distance to an annotated endpoint. Main Figure~5 gives the corresponding IntervalSup-PB evaluation.}
\end{figure}
\begin{table}[!htbp]
\centering\footnotesize\renewcommand{\arraystretch}{1.04}
\caption{Fixed-checkpoint decoder sensitivity on 24 held-out procedures. Segmental F1 and edit use the 0--100 scale; the remaining scores use the 0--1 scale, except event rate.}
\label{tab:s14}
\begin{tabular}{@{}llrrrrrr@{}}
\toprule
Model & Hold & State macro-F1 (decoded) $\uparrow$ & Seg. F1@50 $\uparrow$ & Edit $\uparrow$ & Event recall $\uparrow$ & Event precision $\uparrow$ & Events/min \\
\midrule
Frame & Argmax & 0.603 & 15.0 & 17.9 & 0.601 & 0.096 & 20.13 \\
Frame & 2 & 0.636 & 33.1 & 38.2 & 0.665 & 0.229 & 9.30 \\
Frame & 3 & 0.646 & 41.9 & 53.1 & 0.652 & 0.329 & 6.37 \\
Frame & 5 & 0.634 & 46.2 & 72.6 & 0.518 & 0.433 & 3.56 \\
\addlinespace[3pt]
GRU & Argmax & 0.723 & 55.5 & 71.8 & 0.669 & 0.500 & 4.16 \\
GRU & 2 & 0.711 & 55.8 & 76.3 & 0.635 & 0.526 & 3.70 \\
GRU & 3 & 0.695 & 54.3 & 76.4 & 0.570 & 0.509 & 3.32 \\
GRU & 5 & 0.656 & 48.2 & 74.7 & 0.467 & 0.497 & 2.74 \\
\addlinespace[3pt]
LRCN & Argmax & 0.718 & 55.0 & 70.5 & 0.670 & 0.487 & 4.32 \\
LRCN & 2 & 0.708 & 53.5 & 74.5 & 0.650 & 0.515 & 3.86 \\
LRCN & 3 & 0.692 & 52.0 & 76.1 & 0.576 & 0.483 & 3.54 \\
LRCN & 5 & 0.658 & 47.5 & 77.0 & 0.470 & 0.457 & 2.94 \\
\addlinespace[3pt]
TeCNO & Argmax & 0.718 & 49.0 & 62.5 & 0.653 & 0.416 & 4.98 \\
TeCNO & 2 & 0.708 & 50.6 & 70.4 & 0.611 & 0.451 & 4.13 \\
TeCNO & 3 & 0.693 & 49.2 & 72.5 & 0.552 & 0.450 & 3.70 \\
TeCNO & 5 & 0.657 & 46.5 & 74.5 & 0.472 & 0.458 & 2.98 \\
\addlinespace[3pt]
MB-Head & Argmax & 0.721 & 54.3 & 69.6 & 0.688 & 0.504 & 4.44 \\
MB-Head & 2 & 0.712 & 55.3 & 75.3 & 0.646 & 0.531 & 3.79 \\
MB-Head & 3 & 0.695 & 52.9 & 77.1 & 0.590 & 0.514 & 3.46 \\
MB-Head & 5 & 0.658 & 47.9 & 75.4 & 0.477 & 0.481 & 2.89 \\
\addlinespace[3pt]
\addlinespace[3pt]
IntervalSup-GRU & Argmax & 0.728 & 57.9 & 73.6 & 0.693 & 0.535 & 4.06 \\
IntervalSup-GRU & 2 & 0.721 & 58.1 & 76.7 & 0.674 & 0.575 & 3.63 \\
IntervalSup-GRU & 3 & 0.705 & 55.4 & 78.4 & 0.605 & 0.536 & 3.39 \\
IntervalSup-GRU & 5 & 0.667 & 49.3 & 76.1 & 0.486 & 0.491 & 2.86 \\
\bottomrule\end{tabular}
\par\smallskip\footnotesize\renewcommand{\arraystretch}{1.04} Hold is the number of consecutive candidate samples required for a state change. Argmax commits the current maximum-probability class at each step. Event metrics use same-class one-to-one matching at IoU $\geq0.30$. The two-sample setting is the primary decoder; the complete sweep characterizes its behavior on fixed predictions.
\end{table}

\begin{table}[!htbp]
\centering\footnotesize
\caption{Duration-stratified pooled D/E event recall under the primary two-sample decoder. Confidence intervals use 2,000 patient-cluster bootstrap draws.}
\label{tab:s15}
\begin{tabular}{@{}lrlrlrl@{}}
\toprule
& \multicolumn{2}{c}{$\leq2$ s} & \multicolumn{2}{c}{$(2,5]$ s} & \multicolumn{2}{c}{$>5$ s} \\
\cmidrule(lr){2-3}\cmidrule(lr){4-5}\cmidrule(lr){6-7}
Model & Matched/total & Recall (95\% CI) & Matched/total & Recall (95\% CI) & Matched/total & Recall (95\% CI) \\
\midrule
Frame & 100/134 & 0.746 (0.667--0.832) & 76/113 & 0.673 (0.584--0.754) & 44/77 & 0.571 (0.435--0.679) \\
GRU & 66/134 & 0.493 (0.415--0.582) & 76/113 & 0.673 (0.592--0.752) & 63/77 & 0.818 (0.729--0.895) \\
LRCN & 68/134 & 0.507 (0.402--0.629) & 81/113 & 0.717 (0.621--0.806) & 61/77 & 0.792 (0.683--0.881) \\
TeCNO & 63/134 & 0.470 (0.381--0.572) & 82/113 & 0.726 (0.631--0.810) & 58/77 & 0.753 (0.636--0.864) \\
MB-Head & 68/134 & 0.507 (0.427--0.602) & 78/113 & 0.690 (0.604--0.774) & 65/77 & 0.844 (0.778--0.910) \\
IntervalSup-GRU & 74/134 & 0.552 (0.464--0.649) & 79/113 & 0.699 (0.608--0.788) & 64/77 & 0.831 (0.742--0.909) \\
\bottomrule\end{tabular}
\end{table}
\begin{table}[!htbp]
\centering\footnotesize
\caption{Patient-mean raw state accuracy by distance from an annotated endpoint, with 95\% patient-bootstrap CIs. Each cell includes all 24 test procedures.}
\label{tab:s16}
\begin{tabular}{@{}llll@{}}
\toprule
Model & $\leq1$ s & $(1,3]$ s & $>3$ s \\
\midrule
Frame & 0.607 (0.578--0.639) & 0.781 (0.750--0.813) & 0.826 (0.783--0.868) \\
GRU & 0.694 (0.677--0.712) & 0.862 (0.835--0.889) & 0.915 (0.882--0.944) \\
LRCN & 0.686 (0.666--0.706) & 0.867 (0.834--0.900) & 0.904 (0.865--0.937) \\
TeCNO & 0.677 (0.658--0.698) & 0.857 (0.829--0.886) & 0.904 (0.864--0.936) \\
MB-Head & 0.680 (0.659--0.701) & 0.864 (0.837--0.892) & 0.908 (0.875--0.938) \\
IntervalSup-GRU & 0.696 (0.676--0.716) & 0.871 (0.843--0.897) & 0.918 (0.887--0.947) \\
\bottomrule\end{tabular}
\end{table}

\label{sec:additional-results}

\FloatBarrier
\subsection{Ensemble Performance and Reason-Specific Uncertainty}
Figure~S15 complements the main comparisons by reporting patient-level uncertainty for probability ensembles and reason-specific predictions. The number of eligible patients differs substantially across reasons, emphasizing that similar point estimates may have different levels of statistical support. In particular, rare reasons such as lens soiling should be interpreted cautiously.

The causal Transformer shares the hybrid features and primary optimization budget. The ensemble analysis includes MB-Head with IntervalSup, while the main shared-feature comparison reports the plain MB-Head control using mean-seed scores. Reason AP is reported both as an average over eligible patients and across pooled steps.

\setlength{\intextsep}{6pt}\begin{figure}[!htbp]\centering\includegraphics[width=\textwidth,height=.398\textheight,keepaspectratio]{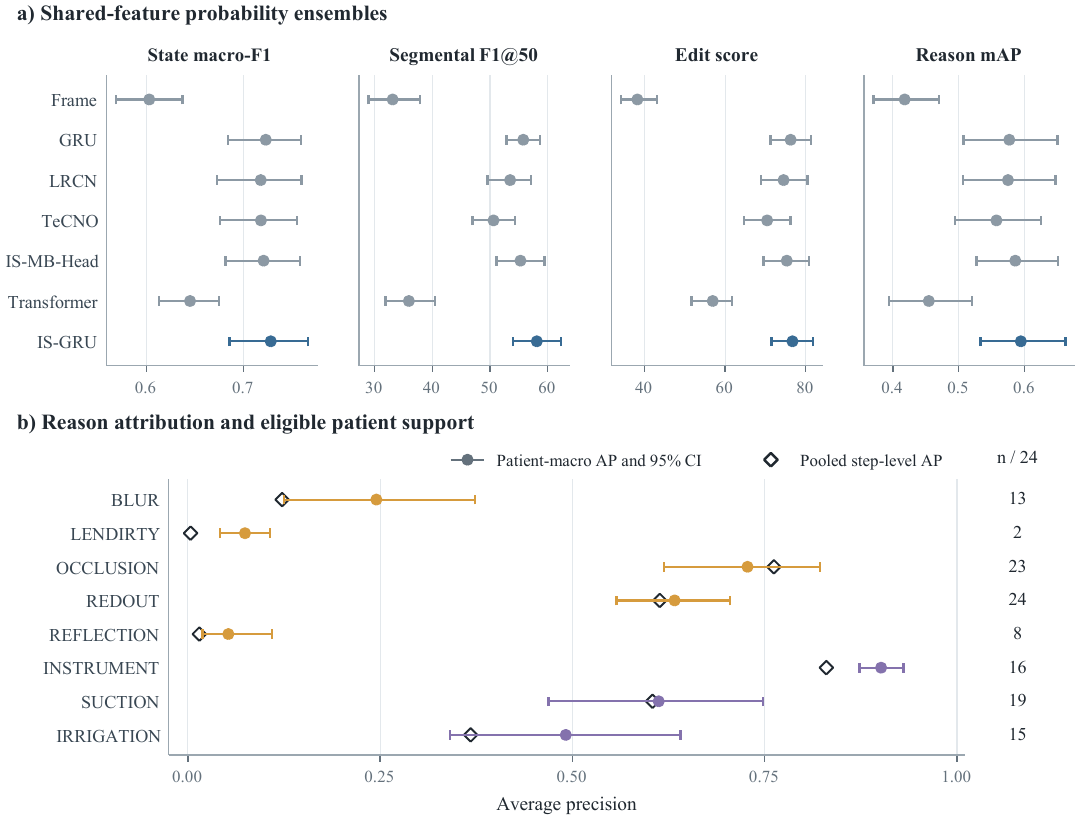}
\caption{\textbf{Backbone performance intervals and reason attribution.} (a) Seven hybrid-feature three-seed probability ensembles on 24 held-out procedures. Bars show 95\% patient-bootstrap CIs. State macro-F1 and reason mAP use the 0--1 scale; segmental F1 and edit use 0--100. IS-MB-Head and IS-GRU denote MB-Head and GRU trained with IntervalSup, respectively. The hybrid Transformer follows the shared primary fitting budget. (b) Patient-macro reason AP with 95\% CIs, pooled AP, and the number of eligible test patients with positive and negative steps. The main-text shared-feature comparison reports mean-seed architecture comparisons. The main-text reason attribution table reports reason support and AP.}
\label{fig:s17}
\end{figure}

\FloatBarrier
\clearpage
\noindent\textbf{Clinical Examples of Temporal Supervision Ambiguity}\par\nobreak\noindent
We selected excerpts from three test withdrawals after inspecting frozen predictions. The first two intervals carry only a suction tag. The third has no interruption label. All physician annotations are unchanged.

\begin{figure}[!htb]\centering
\includegraphics[width=.926\linewidth]{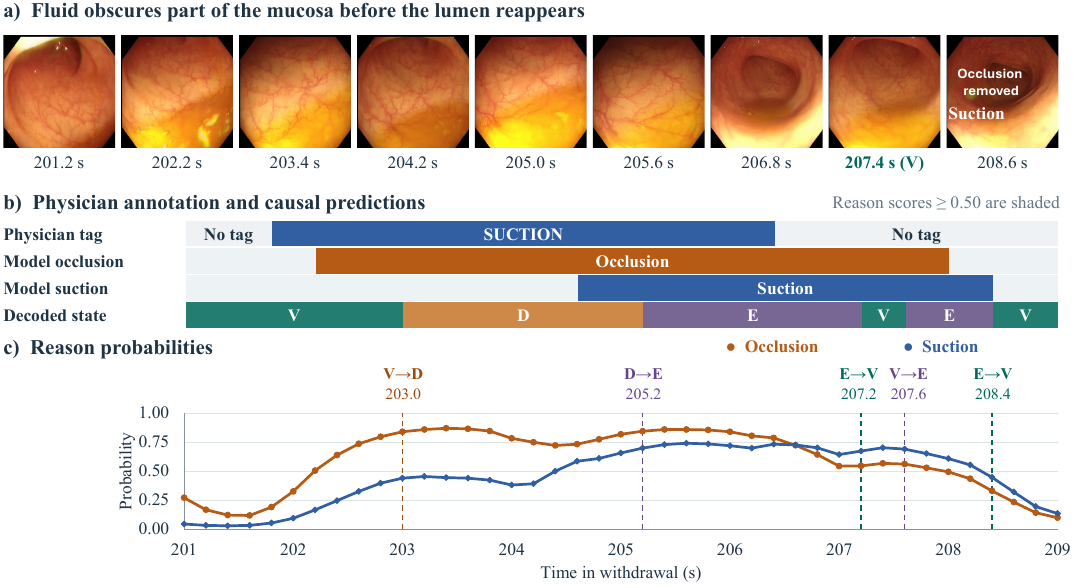}
\caption{\textbf{Illustrative temporal relationship between occlusion and suction.} (a) Mucosal vessels are visible at 207.4~s during the brief decoded V interval (207.2--207.6~s). The reference V label is implicit. The 208.6-s frame shows the view after the physician-marked suction interval (201.72--206.21~s). (b) The 5-Hz bands show decoded states and highlight each reason score at or above 0.50. (c) Occlusion peaked at 203.4~s (0.870) and suction at 205.6~s (0.741). Dashed vertical lines mark the first step in each new decoded state. Labels give the transition and time in seconds. The common threshold of 0.50 is used exclusively for visualization and differs from the frozen reason-specific operating points in Table~\ref{tab:thresholds}.}
\label{fig:cue-order}
\par\medskip
\includegraphics[width=.926\linewidth]{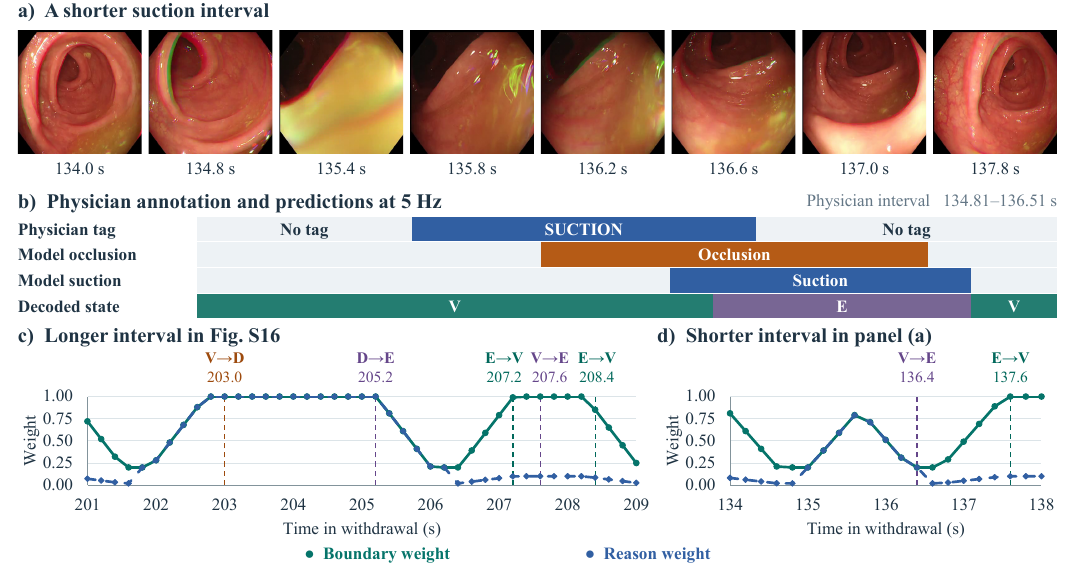}
\caption{\textbf{A short suction interval and its supervision weights.} (a--b) In a second withdrawal, occlusion first exceeded 0.50 at 135.6~s and suction at 136.2~s. Both peaked at 136.8~s, after the marked interval. Shading follows Fig.~\ref{fig:cue-order}b. (c--d) Boundary and reason weights ($b_t$ and $b_t m_t$) coincide within marked intervals. Outside them, $m_t=0.1$. Dashed vertical lines mark decoded state transitions in the longer (c) and shorter (d) excerpts. The weights illustrate the training rules in Section~S2 and are unused at inference.}
\label{fig:cue-weight}
\end{figure}
\FloatBarrier
\clearpage
\noindent\textbf{What a missing reason tag can mean.}
In Fig.~\ref{fig:cue-order}, a separate occlusion annotation ended at 200.24~s, before the displayed window. Yellow fluid is visible again during the marked suction interval. Occlusion primarily describes a visible obstruction, whereas suction describes a procedural activity that may be better interpreted using changes across consecutive observations. The two reasons can therefore coexist and exhibit different temporal probability profiles. In Fig.~\ref{fig:cue-order}, their probability peaks occurred 2.2~s apart, whereas in Fig.~\ref{fig:cue-weight} they peaked at the same decision step. These selected examples illustrate heterogeneous temporal evidence requirements. Neither sequence establishes the exact timing of an action, the operator's intent, or a physician error.

\paragraph{Endpoint and interior supervision}
The 4.49-s interval in Fig.~\ref{fig:cue-order} contains 12 adjacent pairs with both steps more than 1~s from any annotated endpoint. The 1.70-s interval in Fig.~\ref{fig:cue-weight} contains none. Thus the interior total-variation penalty can discourage posterior fluctuations within the longer interval without imposing that penalty inside the shorter one. In both intervals, the absence of an occlusion tag still supplies a negative target. The reduced outside-interval reason weight applies only in unmarked regions.

\begin{figure}[!htb]\centering
\includegraphics[width=.975\linewidth]{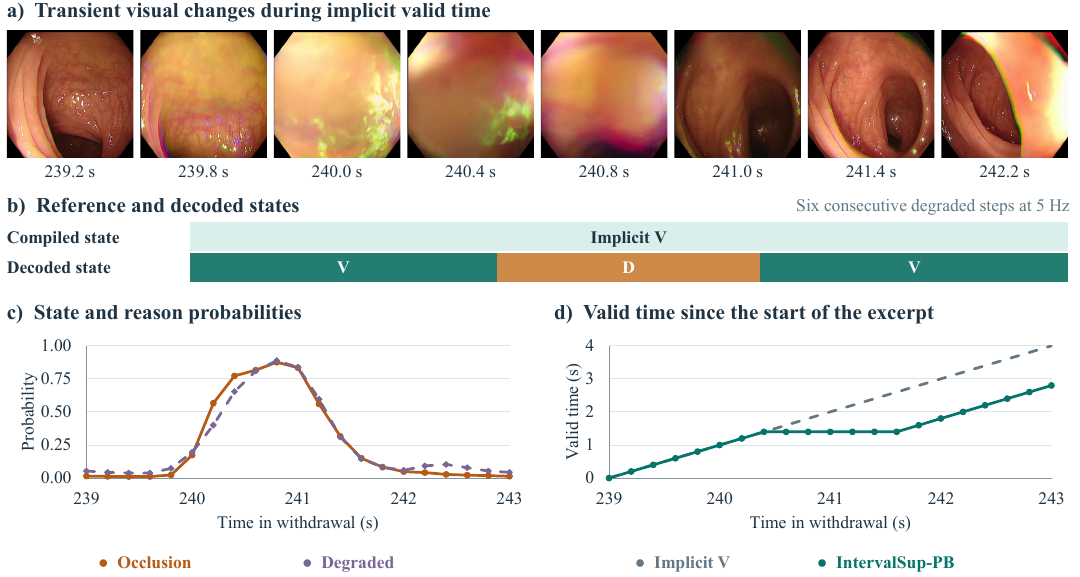}
\caption{\textbf{A disagreement within an implicitly valid interval.} (a--b) No interruption was marked from 239 to 243~s in a third withdrawal. The model decoded D for six consecutive steps from 240.4 to 241.6~s. (c) The occlusion score and the fused D probability before evaluation calibration rose together. (d) The compiled reference accumulates 4.0~s of valid time and IntervalSup-PB accumulates 2.8~s. The example shows uncertainty about implicit V without establishing a missed annotation.}
\label{fig:implicit-case}
\end{figure}

\begingroup
\renewcommand{\thetable}{S33A}
\providecommand{\theHtable}{}
\renewcommand{\theHtable}{case33A}
\begin{table}[!htb]\centering\small
\caption{How local state disagreements affect accumulated valid time in the illustrated excerpts. Each duration is in seconds. State disagreements are expressed as compiled reference label $\rightarrow$ decoded prediction.}
\label{tab:case-errors}
\setlength{\tabcolsep}{3.5pt}
\begin{tabular*}{.992\linewidth}{@{\extracolsep{\fill}}lrrrrrr@{}}
\toprule
Excerpt & Reference $T_\mathrm{V}$ & Predicted $T_\mathrm{V}$ & D/E $\rightarrow$ V & V $\rightarrow$ D/E & D $\leftrightarrow$ E & Net difference\\
\midrule
Fig.~\ref{fig:cue-order} & 3.4 & 3.0 & 1.2 & 1.6 & 2.2 & $-0.4$\\
Fig.~\ref{fig:cue-weight} & 2.4 & 2.8 & 1.4 & 1.0 & 0.0 & $+0.4$\\
Fig.~\ref{fig:implicit-case} & 4.0 & 2.8 & 0.0 & 1.2 & 0.0 & $-1.2$\\
\bottomrule
\end{tabular*}
\par\smallskip\begin{minipage}{.992\linewidth}\footnotesize
The net difference equals predicted minus reference valid time. D/E denotes either non-valid state. Each window includes its first decision and excludes its right endpoint. All original labels contribute to the quantitative evaluation.
\end{minipage}
\end{table}
\addtocounter{table}{-1}
\endgroup

Outside marked intervals, the protocol assigns V implicitly. In Fig.~\ref{fig:implicit-case}, the frame at 240.8~s lies 10.86~s from the nearest annotated endpoint. Boundary weighting alone would give it full weight. IntervalSup instead assigns an implicit-state factor of 0.5 and a reason factor of 0.1, reflecting the uncertainty of these targets.

Table~\ref{tab:case-errors} illustrates cancellation. In Fig.~\ref{fig:cue-order}, 2.2~s of E were decoded as D without changing valid time. The two directions of confusion with V contributed $+1.2$ and $-1.6$~s, leaving a net difference of $-0.4$~s.
\FloatBarrier
\clearpage

Figure~S19 assesses IntervalSup-GRU agreement across 24 withdrawals. Figure~S23 reports selected-clip calibration on a separate patient cohort.
\begin{figure}[!htbp]\centering\includegraphics[width=.81\textwidth]{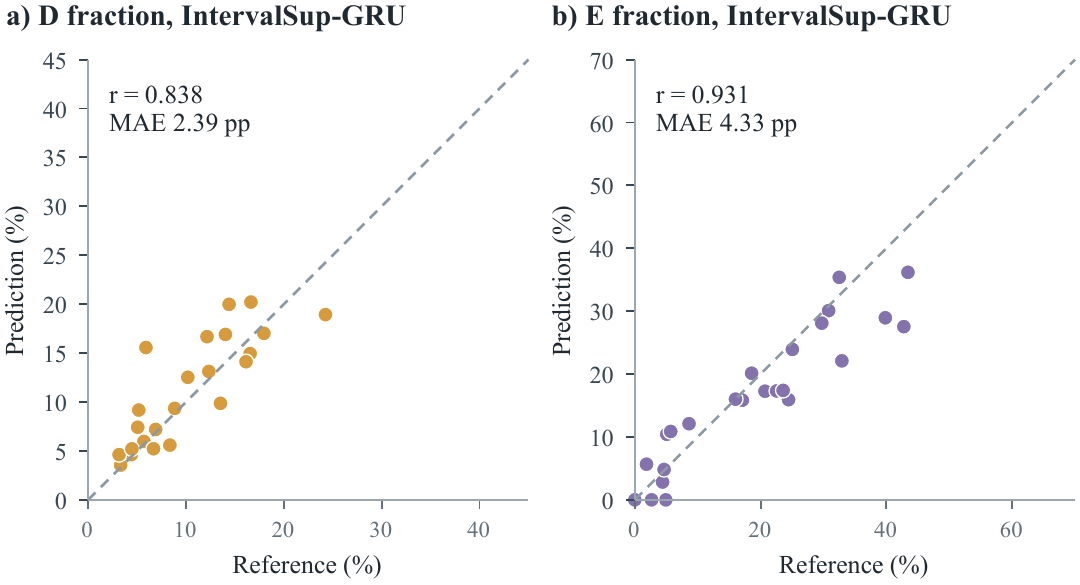}
\caption{\textbf{Additional procedure-level fraction agreement.} Annotation-derived reference versus predicted D and E fractions for 24 held-out withdrawals, using the primary IntervalSup-GRU probability ensemble and two-sample decoder. Each point is one procedure. Axes are equal within each panel and dashed lines show identity. Main Fig.~9 reports the corresponding procedure-level agreement and V/D/E absolute error distributions for the final IntervalSup-PB framework.}
\label{fig:s18}
\end{figure}

\FloatBarrier
\subsection{Interior stability before and after decoding}
Figure~S20 retains the interior diagnostics separately from the main stability-versus-short-event figure. Eligible adjacent steps share a compiled state and both lie more than 1 s from an annotated endpoint. Posterior variation precedes state decoding; state changes use the primary two-sample decoder. Each procedure contributes one estimate, with 2,000 patient-bootstrap resamples for uncertainty.

Separating posterior variation from decoded state changes distinguishes temporal consistency learned by the prediction model from stability introduced by the decoding procedure. Reduced fragmentation after decoding does not necessarily imply more reliable underlying probability estimates.
\begin{figure}[!htbp]\centering\includegraphics[width=.845\textwidth]{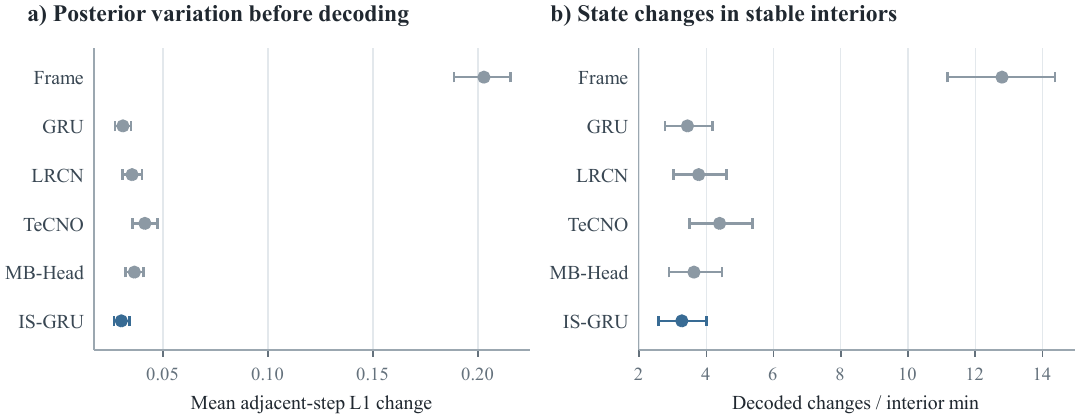}
\caption{\textbf{Stable-interior diagnostics.} (a) Mean adjacent-step L1 change in state probabilities before decoding. (b) Decoded state changes per eligible interior minute. Points are patient means over all 24 held-out withdrawals; bars show 95\% patient-bootstrap CIs. Temporal models have lower variation than Frame. The smaller IntervalSup-GRU-versus-GRU contrast is consistent with the direct method-effect analysis.}
\label{fig:s21}
\end{figure}

\FloatBarrier
\clearpage
\setlength{\intextsep}{9pt plus 1pt minus 1pt}
\section{Robustness and Transfer Evaluation}

Each sensitivity and transfer experiment identifies the component or frozen model under evaluation.

\subsection{Sensitivity of prototype retrieval}

Prototype-library sensitivity was evaluated by perturbing annotated endpoints and removing training intervals while rebuilding the IntervalSup-PB library and retaining frozen upstream probabilities. These interventions isolate retrieval sensitivity. Reason-tag omission leaves the state-driven prototype library unchanged by construction. Main Fig.~10 presents the development-set results.

\subsection{Synthetic image perturbations}

\begin{figure}[!htbp]
\centering
\includegraphics[width=.94\textwidth]{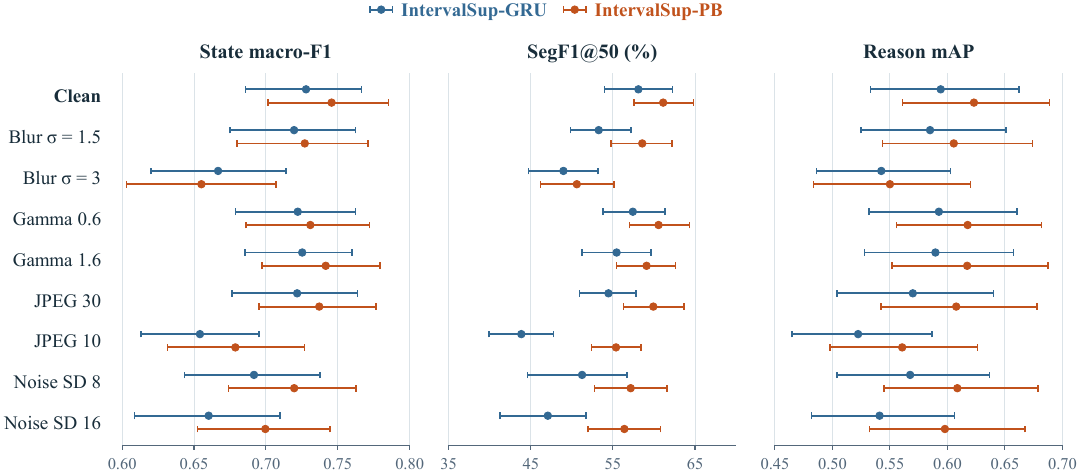}
\caption{\textbf{Sensitivity of IntervalSup-GRU and IntervalSup-PB to synthetic image perturbations.} State macro-F1, segmental F1@50 and reason mAP on the clean test set and under eight perturbations. The original labels were held fixed, so the estimates describe prediction sensitivity to the imposed image changes. Bars show 95\% patient-bootstrap confidence intervals. Each pair uses identical input frames.}
\label{fig:s3}
\end{figure}

We replayed 24 withdrawals at 5~Hz with Gaussian blur, gamma changes, Joint Photographic Experts Group (JPEG) compression or additive Gaussian noise applied to the stored 224-pixel frames. Both systems received identical inputs. We recomputed visual and motion features, predictions and prototype retrieval without refitting. Clean replay reproduced the archived scores. With reference labels fixed, the scores measure sensitivity to altered inputs (Fig.~\ref{fig:s3}, Table~S34). Patient intervals use 2,000 bootstrap draws.

Fourteen of 36 paired contrasts favoured IntervalSup-PB after Holm correction, including all four endpoints under Gaussian noise with standard deviation 16. At JPEG quality 10 the paired SegF1@50 difference was $+11.53$ points (95\% CI $+7.26$ to $+16.03$, adjusted $p=0.0021$). These tests compare models within conditions. They do not test differences in the declines from clean inputs.

\begin{table}[!htbp]
\centering
\caption{Sensitivity of IntervalSup-GRU (GRU) and IntervalSup-PB (PB) to synthetic image perturbations under fixed reference annotations.}
\label{tab:s9}\footnotesize\renewcommand{\arraystretch}{1.05}
\begin{tabular*}{\linewidth}{@{\extracolsep{\fill}}lrrrrrrrr@{}}\toprule
 & \multicolumn{2}{c}{State macro-F1 $\uparrow$} & \multicolumn{2}{c}{SegF1@50 $\uparrow$} & \multicolumn{2}{c}{Reason mAP $\uparrow$} & \multicolumn{2}{c}{ECE $\downarrow$}\\
\cmidrule(lr){2-3}\cmidrule(lr){4-5}\cmidrule(lr){6-7}\cmidrule(lr){8-9}
Condition & GRU & PB & GRU & PB & GRU & PB & GRU & PB \\ \midrule
Clean & 0.728 & \textbf{0.746} & 58.11 & \textbf{61.13} & 0.594 & \textbf{0.623} & 0.065 & \textbf{0.052} \\
Blur $\sigma=1.5$ & 0.720 & \textbf{0.727} & 53.28 & \textbf{58.58} & 0.585 & \textbf{0.606} & 0.068 & \textbf{0.056} \\
Blur $\sigma=3.0$ & \textbf{0.667} & 0.655 & 48.99 & \textbf{50.62} & 0.543 & \textbf{0.550} & 0.076 & \textbf{0.062} \\
Gamma 0.6 & 0.722 & \textbf{0.731} & 57.44 & \textbf{60.57} & 0.593 & \textbf{0.618} & 0.063 & \textbf{0.052} \\
Gamma 1.6 & 0.725 & \textbf{0.742} & 55.46 & \textbf{59.11} & 0.590 & \textbf{0.617} & 0.069 & \textbf{0.050} \\
JPEG 30 & 0.722 & \textbf{0.737} & 54.47 & \textbf{59.93} & 0.570 & \textbf{0.608} & 0.069 & \textbf{0.050} \\
JPEG 10 & 0.654 & \textbf{0.679} & 43.86 & \textbf{55.39} & 0.522 & \textbf{0.561} & 0.079 & \textbf{0.059} \\
Noise SD 8 & 0.692 & \textbf{0.720} & 51.26 & \textbf{57.18} & 0.568 & \textbf{0.609} & 0.069 & \textbf{0.050} \\
Noise SD 16 & 0.660 & \textbf{0.700} & 47.09 & \textbf{56.41} & 0.541 & \textbf{0.598} & 0.070 & \textbf{0.052} \\
\bottomrule\end{tabular*}
\par\smallskip\begin{minipage}{\linewidth}\footnotesize Bold marks the better displayed score within each condition and metric. SD denotes Gaussian noise standard deviation in 8-bit intensity units. Conditions reuse the same 24 withdrawals.\end{minipage}
\end{table}

\subsection{Exploratory Transfer under Public-Dataset Label Mismatch}

HyperKvasir provides public multi-class gastrointestinal images and videos \citep{borgli2020hyperkvasir}. Its categories differ from the physician interval ontology and include therapeutic, upper-gastrointestinal, and pathology-selected content.

The image analysis contained 4,988 images. A poor-preparation contrast used 731 poor-preparation images and 2,200 clean-reference images. MB-Head with EfficientNet-B0 achieved 0.5989 for the combined D/E area under the receiver operating characteristic curve (AUROC) and OCCLUSION AUROC 0.7723; Areas under the precision--recall curve (AUPRCs) were 0.3040 and 0.5067. The video analysis contained 370 videos: 181 therapeutic, 130 diagnostic, 50 upper gastrointestinal (GI), and nine poor-view. IntervalSup-GRU's video-level instrument-time fraction achieved AUROC 0.6803 for instrument-associated video, and inspection-excluded fraction achieved AUROC 0.8312.

\begin{figure}[!htbp]
\centering
\includegraphics[width=.48\textwidth]{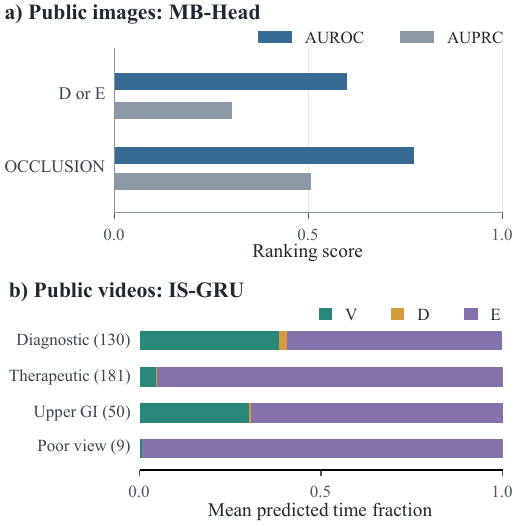}
\caption{\textbf{HyperKvasir stress tests.} (a) MB-Head ranked images by the combined D/E score and by OCCLUSION using 731 poor-preparation images and 2,200 clean images. (b) Mean IntervalSup-GRU V/D/E fractions for each public video category. The public categories differ from the study labels.}
\label{fig:s4}
\end{figure}

Figure~\ref{fig:s4} demonstrates sensitivity to visually degraded and procedural content under a different label ontology. However, the HyperKvasir categories are not equivalent to physician-annotated V/D/E states, preventing direct interpretation of these results as external inspection-state accuracy.

\subsection{Clip accounting and reader context}

The 488 unique primary clips comprised 227 inspection-valid, 132 visually degraded, and 129 inspection-excluded clips. A frozen 24-clip subset received an independent second reading. Three-class agreement was 0.9167, Cohen's $\kappa$ was 0.8743, State macro-F1 was 0.9126, combined D/E agreement was 0.9583, and reason macro-F1 was 0.8302. This small double-read subset supplies descriptive context for the selected-clip protocol.

\subsection{All-clip and patient-disjoint results}

Across all 488 primary clips, IntervalSup-GRU achieved accuracy 0.6189, State macro-F1 0.5512, D/E AUROC 0.7651, reason mAP 0.3713, and pairwise preference concordance 0.6441. Reason AP was 0.3789 for BLUR, 0.0323 for LENDIRTY, 0.4872 for OCCLUSION, 0.5668 for REDOUT, 0.2210 for REFLECTION, 0.6204 for INSTRUMENT, 0.3000 for SUCTION, and 0.3642 for IRRIGATION.

We averaged probabilities over each clip in the continuous prediction stream. On 144 clips from three patients, the historical grid ($-1$ to $3$ in increments of 0.1) selected additive V/D/E biases of $(0,2.1,-1.0)$ for IntervalSup-GRU and $(0,2.3,-1.0)$ for IntervalSup-PB. We kept the first maximizer. Both E biases reached the lower bound. Symmetric grids of $\pm5$, $\pm8$ and $\pm16$ with minimum-norm tie breaking selected $(0,2.3,-5.0)$ and $(0,2.3,-2.9)$, respectively. Model weights and reason scores remained fixed \citep{saerens2001adjusting}.

\begin{figure}[!htbp]\centering
\includegraphics[width=.96\textwidth]{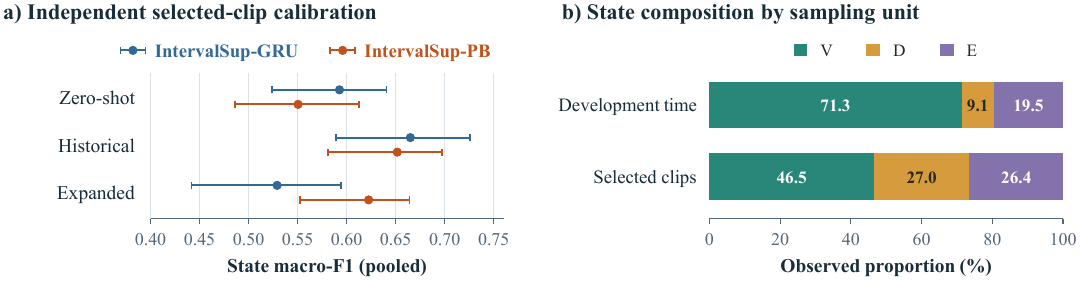}
\caption{\textbf{Selected-clip calibration and state composition.} (a) Pooled State macro-F1 on 344 test clips from 13 patients. For each model, 144 clips from three separate patients determined two state biases on the original and expanded grids. Bars show 95\% patient-bootstrap confidence intervals conditional on the fit. (b) Development time fractions and state proportions among all 488 selected clips use different sampling units and annotation protocols.}
\label{fig:s19}
\end{figure}

On 344 clips from 13 other patients, expanding the grid reduced State macro-F1 from 0.6650 to 0.5291 for IntervalSup-GRU and from 0.6516 to 0.6224 for IntervalSup-PB despite improving calibration-set scores. The paired difference (PB minus GRU) was $-0.042$ unadapted (95\% CI $-0.077$ to $0.008$) and $-0.013$ after historical calibration ($-0.052$ to $0.014$). Intervals use 10,000 patient resamples with fitted biases fixed. A secondary plurality vote over unadapted decoded states gave 0.567 for PB and 0.561 for GRU, breaking ties in V, D, E order. Table~S35 and Fig.~\ref{fig:s19} report the probability-based comparisons.

\begin{table}[!htbp]
\centering
\caption{Independent selected-clip model screen. All-clip columns use 488 unique primary clips; patient-disjoint columns use 344 clips after the common 144-clip calibration design.}
\label{tab:s11}
\scriptsize
\begin{tabular}{@{}lrrrrrr@{}}
\toprule
Model & State macro-F1 (all) $\uparrow$ & D/E AUROC $\uparrow$ & Reason mAP $\uparrow$ & Concordance $\uparrow$ & Zero-shot & Recalibrated \\
\midrule
IS-MB + self-training & 0.558 & 0.773 & 0.369 & 0.669 & 0.594 & 0.661 \\
IS-MB & 0.534 & 0.761 & 0.354 & 0.650 & 0.565 & 0.634 \\
LRCN \citep{donahue2015long} & 0.523 & 0.762 & 0.342 & \textbf{0.672} & 0.549 & 0.658 \\
IS-LRCN \citep{donahue2015long} & 0.551 & 0.760 & 0.375 & 0.644 & 0.593 & 0.628 \\
GRU \citep{cho2014learning} & 0.520 & 0.769 & 0.333 & 0.661 & 0.545 & 0.643 \\
TeCNO \citep{czempiel2020tecno} & 0.511 & 0.741 & 0.319 & 0.661 & 0.532 & 0.619 \\
MS-TCN++ \citep{li2020ms} & 0.541 & 0.745 & 0.333 & 0.630 & 0.579 & 0.632 \\
Frame & 0.533 & \textbf{0.785} & \textbf{0.396} & 0.633 & 0.566 & 0.627 \\
MB-Head & 0.524 & 0.762 & 0.347 & 0.624 & 0.545 & 0.640 \\
IntervalSup-GRU ensemble & 0.551 & 0.765 & 0.371 & 0.644 & 0.593 & 0.665 \\
IntervalSup-GRU, mean seeds & 0.543 & 0.766 & 0.365 & 0.638 & 0.584 & 0.643 \\
IntervalSup-GRU + self-training & \textbf{0.565} & 0.772 & 0.378 & 0.644 & \textbf{0.610} & \textbf{0.683} \\
\midrule
\textbf{IntervalSup-PB (Ours)} & 0.525 & 0.769 & 0.393 & 0.653 & 0.550 & 0.652 \\
\bottomrule
\end{tabular}
\end{table}

\FloatBarrier
\section{Withdrawal Localization and Runtime Evaluation}

\subsection{Withdrawal localizer}

\begin{figure}[!htbp]
\centering
\includegraphics[width=.96\textwidth]{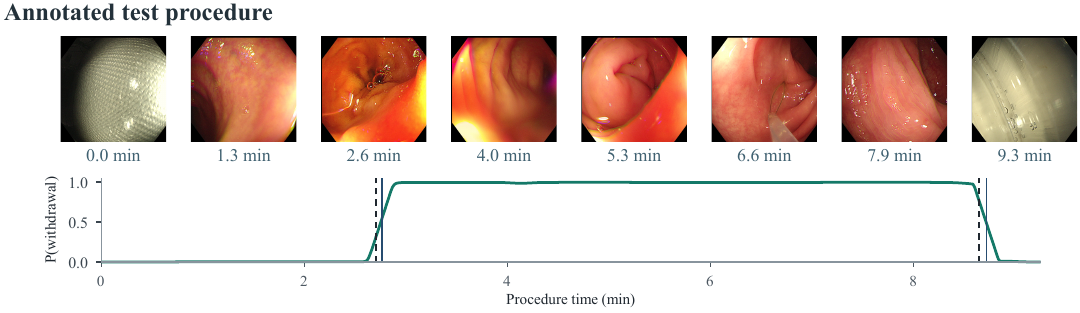}
\caption{\textbf{Withdrawal localization in an annotated test procedure.} Representative endoscopic frames are shown at the indicated procedure times. The curve represents the predicted withdrawal probability at 1~Hz. Solid vertical lines indicate the predicted withdrawal boundaries, and dashed vertical lines indicate the physician-defined boundaries. Supplementary Video~4 provides the corresponding full-recording visualization.}
\label{fig:s6}
\end{figure}

An auxiliary model estimated withdrawal start and end on 127 full procedures split into 91 training, 12 validation, and 24 test procedures. Test median absolute start and end errors were 3.53 and 3.66 s; mean temporal intersection-over-union was 0.912, and frame accuracy was 0.958. Start localization was within 10 s for 70.83\% and within 30 s for 83.33\% of test procedures. Figure~\ref{fig:s6} illustrates withdrawal localization on an annotated test procedure.

\subsection{Compute benchmark}

After warm-up, median latency on the central processing unit (CPU) at 32-bit floating-point precision (FP32) was 10.614 ms for EfficientNet-B0, 30.837 ms for DINOv2-S/14, and 0.128 ms per GRU head. Summing the two encoder medians and three head medians gave a component estimate of 41.835~ms per decision. The NVIDIA GeForce RTX 3060 graphics processing unit (GPU) medians at 16-bit floating-point precision (FP16) were 2.399, 1.892, and 0.378 ms, giving 5.426 ms. Table~\ref{tab:s12}A gives component timings and Table~\ref{tab:s12}B distinguishes the measurement protocols. Decoder, resize, transfer, display, and clinical integration are outside these model-compute measurements.

\begin{table}[!htbp]
\centering
\caption{Component inference times and timing protocols. Panel A reports CPU FP32 medians. Clip-native models re-encode their stated input window at each decision. Panel B separates component estimates, direct measurements and software replay.}
\label{tab:s12}
\footnotesize
\begin{tabular*}{\linewidth}{@{\extracolsep{\fill}}lrlr@{}}
\toprule
\multicolumn{4}{@{}l}{\textbf{A. CPU inference by component or clip model}}\\
\midrule
Feature/temporal component & ms & Clip-native model & ms \\
\midrule
EfficientNet-B0 \citep{tan2019efficientnet} & 10.614 & TSM \citep{lin2019tsm} & 268 \\
DINOv2-S/14 \citep{oquab2023dinov2} & 30.837 & R(2+1)D \citep{tran2018closer} & 1,162 \\
Frame head & 0.066 & Video Swin \citep{liu2022video} & 751 \\
LRCN \citep{donahue2015long} & 0.174 & MViTv2 \citep{li2022mvitv2} & 624 \\
GRU head \citep{cho2014learning} & 0.128 & TimeSformer \citep{bertasius2021space} & 969 \\
TeCNO \citep{czempiel2020tecno} & 5.944 & VideoMAE \citep{tong2022videomae} & 800 \\
MS-TCN++ \citep{li2020ms} & 8.762 & & \\
Causal Transformer \citep{vaswani2017attention} & 14.831 & & \\
MB-Head & 0.943 & & \\
\bottomrule
\end{tabular*}

\medskip
\begin{tabular*}{\linewidth}{@{\extracolsep{\fill}}llllrr@{}}
\toprule
\multicolumn{6}{@{}l}{\textbf{B. Forward passes and software replay}}\\
\midrule
Model & Measurement scope & Timed samples & Hardware & Median (ms) & P95 (ms) \\
\midrule
IntervalSup-GRU & Component sum, FP32 & 200 per component & CPU & 41.835$^\ast$ & --- \\
IntervalSup-GRU & Component sum, FP16 & 200 per component & RTX 3060 & 5.426$^\ast$ & --- \\
\addlinespace[2pt]
IntervalSup-GRU & Direct forward, FP32 & 600 decisions & CPU & 40.31 & 41.05 \\
IntervalSup-PB & Direct forward, FP32 & 600 decisions & CPU & 155.26 & 157.66 \\
\addlinespace[2pt]
IntervalSup-GRU & Matched forward pass & 600 decisions & RTX 3060 & 6.37 & 6.62 \\
IntervalSup-PB  & Matched forward pass & 600 decisions & RTX 3060 & 25.64 & 26.35 \\
\addlinespace[2pt]
VideoMAE-B & Matched software replay & 180 decisions & RTX 3060 & 55.13 & 56.45 \\
Video Swin-T & Matched software replay & 180 decisions & RTX 3060 & 60.08 & 64.37 \\
MViTv2-S & Matched software replay & 180 decisions & RTX 3060 & 69.42 & 71.62 \\
TimeSformer-B & Matched software replay & 180 decisions & RTX 3060 & 64.79 & 67.37 \\
IntervalSup-GRU & Matched software replay & 180 decisions & RTX 3060 & 34.82 & 50.94 \\
IntervalSup-PB  & Matched software replay & 180 decisions & RTX 3060 & 56.12 & 69.76 \\
\addlinespace[2pt]
IntervalSup-GRU & Extended software replay & 900 decisions & RTX 3060 & 33.6 & 49.2 \\
IntervalSup-GRU & State confirmation & 14 transitions & RTX 3060 & 248.0 & 249.5 \\
\bottomrule
\end{tabular*}
\par\smallskip\begin{minipage}{\linewidth}\footnotesize
$^\ast$Sum of separately measured component medians. A combined 95th percentile (P95) cannot be derived from these summaries. Forward passes use device-resident inputs. Replay spans frame release to presentation feedback. State confirmation starts at the first supporting decision and includes the persistence delay.
\end{minipage}
\end{table}

\FloatBarrier
\begingroup
\setlength{\intextsep}{7pt plus 1pt minus 1pt}
\subsection{Replay-based software overlay benchmark}
\fontsize{10}{11.05}\selectfont

The extended IntervalSup-GRU replay benchmark used the RTX~3060 and a 1,920$\times$1,080-pixel desktop output at 60~Hz. Three 60-s excerpts were measured after a 5-s warm-up for each recording. The Open Source Computer Vision Library (OpenCV) used its FFmpeg backend to decode local H.264 recordings on one CPU thread. The application released frames at 25 frames/s, resized every fifth frame to 224$\times$224 pixels, and evaluated the complete three-seed causal ensemble at batch size one in FP16. The GRU state was carried forward at each decision. The overlay retained the latest decoded state between decisions. The endpoint was receipt of the X Window System (X11) \texttt{PresentCompleteNotify} event for the corresponding frame. All 4,500 rendered frames had completion feedback.

For the 900 model decision frames, the replay-to-feedback latency was 33.6~ms at the median, 49.2~ms at the 95th percentile, 49.9~ms at the 99th percentile, and 50.8~ms at maximum. Across 14 confirmed state changes, the interval from release of the first supporting decision frame to confirmed overlay feedback was 248.0~ms at the median and 249.5~ms at the 95th percentile. This includes the additional 200-ms sampling interval for the persistence rule. The benchmark measures a software timing path from replay release to display-server feedback. Live endoscope acquisition and the time to optical emission from the display were outside this setup. The archived scripts and per-frame timestamps support reconstruction of the results.

\paragraph{Matched CPU forward timing}
We measured both streaming models on an Intel Core i7-12700K with four PyTorch threads and FP32 computation. We timed one forward pass per decision with preprocessed CPU-resident inputs, including fusion and prototype retrieval for IntervalSup-PB. We reset the causal state for each of three excerpts, alternated model order and timed 200 decisions after 20 warm-up steps per excerpt. Main Table~12 uses these direct measurements. The 41.835-ms component sum is retained separately in Table~\ref{tab:s12}B.

\paragraph{Matched GPU forward timing}
We used a GeForce RTX 3060 with PyTorch 2.10.0 and CUDA 12.8. For each of three excerpts we alternated model order, initialized the causal state, discarded 20 warm-up decisions and timed the next 200 at batch size one. A monotonic host clock bracketed synchronized forward calls on preprocessed device-resident inputs. We used FP16 autocasting with FP32 reductions. IntervalSup-PB included motion features, five expert branches with three seeds each, fusion and top-six retrieval. The GRU control shared two encoders across three heads. Frame preparation, transfers, CPU state decoding and display were excluded. Across 600 timed steps per system, median and 95th-percentile latencies were 6.37 and 6.62~ms for IntervalSup-GRU and 25.64 and 26.35~ms for IntervalSup-PB. These direct timings differ from sums of separately timed component medians. In a separate check of the first 75 steps per excerpt, all 225 IntervalSup-PB decoded states matched the frozen replay. The largest absolute state-probability difference was $2.98\times10^{-8}$. The archived clip-model timings in main Table~12 used a separate protocol with 10 warm-up and 50 timed passes.

\paragraph{Matched software replay} All six models used the same three withdrawal excerpts, 5-Hz schedule and RTX~3060 workstation. We discarded the first 15 decisions per excerpt and timed the next 60. Timing began at scheduled frame release and ended at X11 presentation feedback, including video decoding, preprocessing, model inference, state decoding and overlay drawing. We measured the four clip models in a separate session using the same replay code. Each frozen model processed a trailing window of 16 frames (8 for TimeSformer-B) at every step, with a two-sample hold. The archived withdrawal scores instead used a prediction every second step with intervening probabilities held fixed. Replay timings therefore describe the cost of a fresh decision at every update. IntervalSup-PB included all five experts, fusion and bounded decoding. Its median, 95th percentile and maximum were 56.12, 69.76 and 77.68~ms. All six models received feedback within 200~ms for every timed decision. The measurements exclude optical display latency and any additional steps needed to confirm a state change.

\subsection{Paired window replay}
\fontsize{10}{11.05}\selectfont

For window replay, the archived localizer runs before causal assessment and can access the full video. Manual and automatically localized windows each begin with fresh recurrent model and decoder state. Linked clinical IDs remain on the study workstation.

The manual-window replay is not a direct reproduction of the archived-crop evaluation because the two protocols use differently prepared video inputs. The archived-crop MAEs are 13.01~s for IntervalSup-GRU and 10.34~s for IntervalSup-PB, whereas the corresponding manual-window replay MAEs are 16.66 and 12.50~s. All paired localization comparisons use the same full-recording replay protocol.

\begin{table}[!htbp]\centering\footnotesize
\caption{Paired valid-time errors on manual and automatic withdrawal windows reconstructed from the same original full-procedure recordings. This replay protocol differs from the archived-crop evaluation used in the primary model comparison. Times are in seconds.}
\begin{tabular}{@{}llrrr@{}}\toprule
Model & Manual / automatic MAE & Difference [95\% CI] & Raw $p$ & Holm $p$ \\ \midrule
IntervalSup-GRU & 16.66 / 25.37 & +8.71 [+2.37, +15.72] & 0.0159 & 0.0477 \\
Fusion + reference decoder & 12.49 / 20.12 & +7.63 [+1.11, +14.70] & 0.0436 & 0.0872 \\
IntervalSup-PB (Ours) & 12.50 / 19.85 & +7.35 [+0.95, +14.40] & 0.0489 & 0.0872 \\
\bottomrule\end{tabular}\end{table}

Automatic withdrawal localization increased the observed valid-time estimation error for all three evaluated configurations. This comparison demonstrates the sensitivity of cumulative time estimates to the temporal window supplied to the causal assessment model. The observed error increase for IntervalSup-PB remained statistically uncertain after Holm adjustment.

\par\endgroup
\FloatBarrier
\clearpage
\small
\section{Prediction Reliability and Qualitative Model Interpretation}\label{sec:visual-atlas}
\begin{figure}[!htbp]\centering
\includegraphics[width=.985\linewidth]{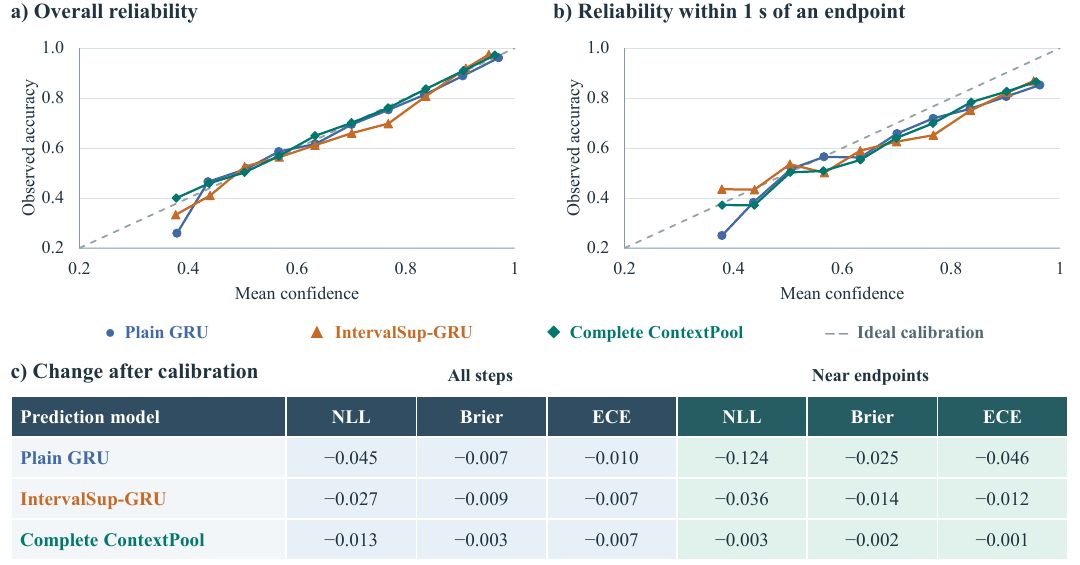}
\caption{\textbf{State reliability and sensitivity to evaluation calibration.} (a) All 33,096 decision steps. (b) The 5,892 steps within 1~s of an annotated endpoint. Curves show accuracy against mean maximum state probability after nested calibration, pooling steps across the 24 fixed test withdrawals in 15 equal-width confidence bins. Empty bins are omitted. The dashed diagonal indicates perfect calibration. (c) Patient-mean changes in negative log likelihood (NLL), multiclass Brier score and expected calibration error (ECE) after nested calibration, relative to no additional calibration. Negative values indicate lower error. Table~\ref{tab:extra23C} also reports a separate clinical validation refit.}
\label{fig:calibration}
\end{figure}

\paragraph{State probability calibration}
Figure~\ref{fig:calibration} compares the confidence of the most probable state with the fraction of correct predictions in each confidence bin. For all three models, mean calibration error was greater near annotated endpoints than across the full withdrawal. For ContextPool, for example, the patient-mean ECE after nested calibration was 0.105 near endpoints and 0.052 overall. These two populations overlap because the full withdrawal includes the endpoint steps.

The curves pool decision steps, so longer procedures contribute more observations. Panel (c) gives patients equal weight when averaging changes in error. For ContextPool, calibration reduced overall NLL by 0.013 and near-endpoint NLL by 0.003. Table~\ref{tab:extra23C} compares the two fitting protocols.

\FloatBarrier
\clearpage
\subsection{Inspection states and their temporal context}
\begin{figure}[!htbp]\centering
\includegraphics[width=\linewidth,height=.765\textheight,keepaspectratio]{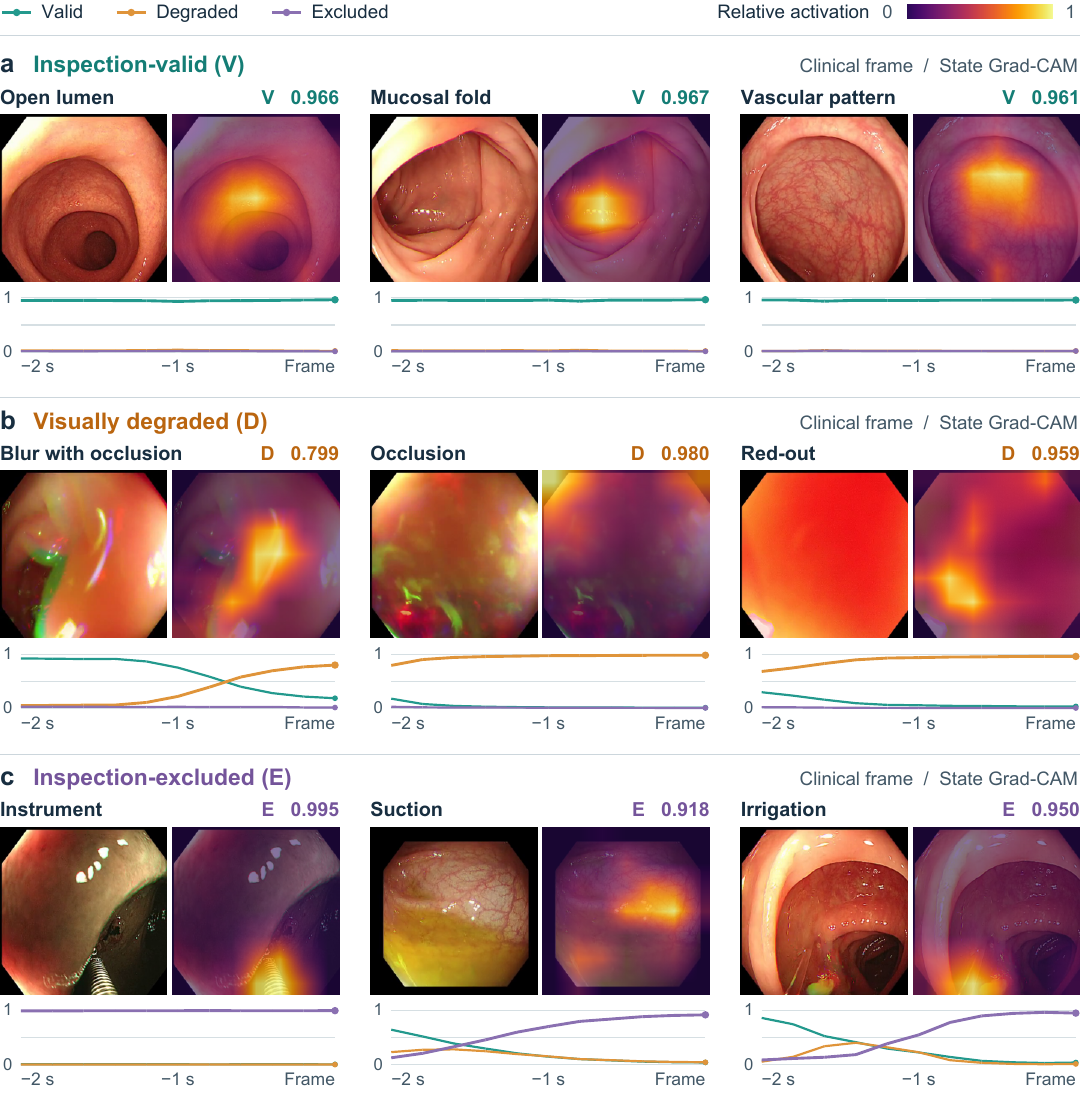}
\caption{\textbf{Inspection states over the preceding two seconds.} Each pair shows the clinical frame and its state map. Traces show the three fused state probabilities before the additional evaluation-temperature calibration, sampled at 5~Hz up to and including the displayed frame. The printed value is the final probability of the named state. The blur and irrigation examples illustrate changes in the leading state that a single image cannot convey.}
\label{fig:atlas-state}
\end{figure}

Figures~\ref{fig:atlas-state} and~\ref{fig:atlas-reason} show 17 frames from 13 of the 24 test withdrawals. We selected examples for visual clarity and coverage of the annotated reasons, favouring high model scores. The decoded state agrees with the compiled label in each example. Valid periods are implicit in the annotation protocol.

We computed Grad-CAM \citep{selvaraju2017grad} for the log probability of each displayed state or reason at the fusion output, before state calibration and decoding. Gradients pass through the three temporal experts that use the current EfficientNet-B0 features. We held the preceding recurrent states and other feature streams fixed. The maps are conditional attributions to the current EfficientNet-B0 feature pathway. They do not characterize the complete contribution of all five experts, prior observations, or the subsequent bounded decoding decision.

\clearpage
\subsection{Spatial attribution of state and reason predictions}
\begin{figure}[!htbp]\centering
\includegraphics[width=\linewidth,height=.78\textheight,keepaspectratio]{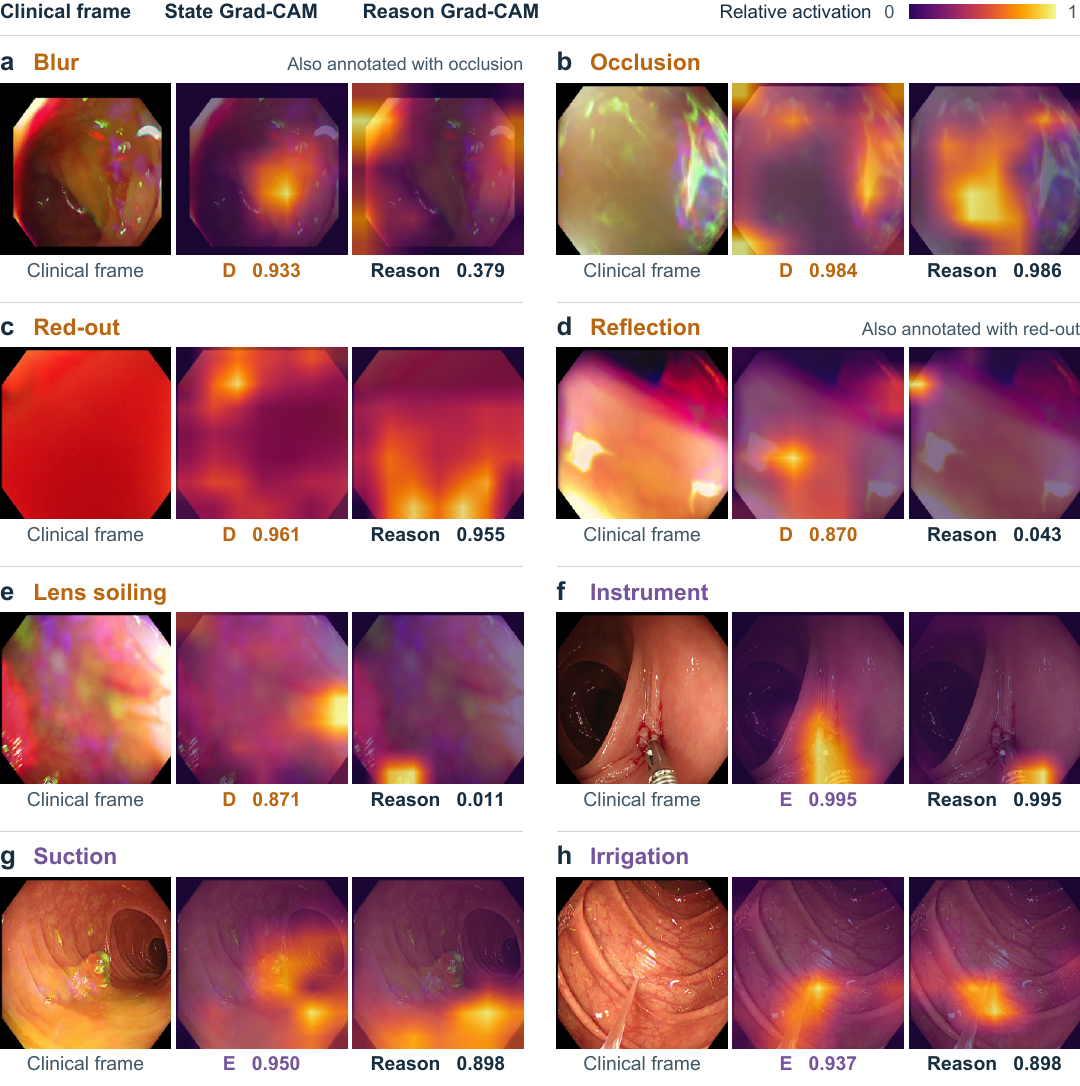}
\caption{\textbf{Eight annotated reasons for inspection interruptions.} Each triplet contains the clinical frame, the Grad-CAM map for the indicated state and the map for the named reason. Values beneath the two maps are fused probabilities. Panels (a) and (d) retain the accompanying reason labels. Panels (f)--(h) illustrate the distinction between a visible mucosal surface and an interval excluded under the study protocol.}
\label{fig:atlas-reason}
\end{figure}

The model can identify a visually degraded state while assigning little probability to a specific annotated reason. In Fig.~\ref{fig:atlas-reason}d--e, the probabilities of D are 0.870 and 0.871, while those of reflection and lens soiling are 0.043 and 0.011, respectively. In contrast, the state and reason probabilities both exceed 0.98 in the instrument example.

For each target we spatially averaged gradients over the final $7\times7$ feature map, weighted the channels by these averages and retained the positive part of their sum. We scaled each map to its own peak and used bilinear interpolation for display. Brightness indicates relative activation within one map. It cannot establish localization accuracy or compare confidence across targets.

\clearpage
\subsection{Prototype retrieval and prefix-bounded decisions}
\begin{figure}[!htbp]\centering
\includegraphics[width=\linewidth,height=.835\textheight,keepaspectratio]{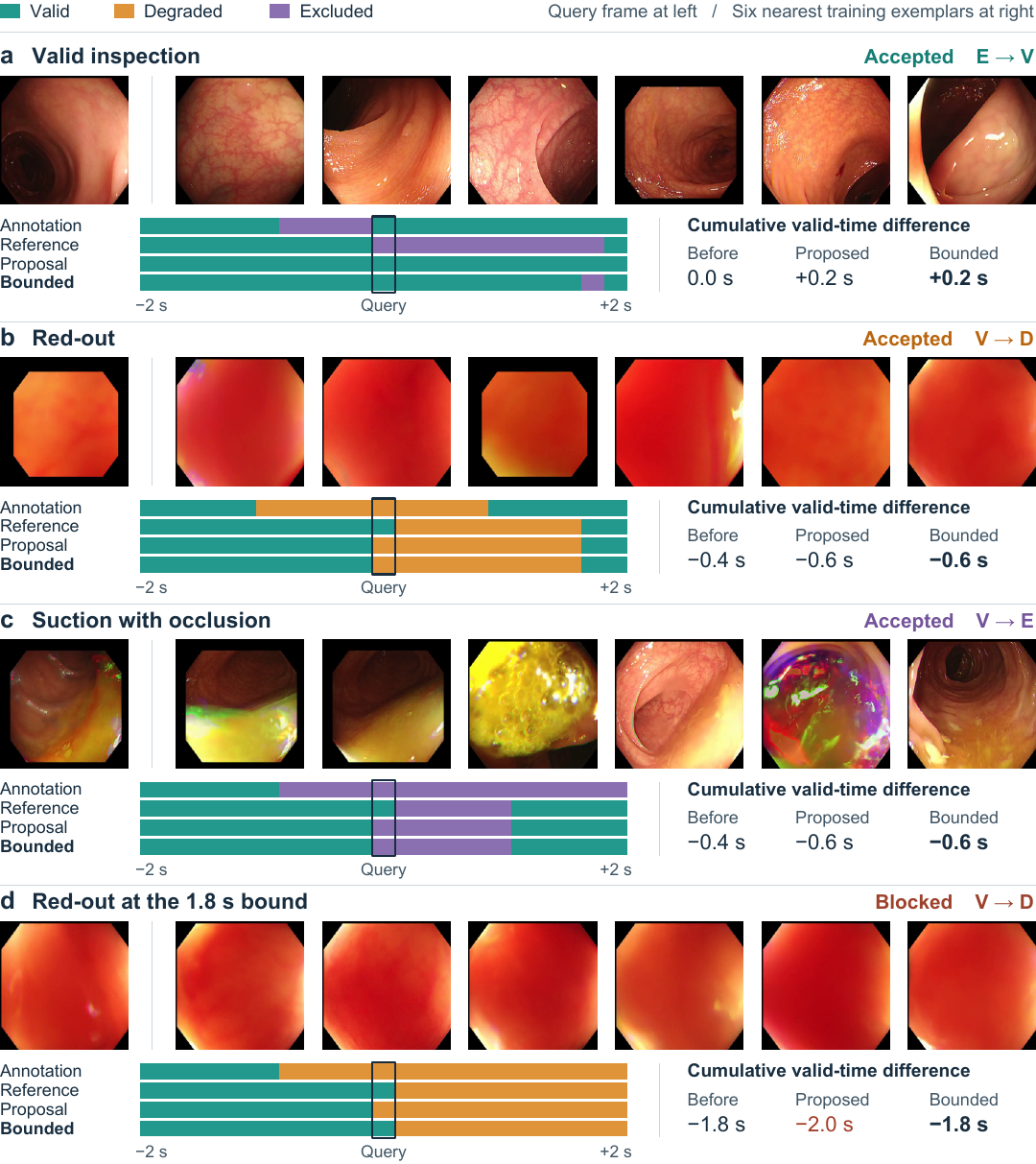}
\caption{\textbf{Retrieved exemplars and bounded revisions.} Each test query is accompanied by the six nearest training exemplars for the proposed state, ranked using the combined appearance and recent-change similarity defined in Section~S4. The outlined step marks the query. Later steps are shown only for context. Differences in cumulative valid time relative to the duration-aware reference are shown before the decision, under the proposed revision and after bounded decoding.}
\label{fig:atlas-decoder}
\end{figure}

The decoder compares training examples using both appearance and recent visual change. In Fig.~\ref{fig:atlas-decoder}b and d, it proposes the same change from V to D. Only the first proposal fits within the remaining allowance. In panel (d), accepting one more 0.2~s step would move the cumulative difference from $-1.8$ to $-2.0$~s. The decoder retains V at the marked step despite the annotated red-out.

\clearpage
\normalsize
\section{Supplementary Videos and Reporting Conventions}

\subsection{Video descriptions}
\normalsize

\par\bigskip\noindent\textbf{Video 1. Online Inspection Assessment on a Held-Out Withdrawal.}\par\nobreak\noindent The timeline aligns the annotation and two causal decoders on a held-out withdrawal. State and reason probabilities accompany cumulative inspection-valid time from withdrawal onset.

\par\bigskip\noindent\textbf{Video 2. Synchronized Temporal Model Comparison.}\par\nobreak\noindent Six temporal models share a single clock and a common annotation track on a 60-second withdrawal excerpt. Each transition is aligned with the video.

\par\bigskip\noindent\textbf{Video 3. Qualitative Inference on an Unlabelled Withdrawal (41~s).} The frozen IntervalSup-PB framework estimates inspection states, interruption reasons, and inspection-valid time on an unlabelled withdrawal from the exploratory pretraining and self-training archive. This example is presented for qualitative visualization.

\par\bigskip\noindent\textbf{Video 4. Offline Withdrawal Localization.}\par\nobreak\noindent A time-compressed full recording shows offline localization. The first included second and the end of the predicted window are marked separately.

\par\bigskip\noindent\textbf{Video 5. Prototype-Guided Refinement and Cumulative Time Constraints.}\par\nobreak\noindent With identical fused inputs, the first example illustrates short-event recovery. In the second, IntervalSup-PB misses annotated irrigation and later predicts E during implicit V. The displayed bound refers to cumulative deviation from the matched reference decoder. Peak drift was 1.8 s with the bound and 3.0 s without it.

\par\bigskip\noindent\textbf{Video 6. Short-Event Recovery Across Models.}\par\nobreak\noindent A match requires the same state and one-to-one temporal matching at an intersection over union of at least 0.30. Two examples illustrate which models recover the highlighted events.

\par\bigskip\noindent\textbf{Video 7. Annotation Ambiguities and Prediction Disagreements.}\par\nobreak\noindent These examples illustrate potential disagreements between coarse clinical annotations and model predictions. The original annotations are retained for all quantitative evaluations.

\par\bigskip\noindent\textbf{Video 8. Failure Cases: Missed and Delayed Inspection Interruptions.}\par\nobreak\noindent IntervalSup-PB misses an annotated irrigation event. A matched suction event has a 2.4 s onset delay. Both cases remain in the evaluation.

\subsection{Reporting conventions}
The tables report metrics by seed and learning curves by epoch. For ensembles, we averaged probabilities before scoring. For seed means, we scored each fit separately and then averaged the scores. End-to-end and feature-screen experiments used the reported strides and model-specific training budgets.

\clearpage
\small
\setlength{\multicolsep}{5pt}
\renewcommand{\bibfont}{\fontsize{8}{8.95}\selectfont}
\begin{multicols}{2}

\makeatletter
\def\bibinfo@X@journal#1{#1\@ifnextchar.{}{\@ifnextchar,{}{\space}}}
\makeatother
\bibliographystyle{elsarticle-harv}
\bibliography{references}
\end{multicols}